\pdfoutput=1
\documentclass[10pt,a4paper,oneside]{article}

\usepackage[
  a4paper,
  top=16mm,
  bottom=18mm,
  left=18mm,
  right=18mm,
  footskip=9mm
]{geometry}

\usepackage[T1]{fontenc}
\usepackage{amsmath}
\usepackage{newtxtext,newtxmath}
\usepackage[scaled=0.84]{zi4}
\usepackage{microtype}
\usepackage{graphicx}
\usepackage{booktabs}
\usepackage{array}
\usepackage{tabularx}
\usepackage{setspace}
\usepackage{titlesec}
\usepackage{xcolor}
\usepackage[numbers,sort&compress]{natbib}
\usepackage[
  colorlinks=true,
  citecolor=blue!60!black,
  linkcolor=blue!60!black,
  urlcolor=blue!60!black,
  bookmarks=true,
  bookmarksnumbered=true,
  pdftitle={Exploring theoretical limits and discovering algorithms by optimizing mathematical proofs},
  pdfauthor={Zhaori Bi}
]{hyperref}
\usepackage[font=small,labelfont=bf,labelsep=period,justification=justified]{caption}

\renewcommand{\figurename}{Fig.}
\renewcommand{\tablename}{Table}

\titleformat{\section}{\large\bfseries\raggedright}{}{0pt}{}
\titlespacing*{\section}{0pt}{1.25em plus 0.2em minus 0.12em}{0.45em plus 0.08em}
\titleformat{\subsection}{\normalsize\bfseries\raggedright}{}{0pt}{}
\titlespacing*{\subsection}{0pt}{0.95em plus 0.15em minus 0.1em}{0.30em plus 0.06em}

\begin{document}

\begin{flushleft}
{\LARGE\bfseries Exploring theoretical limits and discovering algorithms by optimizing mathematical proofs}\\[10pt]
{\large Zhaori Bi$^*$}\\[4pt]
{\small College of Integrated Circuits \& Micro-Nano Electronics, Fudan University, Shanghai, China\\[2pt]
$^*$Corresponding author: \texttt{zhaori\_bi@fudan.edu.cn}}
\end{flushleft}

\vspace{4pt}
\hrule
\vspace{8pt}

\noindent\textbf{Abstract}\\[3pt]
{\noindent Theoretical performance bounds often lag behind observed behavior in scientific computing, leaving unclear whether a gap reflects an intrinsic problem barrier or a conservative proof. Here we introduce a comparative framework that treats mathematical proofs directly as optimization objects, using fixed-parameter bound tightening, controlled constraint ablation on sparse dual weights, and primal--dual witness matching to separate intrinsic system limits from proof conservatism. Applying this workflow without changing optimistic gradient doubles its guaranteed convergence range over extragradient and overturns an impossibility claim. In monotone problems, ablating proof constraints exposes a terminal-star structure that guides a constant-memory accelerated method whose all-dimension asymptotic residual constant equals the fifth power of the golden ratio. In power-grid dispatch, proof weights identify expensive scenario sweeps to drop without losing acceleration order. On an 82,071-bus synthetic grid with fixed physics and global energy, reallocating proof weights expands the numerically verified stability threshold ninefold.}

\vspace{8pt}
\hrule
\vspace{10pt}

When a computational method performs far better than its theoretical guarantee, how can a researcher tell whether the worst case has been missed or the proof is simply too loose? Across numerical optimization, control theory, and dynamical-system analysis, algorithms frequently converge rapidly in practice while theory certifies only slow progress, and complex physical networks recover from severe disturbances while analytical criteria cover only small perturbations \cite{cauchy1847,nocedal2006numerical,varaiya1985direct,chiang1995direct}. Comparing methods fairly under such gaps is difficult: a looser upper bound can reflect an unfavorable proof template rather than an inferior algorithm or a fragile physical system.

The root cause is that one set of known mathematical conditions can be combined into many distinct proofs \cite{lee2021feg,yoon2021eag,diakonikolas2021egplus,chiang1994bcu,vu2016lyapunov}. For an iterative method, inequalities can link adjacent iterates or span distant steps; for a networked dynamical system, shared nodal energies can be partitioned across incident lines in many valid ways. Even when the algorithm, physical equations, and global energy function remain unchanged, different condition selections and weights can produce bounds separated by an order of magnitude.

Computational tools have previously been used to discover empirical laws and search for heuristic algorithms \cite{schmidt2009,udrescu2020aifeynman,chen2023lion,romeraparedes2024funsearch,novikov2025alphaevolve}, while performance estimation programming (PEP) and sum-of-squares (SOS) optimization search numerically over inequality proofs \cite{lessard2016iqc,taylor2017pep,ryu2020ospep,dasgupta2024bnbpep,upadhyaya2025autolyap,altschuler2025silver,kim2026autoopt,tyurin2026longtails,tan2008sos,anghel2013power}. Yet existing automated-analysis workflows typically treat the solver as a black box that returns a single scalar bound, rarely inspecting the proof structure itself to compare competing hypotheses or guide new constructions.

Here we frame proof optimization as a reusable comparative methodology for computational scientists. By parameterizing condition weights and local decompositions directly, we support three controlled comparisons on a common footing: holding an algorithm or physical model fixed to test whether a reported limit is intrinsic or proof-induced; ablating sparse dual weights at fixed parameters to identify which mathematical conditions or expensive evaluations genuinely govern a guarantee; and pairing optimized proofs with low-dimensional worst-case witnesses to close gaps tightly. We demonstrate this workflow across four problems spanning fixed-point algorithms, large-scale stochastic grid dispatch, and continental-scale power-grid stability, with core algebraic theorems mechanically checked in Lean~4 \cite{demoura2021lean4}.

\section*{Results}

\subsection*{A reusable comparative framework based on proof optimization}

For a given algorithm or physical system with parameters $\theta$, known admissibility conditions $G_i(z)\geq 0$ on instance $z$, and a nonnegative error or violation metric $E(z;\theta)$, the worst-case performance satisfies the exact minimax equivalence
\begin{equation}
\underbrace{\sup_{z:\,G_i(z)\geq 0} E(z;\theta)}_{\text{worst-case instance}}
= \underbrace{\inf\bigl\{\tau:\ E(z;\theta)\leq\tau\text{ for all admissible instances}\bigr\}}_{\text{tightest valid proof}}.
\label{eq:minimax_equiv}
\end{equation}
Exhausting infinitely many high-dimensional instances on the left side is intractable, whereas any single valid proof on the right certifies an upper bound. Making the proof's condition weights $\lambda_i$ explicit, we certify $E(z;\theta)\leq\tau$ through the nonnegative decomposition
\begin{equation}
\tau - E(z;\theta) = \sum_i \lambda_i G_i(z) + S(z),\qquad \lambda_i\geq 0,\quad S(z)\geq 0,
\label{eq:proof_structure}
\end{equation}
where $S(z)$ belongs to a tractable cone of nonnegative remainders (such as quadratic forms on a Gram matrix or polynomial sums of squares \cite{putinar1993,parrilo2003sos}). Whenever every $G_i(z)\geq 0$, nonnegativity of the right side guarantees $E(z;\theta)\leq\tau$, with exactness attained when the right side vanishes at a worst-case witness.

\begin{figure}[t]
\centering
\includegraphics[width=\textwidth]{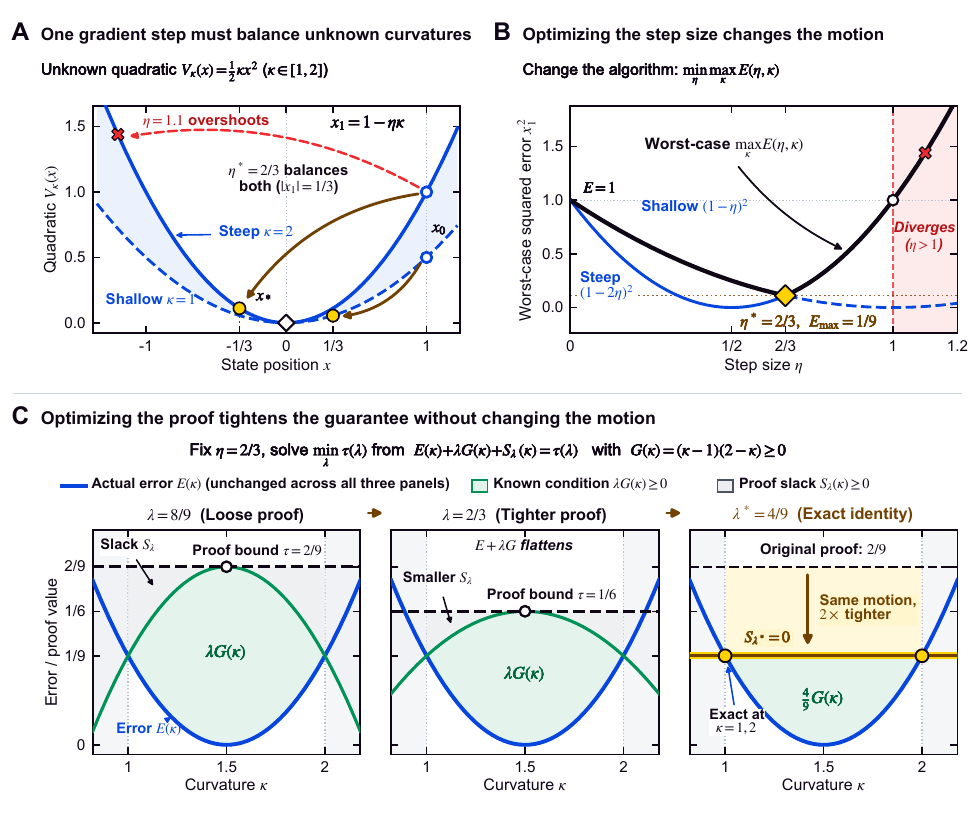}
\caption{\textbf{Varying algorithm parameters alters system motion, whereas optimizing the proof tightens the bound at fixed motion.} (\textbf{A}) One gradient step $x_1=1-\eta\kappa$ on the one-dimensional quadratic family $V_\kappa(x)=\kappa x^2/2$ ($\kappa\in[1,2]$). Step size $\eta^*=2/3$ balances endpoints symmetrically at $\pm 1/3$, whereas $\eta=1.1$ overshoots the steep case. (\textbf{B}) Parameter optimization $\min_\eta\max_\kappa E(\eta,\kappa)$ modifies landing points and reaches minimum worst-case squared error $1/9$ at $\eta^*=2/3$; repeated iterations diverge in the red region ($\eta>1$). (\textbf{C}) Fixing $\eta=2/3$ and solving $\min_\lambda\tau(\lambda)$ optimizes only the proof weight on $G(\kappa)=(\kappa-1)(2-\kappa)\geq0$. Blue curves show the unchanged true error $E(\kappa)$, green shading shows $\lambda G(\kappa)$, and gray shading shows the nonnegative slack $S_\lambda(\kappa)$. Lowering $\lambda$ from $8/9$ through $2/3$ to $4/9$ lowers the upper bound from $2/9$ (dashed black) through $1/6$ to the exact value $1/9$ (gold; pale gold band shows tightening), where $S_{\lambda^*}$ vanishes everywhere.}
\label{fig:fig1}
\end{figure}

This formulation separates two operations that are routinely conflated in practice (Fig.~\ref{fig:fig1}; full one-dimensional worked derivation in Methods). Varying $\theta$ changes the algorithm's trajectory and landing points (Fig.~\ref{fig:fig1}A,B), whereas holding $\theta$ fixed and minimizing $\tau$ over $(\lambda_i, S)$ tightens the theoretical bound without altering the underlying dynamics (Fig.~\ref{fig:fig1}C). When $\theta$ is also freed, envelope sensitivities of the inner bound $\tau^*(\theta)$ \cite{danskin1966} couple parameter search with proof optimization (Methods). The left side of Eq.~\eqref{eq:proof_structure} can equally encode a one-step energy drop or local dissipation rate $-\dot V(z)$ by placing $v_0 - V(z)\geq 0$ among the known conditions.

For comparative studies, optimal multipliers $\lambda_i$ are often highly sparse, yet non-uniqueness means small weights alone do not prove redundancy. We therefore adopt a controlled ablation protocol: fix the candidate method or model parameters, zero out small weights or drop a targeted subset of conditions, and re-solve the inner convex program (Methods). Comparing bounds across controlled constraint topologies, paired with explicit worst-case counterexamples, distinguishes intrinsic problem bottlenecks from limitations of a particular proof.

\subsection*{Doubling the convergence range of optimistic gradient at fixed update rules}

A first comparative test asks how much outward repulsion two fixed-step first-order methods can tolerate under identical problem assumptions. Seeking a zero $x_*$ of an $L$-Lipschitz operator $F$ ($\|F(x)-F(y)\|\leq L\|x-y\|$) satisfying the weak Minty condition
\begin{equation}
\langle F(x),x-x_*\rangle\geq -r\|F(x)\|^2,\qquad r\geq 0,
\label{eq:weak_minty}
\end{equation}
the dimensionless product $a=rL$ bounds the outward radial fraction of $-F(x)$ (Fig.~\ref{fig:fig2}A, left). On planar rotations $F(x)=LR_\theta x$, Eq.~\eqref{eq:weak_minty} gives $a\geq -\cos\theta$: angles of $90^\circ$, $120^\circ$, and $180^\circ$ correspond to pure rotation ($a=0$), outward spiral ($a=1/2$), and radial repulsion ($a=1$).

To counter rotational divergence, extragradient (EG) and optimistic gradient (OG) evaluate a trial point $y_k$ and update $w_{k+1}=w_k-\eta F(y_k)$ \cite{diakonikolas2021egplus,popov1980}:
\[
\mathrm{EG}:\quad y_k=w_k-\beta F(w_k),\qquad
\mathrm{OG}:\quad y_k=w_k-\beta F(y_{k-1}).
\]
Reusing the prior trial feedback halves new operator calls per step. Theorem~4.5 of the ICML~2023 conference paper by Gorbunov et al.\ \cite{gorbunov2023extragradient} claimed that for $a\geq 1/2$, every fixed positive step pair $(\beta,\eta)$ admits an operator on which OG fails to converge. Reexamining their $120^\circ$ spiral witness ($a=1/2$) in the augmented state $(w_k,y_{k-1})$, however, shows that under suitable step sizes the state norm initially grows to $1.88$ before decaying to zero, while EG diverges monotonically at the same step sizes (Fig.~\ref{fig:fig2}A, right). Each linear step multiplies the state by a matrix $M$ whose spectral norm exceeds unity ($\|M\|_2\approx 1.537>1$), yet rotation places its spectral radius strictly inside the unit disk ($\rho(M)\approx 0.989<1$). The prior negative argument conflated single-step amplification with asymptotic divergence.

Refuting one linear witness does not certify all nonlinear operators on $[1/2,1)$. Keeping OG unchanged, we solved the Gram-matrix SDP of Eq.~\eqref{eq:proof_structure} for a one-step descent proof. Because transient norm growth defeats proofs built on $\|w_k-x_*\|^2$ alone, adding the feedback difference $g_k-g_{k-1}$ ($g_k=F(y_k)$) yields the quadratic Lyapunov energy
\begin{equation}
E_k=\|w_k-x_*\|^2+\frac{\beta}{L}\|g_k-g_{k-1}\|^2.
\label{eq:og_energy}
\end{equation}
For any $r<\beta<1/L$, setting $\eta=(\beta-r)(1-L\beta)/(1+L\beta)$, $G_1=\langle g_k,y_k-x_*\rangle+r\|g_k\|^2\geq 0$ (weak Minty at $y_k$), and $G_2=L^2\|y_{k+1}-y_k\|^2-\|g_{k+1}-g_k\|^2\geq 0$ (Lipschitz continuity on $(y_k,y_{k+1})$) produces the exact instance of Eq.~\eqref{eq:proof_structure}
\[
E_k - E_{k+1} - \eta(\beta-r)\|g_k\|^2
= 2\eta\,G_1 + \frac{\beta}{L}\,G_2 + S_k,
\]
where $S_k\geq 0$ is an explicit squared remainder carrying the factor $(1-L^2\beta^2)$ (Supplementary Text~S1). On the $120^\circ$ spiral, $E_k/E_0$ drops monotonically to $0.72$ by step $2$ even as the state norm expands (Fig.~\ref{fig:fig2}A, right). Summing yields $\eta(\beta-r)\sum_{k=1}^N\|g_k\|^2\leq E_1$, driving both $F(y_k)$ and $F(w_k)$ to zero from any finite initialization; under pairwise negative comonotonicity, both sequences converge to a common zero. The stepwise identity and summed bound are mechanically verified in Lean~4 (Methods; Supplementary Table~S2).

The proof immediately locates the exact boundary: $\eta(\beta-r)>0$ requires $\beta>r$ while $S_k\geq 0$ and $\eta>0$ require $L\beta<1$, solvable if and only if $a=rL<1$. At $a\geq 1$, radial repulsion $F(x)=-Lx$ diverges for every positive step pair ($y_0=w_0>0$), matching the proof at $a=1$. For EG, the corresponding exact fixed-step range is $[0,1/2)$ \cite{gorbunov2023extragradient}. Within the finite-dimensional, unconstrained, deterministic zero-admitting class, optimizing only the proof doubles OG's certified repulsion range over EG while halving evaluations per step (related adaptive and nested schemes appear in refs.~\cite{alacaoglu2024cohypo,pethick2025inexact}).

\subsection*{Controlled proof ablation reveals a terminal-star structure and golden-ratio limit}

We next apply controlled constraint ablation to algorithm comparison and design in monotone $L$-Lipschitz problems ($a=0$, $\langle F(x)-F(y),x-y\rangle\geq 0$). Starting from $\|x_0-x_*\|\leq R$ with a fixed budget of $N$ operator evaluations to produce $x_N$ (scoring $F(x_N)$ afterward), accelerated methods achieve an $O(1/N^2)$ squared residual rate. We compare methods through the normalized worst-case constant
\[
C_N=\sup_{F,\,\|x_0-x_*\|\leq R}\frac{N^2\|F(x_N)\|^2}{L^2R^2},
\]
for which both fast extragradient (FEG) and single-call SHARP carry an asymptotic upper-bound constant of $16$ \cite{lee2021feg,li2026sharp,sohrabi2026goma}.

\begin{figure}[p]
\centering
\includegraphics[width=\textwidth,height=0.80\textheight,keepaspectratio]{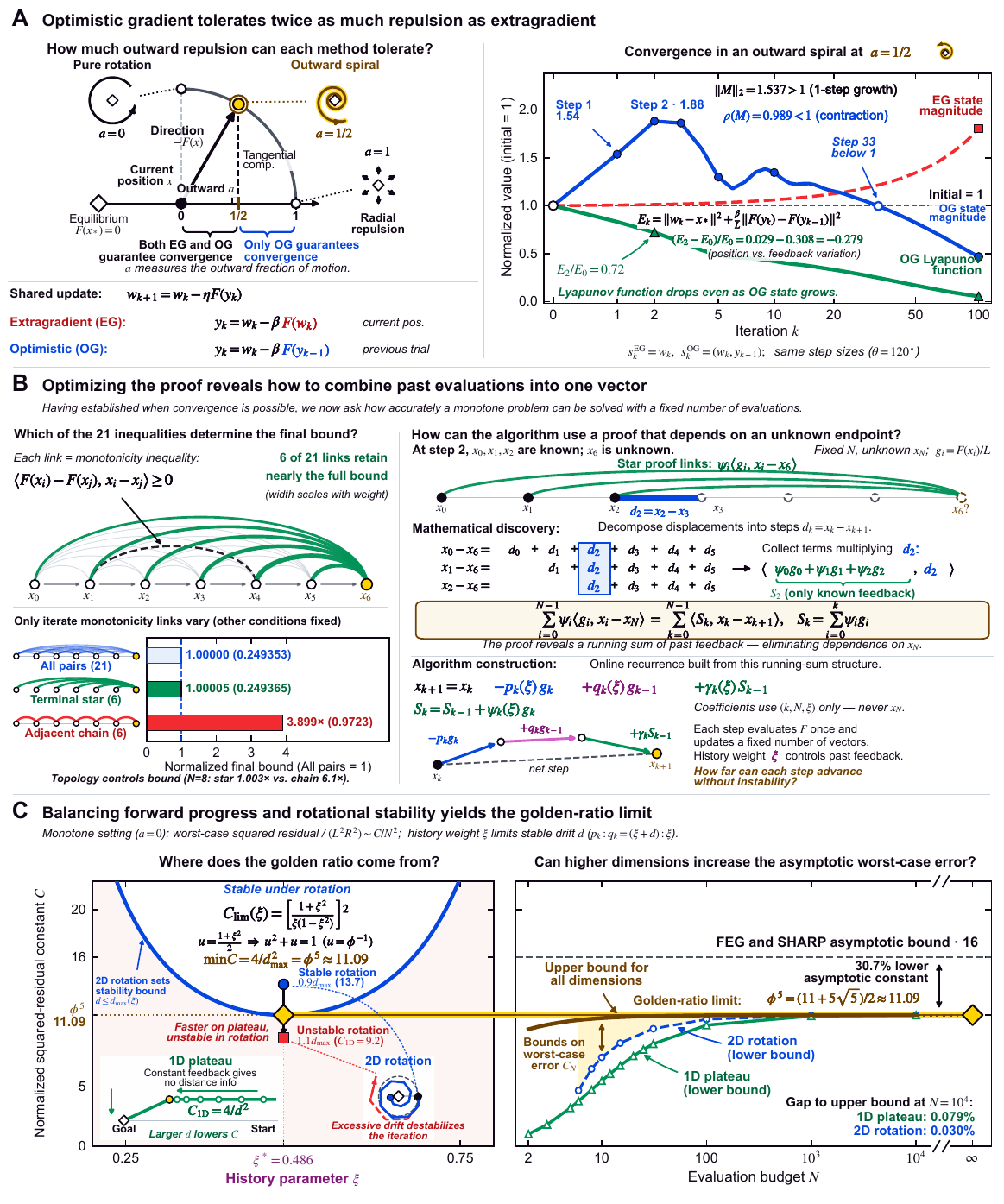}
\caption{\textbf{Proof optimization doubles the convergence range of optimistic gradient and identifies the golden-ratio limit.} (\textbf{A}) Left: unit arc parameterizing outward repulsion fraction $a$ of $-F(x)$, with pure rotation ($a=0$), outward spiral ($a=1/2$), and radial repulsion ($a=1$); EG and OG guarantee convergence on $[0,1/2)$ and $[0,1)$, respectively. Right: on the $a=1/2$ ($120^\circ$) spiral at matched step sizes, EG diverges monotonically, whereas OG's augmented state norm rises to $1.88$ ($\|M\|_2=1.537$, $\rho(M)=0.989$) while its Lyapunov energy $E_k/E_0$ falls to $0.72$ by step $2$ and decays to zero. (\textbf{B}) Left: optimized proof weights across the $21$ iterate monotonicity pairs at $N=6$ and controlled topology ablations on fixed $H$; keeping only the $6$ terminal-star links holds the bound to $1.00005\times$ the all-pairs value, whereas an adjacent chain raises it to $3.899\times$. Right: step decomposition $d_k=x_k-x_{k+1}$ and summation by parts remove dependence on the unknown endpoint $x_N$, yielding the constant-memory recursion. (\textbf{C}) Left: trade-off in the $(\xi,C)$ plane between rotational stability $C_{\mathrm{lim}}(\xi)$ and the 1D plateau $C_{\mathrm{1D}}=4/d^2$ with perturbations around $\xi^*\approx0.486$; extremality gives $u^2+u=1$ and $\min C=\phi^5\approx11.09$. Right: across budgets $N$, the all-dimension upper bound closes onto the 1D and 2D lower bounds (gap $<0.08\%$ at $N=10^4$), $30.7\%$ below the constant $16$ of FEG and SHARP.}
\label{fig:fig2}
\end{figure}

Allowing arbitrary lower-triangular history combinations $H\in\mathbb{R}^{N\times N}$ at $N=6$ and $N=8$, we jointly optimized $H$ and all pairwise monotonicity and Lipschitz multipliers via Danskin envelope gradients (Methods). At $N=6$, seven iterates generate $21$ iterate-to-iterate monotonicity pairs ($56$ inequalities total including solution and Lipschitz pairs). The optimized multipliers are sharply sparse: Lipschitz weights lie on the adjacent chain, whereas iterate monotonicity weights concentrate on the six links pointing into the final iterate $x_6$, forming a terminal star (Fig.~\ref{fig:fig2}B, left).

To verify that this topology governs the bound, we held the archived matrices $H$ fixed and re-solved the Gram dual under controlled inequality subsets in both CLARABEL and MOSEK (Methods; Supplementary Table~M2). Keeping only adjacent Lipschitz pairs, solution pairs $(*,i)$, and the terminal star reproduces the all-pairs bound within $0.00465\%$ at $N=6$ ($1.00005\times$) and $0.300\%$ at $N=8$. Replacing star monotonicity with an adjacent chain multiplies the bound to $3.899\times$ ($N=6$) and $6.135\times$ ($N=8$), and deleting only nonadjacent terminal links $(i,N)$ ($i<N-1$) more than doubles it (Fig.~\ref{fig:fig2}B, left).

Star cross-terms take the form $\psi_i\langle g_i, x_i-x_N\rangle$ (with normalized feedback $g_i=F(x_i)/L$), referencing the unknown final iterate $x_N$. Expanding each displacement into adjacent steps $d_k=x_k-x_{k+1}$ and summing by parts yields
\begin{equation}
\sum_{i=0}^{N-1}\psi_i\langle g_i,x_i-x_N\rangle
=\sum_{k=0}^{N-1}\langle S_k,\; x_k-x_{k+1}\rangle,\qquad
S_k=\sum_{i=0}^{k}\psi_i g_i .
\label{eq:star_sbp}
\end{equation}
Because every step $d_k$ pairs with the causal running sum $S_k$ of already observed feedback (Fig.~\ref{fig:fig2}B, right), this identity motivated constructing a separate constant-memory recursion,
\[
x_{k+1}=x_k-p_k(\xi)g_k+q_k(\xi)g_{k-1}+\gamma_k(\xi)S_{k-1},\qquad
S_k=S_{k-1}+\psi_k(\xi)g_k,
\]
using one new call per step and coefficients depending only on step index, budget $N$, and a single history parameter $\xi$ (Supplementary Text~S1). Unlike the archived free-history matrix $H$, this analytic recursion was designed so that its proof requires only the single solution link $(*,N)$ (Methods).

Two low-dimensional worst-case regimes fix the optimal $\xi$. On the one-dimensional saturated operator $F(x)=L\max(-h,\min(x,h))$, the drift $d$ in $p_k:q_k=(\xi+d):\xi$ governs plateau travel, giving $C_{\mathrm{1D}}=4/d^2$ at critical plateau height $h\sim 2R/(Nd)$ (Fig.~\ref{fig:fig2}C, left). On two-dimensional pure rotation ($F(x)=\mathrm{i}\mu Lx$, $|\mu|\leq 1$), however, stability of the second-order response requires every root of $w^2-[1-(\xi+d)\mathrm{i}\mu]w-\xi\mathrm{i}\mu=0$ to satisfy $|w|\leq 1$. This constraint is tightest at $|\mu|=1$ and bounds the drift by (Supplementary Text~S1)
\begin{equation}
d\leq d_{\max}(\xi)=\frac{2\xi(1-\xi^2)}{1+\xi^2},\qquad 0<\xi<1.
\label{eq:drift}
\end{equation}
Maximizing $d_{\max}(\xi)$ yields $1-4\xi^2-\xi^4=0$; setting $u=(1+\xi^2)/2$ recovers $u^2+u=1$ ($\phi=(1+\sqrt{5})/2$, $u=\phi^{-1}$), with peak drift $d_{\max}=2\phi^{-5/2}$ and candidate constant $4/d_{\max}^2=\phi^5\approx 11.09$.

Returning to Eq.~\eqref{eq:proof_structure} on the right side, terminal-star monotonicity, adjacent Lipschitz bounds, and the single link $(*,N)$ establish an all-dimension upper bound for every $N\geq 2$, bracketed below by the one-dimensional plateau:
\[
\frac{\phi^5 N^2}{(N+5)^2}\leq C_N\leq
\frac{\phi^5 N^2}{(N+\sqrt{5}/2-1)^2}.
\]
Both inequalities are verified in Lean~4 (Methods; Supplementary Table~S2). As $N$ grows, the all-dimension upper bound and the 1D and 2D lower bounds close onto one exact limit (gap $<0.08\%$ at $N=10^4$; Fig.~\ref{fig:fig2}C, right),
\begin{equation}
C_\infty=\phi^5=\frac{11+5\sqrt{5}}{2}\approx 11.09,
\label{eq:golden_constant}
\end{equation}
which is $30.7\%$ lower than the constant $16$ of FEG and SHARP (related analyses appear in refs.~\cite{yoon2024dfeg,alacaoglu2023graal}). Using entire-function theory \cite{boas1954entire,shugart2025minmax}, we further prove that no stable fixed-kernel second-order linear-response method (a class proved to contain our recursion; Methods and Supplementary Text~S1) can lower the asymptotic constant below $\phi^5$.

\subsection*{Proof-weight ablation eliminates redundant scenario sweeps in grid dispatch}

\begin{figure}[p]
\centering
\includegraphics[width=\textwidth,height=0.79\textheight,keepaspectratio]{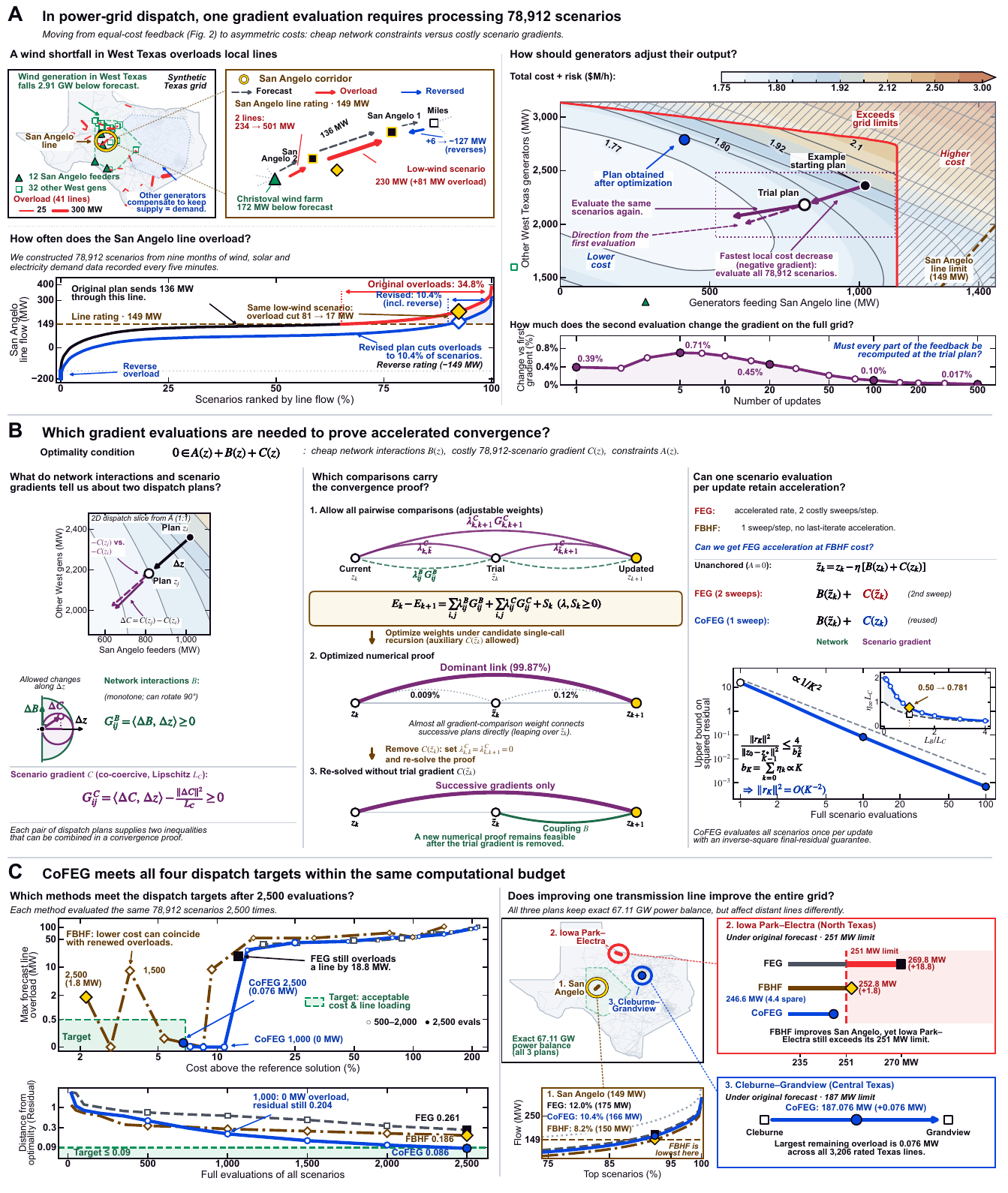}
\caption{\textbf{Proof-weight ablation enables accelerated grid dispatch with one sweep over 78,912 scenarios per iteration.} (\textbf{A}) Uncertainty-aware dispatch on the 2,000-bus synthetic Texas grid. Top left and inset: a $2.91\;\mathrm{GW}$ West Texas wind drop pushes flow on the $149\;\mathrm{MW}$ San Angelo line from $136$ to $230\;\mathrm{MW}$ while an adjacent line reverses. Bottom left: ranked flow across $78{,}912$ 5-minute scenarios; rescheduling reduces overload frequency from $34.8\%$ to $10.4\%$. Top right: two-dimensional cost-and-risk slice illustrating scenario sweeps. Bottom right: relative gradient change between trial and base iterates peaks at $0.71\%$ and decays to $0.017\%$ by update $500$. (\textbf{B}) Proof-driven discovery. Left: monotone coupling $B$ versus cocoercive scenario gradient $C$. Middle: dual-weight optimization across $(z_k,\tilde z_k,z_{k+1})$ places $99.87\%$ of the gradient weight on the direct $(z_k,z_{k+1})$ link; removing $C(\tilde z_k)$ and re-solving preserves feasibility. Right: FEG (two sweeps) versus CoFEG (one sweep), analytic $O(K^{-2})$ bound, and step-limit inset ($L_C\eta$ expands from $0.50$ to $0.781$ at $L_B=L_C$). (\textbf{C}) Equal-budget comparison at $2{,}500$ scenario evaluations. Left: cost gap, maximum forecast overload, and optimality residual; only CoFEG meets all four targets (residual $0.086$, max overload $0.076\;\mathrm{MW}$). Right: power-balanced schedules across three corridors; FBHF overloads Iowa Park--Electra by $1.8\;\mathrm{MW}$, whereas CoFEG caps the worst overload across all $3{,}206$ rated lines at $0.076\;\mathrm{MW}$.}
\label{fig:fig3}
\end{figure}

In many scientific computing workloads, different operator terms carry vastly unequal computational costs. In uncertainty-aware power-grid dispatch on the 2,000-bus synthetic Texas grid \cite{birchfield2017activsg}, nine months of 5-minute weather and load data generate $78{,}912$ scenarios. Deterministic schedules based on a single forecast suffer severe line overloads and flow reversals during low-wind events, whereas multi-scenario distributionally robust dispatch cuts overload frequency on the representative San Angelo corridor from $34.8\%$ to $10.4\%$ (Fig.~\ref{fig:fig3}A, left), a trend verified out-of-sample on the public RTS-GMLC benchmark \cite{barrows2020rtsgmlc} (Supplementary Table~S7).

Formulating dispatch and dual variables jointly as $z$ yields the three-operator inclusion $0\in A(z)+B(z)+C(z)$, where $A$ encodes binding generator and thermal limits, $B$ captures inexpensive network coupling, and $C$ evaluates the expensive gradient across all $78{,}912$ scenarios (Fig.~\ref{fig:fig3}A, top right). Across iterations, the scenario gradient changes by at most $0.71\%$ between the base iterate $z_k$ and trial iterate $\tilde z_k$ (Fig.~\ref{fig:fig3}A, bottom right). Standard accelerated FEG nonetheless sweeps all scenarios twice per step, at $z_k$ and $\tilde z_k$, whereas the single-sweep splitting method FBHF \cite{bricenoarias2018fbhf} lacks an $O(K^{-2})$ accelerated last-iterate guarantee. Because small empirical differences cannot certify worst-case convergence, we used Eq.~\eqref{eq:proof_structure} to test whether an accelerated proof requires $C(\tilde z_k)$.

Separating operator properties gives monotone $L_B$-Lipschitz conditions $G_{ij}^B=\langle\Delta B,\Delta z\rangle\geq 0$ (which permit pure rotation) alongside stronger $1/L_C$-cocoercivity conditions $G_{ij}^C=\langle\Delta C,\Delta z\rangle-\|\Delta C\|^2/L_C\geq 0$ (Fig.~\ref{fig:fig3}B, left). Restricting the update to one call to $C$ per step while exposing the unused trial gradient $C(\tilde z_k)$ to the proof, we optimized all pairwise weights among $(z_k,\tilde z_k,z_{k+1})$:
\[
E_k - E_{k+1} = \sum_{i,j}\lambda_{ij}^B G_{ij}^B + \sum_{i,j}\lambda_{ij}^C G_{ij}^C + S_k.
\]
The resulting SDP places $99.87\%$ of the cocoercivity weight on the direct link connecting $z_k$ to $z_{k+1}$, leaving only $0.009\%$ and $0.12\%$ on the two links touching $C(\tilde z_k)$ and keeping normalized $S_k$ entries for $C(\tilde z_k)$ below $0.3\%$ (Methods; Supplementary Fig.~S3). Zeroing both tiny weights, removing $C(\tilde z_k)$ altogether, and re-solving preserves proof feasibility (Fig.~\ref{fig:fig3}B, middle).

This ablation produces CoFEG, an accelerated single-sweep method that recomputes only inexpensive network coupling at $\tilde z_k$ and reuses $C(z_k)$ (shown for $A=0$):
\[
\mathrm{FEG}:\quad B(\tilde z_k)+C(\tilde z_k),\qquad
\mathrm{CoFEG}:\quad B(\tilde z_k)+C(z_k).
\]
Sparse symbolic regression across coupling ratios $L_B/L_C$ (Methods) and analytic derivation give the asymptotic monotone step-size boundary
\begin{equation}
L_B^2\eta^2+\tfrac{1}{2}L_C\eta=1,
\label{eq:cofeg_law}
\end{equation}
which strictly exceeds the lumped bound on $B+C$ and approaches twice it when $C$ dominates. Although FBHF shares this asymptotic limit, CoFEG weights residuals by the accumulated step sum $b_K=\sum_{k=0}^{K-1}\eta_k$ (starting from $(L_B+L_C)\eta_0\leq 1$; Supplementary Text~S4), yielding $\|r_K\|^2/\|z_0-z_*\|^2\leq 4/b_K^2$ for $r_K\in A(z_K)+B(z_K)+C(z_K)$, an $O(K^{-2})$ last-iterate bound from one scenario sweep per step (Fig.~\ref{fig:fig3}B, right). Finite-step decay and the residual bound are verified in Lean~4 (Methods; related three-operator work in ref.~\cite{zong2026threeop}). Nonmonotone extension requires a combined weak-Minty condition on the sum $A+B+C$.

Under a controlled equal budget of $2{,}500$ full-scenario evaluations on the synthetic Texas grid, only CoFEG satisfies all four operational metrics simultaneously (cost gap, power balance, thermal loading, and optimality residual; Fig.~\ref{fig:fig3}C, left; Supplementary Table~S8). Paying two sweeps per step halves FEG's iteration count, leaving $18.8\;\mathrm{MW}$ peak overload; FBHF lowers cost and performs best on San Angelo yet permits $1.8\;\mathrm{MW}$ overloads to persist on Iowa Park--Electra at termination; CoFEG caps the worst overload across all $3{,}206$ rated lines at $0.076\;\mathrm{MW}$ (residual $0.086$; Fig.~\ref{fig:fig3}C, right) and reduces 95th-percentile West Texas wind reserve shortfalls at matched wall-clock time (Supplementary Table~S8). Comparative fairness also delimits CoFEG's advantage: when coupling is purely linear, PD3O \cite{yan2018pd3o} and FBHF reach smaller cost gaps within the same budget, whereas CoFEG requires no linearity assumption to combine one sweep per step, $O(K^{-2})$ last-iterate acceleration, and gridwide thermal security.

\subsection*{Separating proof partitioning from physical limits in continental-grid stability}

\begin{figure}[p]
\centering
\includegraphics[width=\textwidth,height=0.77\textheight,keepaspectratio]{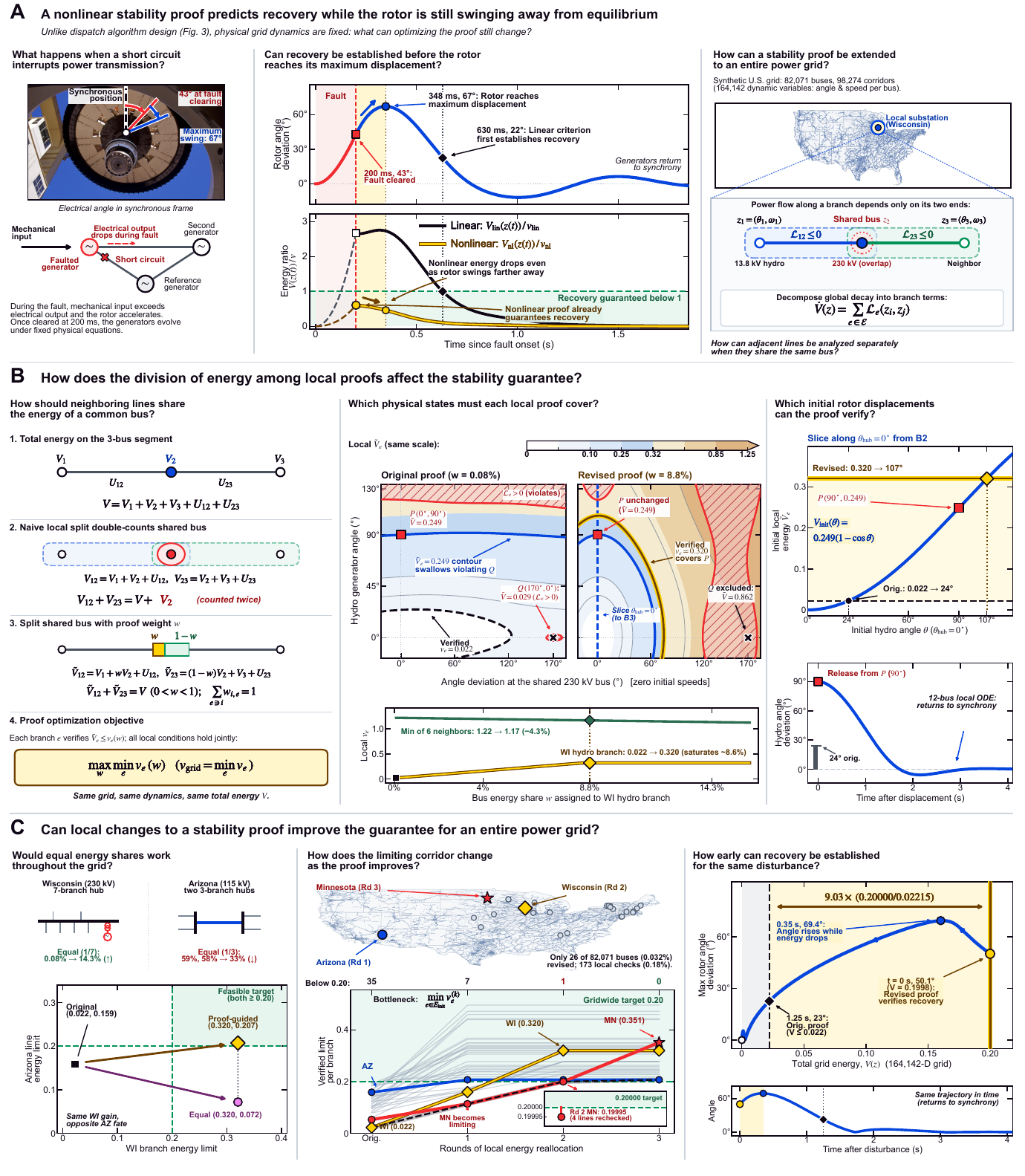}
\caption{\textbf{Reorganizing the stability proof expands the numerically verified continental-grid energy threshold 9.03-fold with physics and energy function fixed.} (\textbf{A}) Left and middle: $200\;\mathrm{ms}$ three-phase fault on the lossy three-machine model. At clearing, the rotor reaches $43^\circ$ and swings to $67^\circ$ at $348\;\mathrm{ms}$; the optimized nonlinear energy ratio is already below $1$ and falling at clearing, certifying recovery well before the linear criterion ($630\;\mathrm{ms}$, $22^\circ$). Right: zooming from the $82{,}071$-bus synthetic U.S.\ grid to a three-bus neighborhood shows corridorwise dissipation $\dot V(z)=\sum_{e\in\mathcal E}\mathcal L_e(z_i,z_j)$ and hub overlap at a $230\;\mathrm{kV}$ bus. (\textbf{B}) Left: nodal weight splitting $\sum_{e\ni i}w_{i,e}=1$ yields the proof-optimization problem $\max_w\min_e v_e(w)$. Middle: zero-speed phase-angle plane of the Wisconsin hydro spur for original ($w=0.08\%$) versus revised ($w=8.8\%$) weights. Point $P=(0^\circ,90^\circ)$ keeps constant energy $0.249$; at $0.08\%$, the contour encloses violating point $Q=(170^\circ,0^\circ)$ ($\mathcal L_e>0$), capping $v_e$ at $0.022$. At $8.8\%$, $Q$ rises to $0.862$ and exits, lifting $v_e$ to $0.320$ while the six neighbors' minimum dips only $4.3\%$ ($1.22$ to $1.17$, bottom curve). Right: the $\theta_{\mathrm{hub}}=0^\circ$ slice widens verified angle from $24^\circ$ to $107^\circ$, with 12-bus recovery from $P(90^\circ)$. (\textbf{C}) Left: Wisconsin versus Arizona hubs; equal sharing drops Arizona to $0.072$, whereas proof-guided allocation raises both above $0.20$. Middle: the $26$ revised U.S.\ buses ($0.032\%$) and three-round elimination of the $35$ failing lines (inset: Minnesota reaches $0.19995$ in round $2$, leaving $4$ local rechecks in round $3$). Right: global-energy versus peak-angle projection of the $164{,}142$-dimensional disturbance comparing original ($0.02215$, dashed black) and revised ($0.20000$, gold, $9.03\times$) boundaries; the revised proof certifies recovery at $t=0\;\mathrm{s}$ ($50.1^\circ$) rather than $1.25\;\mathrm{s}$ ($23^\circ$), with time traces below. Rotor photograph in (A): U.S.\ Bureau of Reclamation (Davis Dam Unit~4, Wikimedia Commons).}
\label{fig:fig4}
\end{figure}

In our final test, the physical equations cannot be redesigned at all: after a short circuit clears, generator rotor dynamics are fixed by the network. On a lossy three-machine model subjected to a $200\;\mathrm{ms}$ three-phase fault, the faulted rotor reaches $43^\circ$ at clearing and keeps swinging outward to $67^\circ$ before resynchronizing (Fig.~\ref{fig:fig4}A, left and middle). Time-domain integration verifies one trajectory at a time \cite{overbye2022eastwest}, whereas certifying an entire region of attraction requires a Lyapunov energy function $V(z)$ with $\dot V(z)<0$ inside $V(z)\leq v_0$. Line resistance breaks lossless energy criteria while linearization misses large swings \cite{varaiya1985direct,chiang1995direct,chiang1994bcu}. Lifting each machine's angle into exact unit-circle coordinates $(\sin\theta_i, 1-\cos\theta_i, \omega_i)$ subject to $\sin^2\theta_i+\cos^2\theta_i=1$ casts the swing equations into exact polynomials without truncation; alternating energy and Putinar SOS proof optimization via Eq.~\eqref{eq:proof_structure} \cite{tan2008sos,anghel2013power,anderson2015sos,tacchi2018pscc} (Methods) roughly doubles certified critical clearing time over linearization (Supplementary Table~S5). At clearing ($200\;\mathrm{ms}$), normalized energy is already below $1$ and falls throughout the outward swing (Fig.~\ref{fig:fig4}A, middle), paralleling OG's decreasing Lyapunov energy under transient state growth.

To test pure proof optimization when even the global energy function $V(z)$ is held fixed, we analyzed the 82,071-bus, 98,274-corridor synthetic continental U.S.\ AC grid \cite{birchfield2017activsg} (164,142-dimensional state). Dense SOS is intractable at this scale, so we exploit transmission-graph sparsity \cite{zheng2021chordal,kundu2015vector} to decompose global dissipation corridor by corridor, $\dot V(z)=\sum_{e\in\mathcal E}\mathcal L_e(z_i,z_j)$ (Fig.~\ref{fig:fig4}A, right). To prevent double-counting nodal energy $V_i$ at shared hubs, each corridor $e=(i,j)$ receives positive bus-energy shares $w_{i,e}$ alongside its line potential $U_{ij}$:
\begin{equation}
\widetilde V_e=w_{i,e}V_i+w_{j,e}V_j+U_{ij},\qquad
\sum_{e\ni i}w_{i,e}=1,\quad w_{i,e}>0,
\label{eq:grid_split}
\end{equation}
together with zero-sum virtual flux corrections at shared buses that leave global $\dot V$ strictly unchanged (Methods). Each six-variable corridor SDP returns a local threshold $v_e(w)$; because $\widetilde V_e\geq 0$ and $\sum_e\widetilde V_e=V$, verifying $V\leq v_{\mathrm{grid}}=\min_e v_e(w)$ guarantees $\widetilde V_e\leq v_e(w)$ on every corridor and sums to global dissipation. Holding network physics, equations, and global $V(z)$ fixed, improving the stability guarantee reduces purely to optimizing the proof partition (Fig.~\ref{fig:fig4}B, left):
\begin{equation}
\max_w\;\min_{e\in\mathcal E} v_e(w).
\label{eq:grid_maxmin}
\end{equation}

Under baseline admittance-proportional sharing, nearly all $98{,}274$ corridors pass immediately, yet a small $13.8\;\mathrm{kV}$ Wisconsin hydro spur attached to a seven-branch $230\;\mathrm{kV}$ hub caps the continental threshold at $0.02215$. The zero-speed phase-angle slice in Fig.~\ref{fig:fig4}B reveals a purely geometric effect of the proof partition: receiving only $0.08\%$ of hub energy stretches the local energy contours horizontally until they enclose an extreme hub-angle point $Q=(170^\circ,0^\circ)$ inside the local violation region ($\mathcal L_e>0$), capping $v_e$ at $0.022$ ($24^\circ$ along $\theta_{\mathrm{hub}}=0^\circ$). Raising the hub share to $8.8\%$ steepens the hub axis, expels $Q$, and expands $v_e$ more than $14$-fold to $0.320$ ($107^\circ$), covering disturbance $P=(0^\circ,90^\circ)$ (recovery confirmed by 12-bus simulation) while the six neighboring corridors' minimum dips by only $4.3\%$ ($1.22$ to $1.17$; Fig.~\ref{fig:fig4}B, middle and right). Three controlled ablations confirm the bottleneck belongs to the proof rather than hardware (Supplementary Table~S10): the spur survives larger simulated angle shocks than strongly coupled lines whose initial proof thresholds are over $20$-fold higher; merging it with one neighbor into a three-bus SOS proof likewise raises its threshold $14.38$-fold; yet tripling physical damping or droop at fixed weights yields zero gain.

Uniform equal sharing ($1/d_i$) does not generalize: it rescues Wisconsin but weakens a three-branch Arizona hub, cutting its threshold from $0.159$ to $0.072$ (Fig.~\ref{fig:fig4}C, left). By contrast, three rounds of targeted proof-guided reallocation adjust just $26$ of $82{,}071$ buses ($0.032\%$; $173$ incident-corridor rechecks) and eliminate all $35$ initial corridor failures at target $0.20000$ ($35\to 7\to 1\to 0$; Fig.~\ref{fig:fig4}C, middle; Methods). With grid physics and global $V(z)$ untouched, the numerically verified uniform threshold expands $9.03$-fold (maximum MOSEK certificate residual $4.00\times 10^{-7}$, minimum Gram eigenvalue $6.02\times 10^{-11}$; Methods). On the same $164{,}142$-dimensional continental disturbance, the original proof waits $1.25\;\mathrm{s}$ until the rotor swings back to $23^\circ$, whereas the reweighted proof confirms continental resynchronization at $t=0\;\mathrm{s}$ ($50.1^\circ$) while the rotor is still swinging away from equilibrium (Fig.~\ref{fig:fig4}C, right).

\section*{Discussion}

In numerical optimization and dynamical-system analysis, theoretical guarantees often fall well short of observed behavior, whether in a first-order method's tolerance to nonmonotonicity, the evaluation cost of an accelerated splitting scheme, or the disturbance margin certified on a large network. Our results show how proof optimization turns such gaps into testable hypotheses through a reusable three-step comparative workflow.

First, holding the candidate method or physical model fixed and optimizing over proof weights or partitions isolates proof conservatism from true system limitations. Both the doubled convergence range of optimistic gradient and the $9.03$-fold stability expansion on the continental U.S.\ grid emerged without modifying a single algorithmic step or physical equation. Second, when optimal proof weights are sparse, controlled ablation (zeroing weak weights, removing targeted conditions or expensive evaluations, and re-solving the convex dual) provides a direct test of which structures matter. That protocol identified the terminal-star topology behind the $\phi^5$ constant-memory method and proved that trial-point scenario sweeps could be eliminated in CoFEG. Third, pairing right-hand-side proofs with explicit worst-case instances on the left certifies when a limit has truly been reached, as at $a=1$ for OG and $\phi^5$ for stable second-order linear-response methods.

Reusing this workflow responsibly requires respecting three methodological boundaries. First, when pairwise inequalities form a relaxation rather than an exact interpolation characterization (as in monotone $L$-Lipschitz operators), SDP bounds remain valid upper bounds but require separate counterexamples to establish tightness. Second, formal certification and finite-precision numerical verification represent distinct evidentiary tiers: our algebraic algorithm proofs are mechanically checked in Lean~4 using only standard axioms, whereas the 98,274 corridor SOS checks on the 82,071-bus grid are double-precision MOSEK certificates audited by monomial residuals and minimum eigenvalues; bridging large-scale numerical SOS to exact rational certification remains an important computational goal. Third, fair method comparison must delineate domain boundaries: CoFEG offers clear gains under nonlinearly coupled multi-scenario dispatch, yet linear-coupling methods such as PD3O remain faster on purely linear problems, and whether general constant-memory single-call methods can break $\phi^5$ remains open. Within these limits, treating proofs directly as optimization objects offers a practical way to compare methods, tighten bounds, and guide new constructions across computational science.

\section*{Methods}

Every study in this paper instantiates the single nonnegative proof decomposition of Eq.~\eqref{eq:proof_structure}, $\tau - E(z;\theta) = \sum_i \lambda_i G_i(z) + S(z)$, by specifying three modular components: the representation of system states and admissibility conditions $G_i(z)\geq 0$, the tractable cone containing the nonnegative remainder $S(z)$, and the proof degrees of freedom (inequality multipliers $\lambda_i$, local decomposition weights $w$, or outer parameters $\theta$). The five subsections below develop this framework progressively: from its scalar polynomial base case (Fig.~\ref{fig:fig1}), to its dimension-free Gram-matrix lifting and outer envelope sensitivity, to sparse-multiplier ablation and witness matching for algorithm discovery (Figs.~\ref{fig:fig2} and \ref{fig:fig3}), to its polynomial sum-of-squares and compositional network-partition extension for continuous-time dynamics (Fig.~\ref{fig:fig4}), and finally to the two-tier verification hierarchy auditing all resulting certificates.

\subsection*{Scalar base case: separating parameter choice from proof optimization}

The core distinction between changing a system and optimizing its proof appears already in the simplest univariate instantiation of Eq.~\eqref{eq:proof_structure} (Fig.~\ref{fig:fig1}). Consider one gradient-descent step on the one-dimensional quadratic family $V_\kappa(x)=\kappa x^2/2$ with unknown curvature $\kappa\in[1,2]$. Starting from $x_0=1$ with positive step size $\eta$, one update reaches $x_1=1-\eta\kappa$ with squared error $E(\eta,\kappa)=(1-\eta\kappa)^2$ (Fig.~\ref{fig:fig1}A). Because $E$ is convex in $\kappa$, the worst case occurs at $\kappa=1$ or $\kappa=2$ (and repeated steps diverge for $\eta>1$). Balancing endpoints via $1-\eta=-(1-2\eta)$ yields the unique optimal step size $\eta^*=2/3$, symmetric landing points $\pm 1/3$, and worst-case squared error $1/9$ (Fig.~\ref{fig:fig1}B).

Fixing $\theta=\eta=2/3$ and instantiating Eq.~\eqref{eq:proof_structure} over univariate polynomials encodes $\kappa\in[1,2]$ as the nonnegative quadratic condition $G(\kappa)=(\kappa-1)(2-\kappa)\geq 0$, rewriting the certificate as $E(\kappa)+\lambda G(\kappa)+S_\lambda(\kappa)=\tau$. Stacking $\lambda G(\kappa)$ onto $E(\kappa)$ yields
\[
E(\kappa)+\lambda G(\kappa)=\frac{\lambda}{4}-\left(\lambda-\frac{4}{9}\right)\left(\kappa-\frac{3}{2}\right)^2,
\]
centered at $\kappa=3/2$ (Fig.~\ref{fig:fig1}C). Inside $[1,2]$, $G\geq 0$ lifts the combined curve so any $\tau$ above its peak remains valid; outside $[1,2]$, $G<0$ bends the tails down. No finite upper bound exists for $\lambda<4/9$. At $\lambda^*=4/9$, the quadratic terms cancel identically, the nonnegative remainder $S_{\lambda^*}(\kappa)$ vanishes everywhere, and Eq.~\eqref{eq:proof_structure} reduces to the exact identity
\begin{equation}
\frac{1}{9}-\left(1-\frac{2\kappa}{3}\right)^2=\frac{4}{9}(\kappa-1)(2-\kappa),
\label{eq:toy_proof}
\end{equation}
tightening the bound from $2/9$ (at $\lambda=8/9$) through $1/6$ (at $\lambda=2/3$) down to $1/9$ without altering any landing point. Scaling this procedure to infinite-dimensional iterative algorithms and high-dimensional nonlinear networks keeps Eq.~\eqref{eq:proof_structure} unchanged and lifts only how $G_i(z)$ and $S(z)$ are represented inside semidefinite cones.

\subsection*{Hilbert-space lifting via Gram-matrix semidefinite programming and envelope sensitivities}

To lift Eq.~\eqref{eq:proof_structure} from a scalar curvature parameter $\kappa$ to an iterative algorithm in an arbitrary real Hilbert space $\mathcal{H}$ with evaluation budget $N$ and dimensionless parameters $\theta$, we stack the initial point $z_0$, iterates $z_1,\dots,z_N$, operator evaluations $v_k$, and an equilibrium $z_*$ as columns of $P(\theta)$ and form the positive semidefinite Gram matrix $\Gamma=P(\theta)^\top P(\theta)\succeq 0$ \cite{taylor2017pep,ryu2020ospep}. Each pairwise operator condition (weak Minty, monotonicity, $L$-Lipschitz continuity, or $1/L_C$-cocoercivity) becomes a linear trace inequality $\mathrm{Tr}(A_m(\theta)\Gamma)\leq 0$, replacing the scalar $G(\kappa)\geq 0$. Normalizing $\mathrm{Tr}(A_0\Gamma)=\|z_0-z_*\|_2^2\leq 1$ and writing the final squared residual as $\mathrm{Tr}(W(\theta)\Gamma)=\|r_N\|_2^2$ converts Eq.~\eqref{eq:minimax_equiv} into the primal--dual semidefinite program (SDP)
\begin{equation}
\begin{aligned}
J(\theta)
&= \max_{\Gamma\succeq 0}\;\bigl\{\mathrm{Tr}(W(\theta)\Gamma) : \mathrm{Tr}(A_0\Gamma)\leq 1,\; \mathrm{Tr}(A_m(\theta)\Gamma)\leq 0\bigr\} \\
&= \min_{\tau_0\geq 0,\,\lambda_m\geq 0}\;\Bigl\{\tau_0 : \tau_0 A_0 + \sum_m \lambda_m A_m(\theta) - W(\theta)\succeq 0\Bigr\}.
\end{aligned}
\label{eq:methods_pep}
\end{equation}
In this lifting, the nonnegative remainder $S(z)$ of Eq.~\eqref{eq:proof_structure} becomes the quadratic form $\mathrm{Tr}(M_{\mathrm{SOS}}\Gamma)\geq 0$ defined by the dual slack matrix $M_{\mathrm{SOS}}(\theta,\lambda)=\tau_0 A_0+\sum_m\lambda_m A_m(\theta)-W(\theta)\succeq 0$, certifying $\tau_0\|z_0-z_*\|_2^2-\|r_N\|_2^2 = \mathrm{Tr}(M_{\mathrm{SOS}}\Gamma)-\sum_m\lambda_m\mathrm{Tr}(A_m(\theta)\Gamma)\geq 0$ independently of Hilbert-space dimension. Inner SDPs are solved with MOSEK and cross-checked with the open-source solver CLARABEL. For classes with exact interpolation characterizations (such as cocoercive or general maximally monotone operators), Eq.~\eqref{eq:methods_pep} is tight under strong duality; for monotone (or negatively comonotone) $L$-Lipschitz operators, pairwise inequalities form a valid relaxation whose tightness is verified separately through explicit low-dimensional witnesses.

When algorithm parameters $\theta$ are also freed (the infinite-dimensional counterpart of Fig.~\ref{fig:fig1}B), uniqueness of the inner primal--dual pair $(\Gamma^*,\lambda^*)$ allows Danskin's envelope theorem \cite{danskin1966} to differentiate the optimal proof bound $J(\theta)$ directly at frozen $(\Gamma^*,\lambda^*)$:
\begin{equation}
g_\theta = \nabla_\theta J(\theta) = \mathrm{Tr}\bigl((\nabla_\theta W(\theta))\Gamma^*\bigr) - \sum_m \lambda_m^*\mathrm{Tr}\bigl((\nabla_\theta A_m(\theta))\Gamma^*\bigr).
\label{eq:methods_danskin}
\end{equation}
For fixed-step optimistic gradient (Fig.~\ref{fig:fig2}A), solving Eq.~\eqref{eq:methods_pep} at fixed $(\beta,\eta)$ with augmented state $(w_k-x_*, g_k-g_{k-1})$ directly yields the one-step Lyapunov energy Eq.~\eqref{eq:og_energy} and exact four-term square completion without altering the update rule.

\subsection*{Comparative ablation of sparse multipliers and witness matching}

Moving beyond scalar bound evaluation, our comparative workflow uses the optimal dual multipliers $\lambda^*$ of Eq.~\eqref{eq:methods_pep} as structural probes: because dual solutions need not be unique, small weights are treated as hypotheses and tested by fixing $\theta$, deleting targeted inequalities or auxiliary evaluations, re-solving Eq.~\eqref{eq:methods_pep}, and matching the resulting upper bound with explicit low-dimensional witnesses. The same ablation protocol drives both algorithm-discovery studies in Figs.~\ref{fig:fig2} and \ref{fig:fig3}.

In the single-operator monotone $L$-Lipschitz setting ($L=1$; Fig.~\ref{fig:fig2}B,C), we parameterized lower-triangular history matrices $H\in\mathbb{R}^{N\times N}$ ($x_{k+1}=x_0-\sum_{j=0}^k H_{k,j}F(x_j)$) and applied BFGS driven by Eq.~\eqref{eq:methods_danskin} over all $\binom{N+2}{2}$ unordered monotonicity and Lipschitz pairs on $\{*,0,1,\dots,N\}$. Local BFGS search yields candidate matrices $H$ rather than globally optimal guarantees; the archived $N=6$ ($56$ inequalities, all-pairs unscaled bound $\tau_6^*=0.249353$, $N^2\tau_6^*=8.9767$) and $N=8$ ($90$ inequalities, $\tau_8^*=0.147545$, $N^2\tau_8^*=9.4429$) candidates exhibit sharp multiplier sparsity, with nonadjacent Lipschitz multipliers $\leq 5.38\times 10^{-8}$ ($N=6$) and $\leq 2.37\times 10^{-5}$ ($N=8$), and intermediate non-terminal monotonicity multipliers $\leq 3.07\times 10^{-5}$ ($N=6$) and $\leq 2.83\times 10^{-4}$ ($N=8$). Holding both the archived matrices $H$ and the separately constructed constant-memory analytic matrices $H$ fixed, we re-solved Eq.~\eqref{eq:methods_pep} in CLARABEL and re-verified all feasible entries in MOSEK across five controlled constraint sets (Supplementary Table~M2): (i) all pairs; (ii) adjacent Lipschitz + terminal star $(i,N)$ + all root links $(*,i)$; (iii) adjacent Lipschitz + terminal star + $(*,N)$ only; (iv) adjacent Lipschitz + adjacent-chain monotonicity + all $(*,i)$; and (v) all pairs minus early terminal links $(i,N)$ ($i<N-1$). For the archived free-history $H$, set (ii) matches set (i) to $0.249365$ vs.\ $0.249353$ ($N=6$) and $0.147987$ vs.\ $0.147545$ ($N=8$), whereas set (iv) increases the bound to $0.972265$ ($N=6$) and $0.905248$ ($N=8$), set (v) raises it to $0.548362$ ($N=6$) and $0.369062$ ($N=8$), and set (iii) grows to $70.413224$ ($N=6$) or is unverified ($N=8$). By contrast, the separately constructed zero-slack constant-memory algorithm over $\mathbb{Q}(\xi^*)$ ($\xi^*=\phi^{-3/2}$, $r_\phi=\phi^{-1}$, $s=\sqrt{5}/2$, $t_k=N-1-k+s$, closing step $p_{N-1}=\xi^*/r_\phi$, $q_{N-1}=d/2$, $\gamma_{N-1}=1/(2\xi^*)$; Supplementary Text~S1) requires only set (iii), giving unscaled bounds $0.289118$ ($N=6$) and $0.166655$ ($N=8$) and matching $\phi^5$ asymptotically to within $0.08\%$ ($1$D witness) and $0.03\%$ ($2$D witness) at $N=10^4$. To establish the matching lower bound on stable fixed-kernel second-order linear-response methods, differencing consecutive updates eliminates the accumulator $S_{k-1}$ and yields normalized displacement polynomials obeying the fixed kernel $D_k=(1-P\zeta_0)D_{k-1}+\xi\zeta_0 D_{k-2}$ ($P=\xi+d$), confirmed numerically across $315$ $(N,\mu)$ combinations to maximum error $4.41\times 10^{-15}$; applying Bernstein's inequality \cite{boas1954entire} to the weak-$*$ limit entire function of exponential type $\leq d/2$ enforces $C_\infty\geq 4/d^2\geq\phi^5$ (Supplementary Text~S1).

Applying the same ablation protocol to three-operator splitting (Fig.~\ref{fig:fig3}B) tests evaluation redundancy rather than iterate pairing. At balanced coupling ($L_B=L_C=1$, $k=100$, $\eta=0.78$), we solved the one-step potential form of Eq.~\eqref{eq:methods_pep} while retaining the unused lookahead gradient $\tilde C=C(\tilde z_k)$ as an auxiliary variable inside the pairwise cocoercivity inequalities on $(z_k,\tilde z_k,z_{k+1})$. Optimal cocoercivity weights place $99.87\%$ on $(z_k,z_{k+1})$, $0.009\%$ on $(z_k,\tilde z_k)$, and $0.12\%$ on $(\tilde z_k,z_{k+1})$, while the entire row and column of $\tilde C$ in the normalized dual matrix $|M_{\mathrm{SOS}}|$ stay below $0.3\%$ (peak $<0.21\%$; Supplementary Fig.~S3); dropping $\tilde C$ completely and re-solving preserves feasibility. Sparse symbolic regression across ten coupling ratios $L_B/L_C\in[0.05,4.0]$ recovers $0.50034\,L_C\eta + 0.99926\,L_B^2\eta^2=1$ (root-mean-square error $1.35\times 10^{-4}$), yielding the exact analytic law Eq.~\eqref{eq:cofeg_law} and its finite-step schedule (Supplementary Text~S4). To test the resulting single-sweep algorithm under realistic asymmetric costs (Fig.~\ref{fig:fig3}A,C), we mapped $78{,}912$ 5-minute wind, solar, and load scenarios onto the 2,000-bus synthetic Texas grid \cite{birchfield2017activsg} ($3{,}206$ rated corridors) in a distributionally robust reserve and flow-security formulation $0\in A(z)+B(z)+C(z)$, comparing FEG, FBHF, and CoFEG from the identical initial schedule at a matched budget of $2{,}500$ full-scenario gradient evaluations (with matched wall-clock comparisons and out-of-sample RTS-GMLC validation \cite{barrows2020rtsgmlc} in Supplementary Tables~S7 and S8).

\subsection*{Polynomial sum-of-squares lifting and compositional proof partitioning for networked dynamics}

To apply Eq.~\eqref{eq:proof_structure} to continuous-time stability of nonlinear physical networks (Fig.~\ref{fig:fig4}), we keep the exact nonnegative certificate structure while lifting the remainder cone from quadratic Gram forms to quartic polynomial sums of squares $\Sigma[z]$ via Putinar's Positivstellensatz \cite{putinar1993,parrilo2003sos}. For an $N_{\mathrm{gen}}$-machine lossy AC swing system ($m=N_{\mathrm{gen}}-1$ relative angles $u_i$ with respect to reference bus $0$), unit-circle coordinates $s_i=\sin u_i$ and $c_i=1-\cos u_i$ form the lifted $3m$-dimensional state $z=(s,c,\omega)$ constrained to $h_i(z)=s_i^2+c_i^2-2c_i=0$, converting trigonometric swing equations into exact polynomials $\dot s_i=(1-c_i)\omega_i$ and $\dot c_i=s_i\omega_i$ without truncation. Positive invariance and attraction of $\Omega_{v_0}=\{z:V(z)\leq v_0,\; h_i(z)=0\}$ then take the Putinar SOS instance of Eq.~\eqref{eq:proof_structure}:
\begin{equation}
\begin{aligned}
V(z) - \varepsilon_{\mathrm{pos}}\|z\|_2^2 - \sum_{i=1}^m p_i(z)h_i(z) &\in \Sigma[z], \\
-\dot V(z) - \varepsilon_{\mathrm{dec}}\|z\|_2^2 - \sigma_1(z)\bigl(v_0-V(z)\bigr) - \sum_{i=1}^m q_i(z)h_i(z) &\in \Sigma[z],
\end{aligned}
\label{eq:methods_putinar}
\end{equation}
with $\varepsilon_{\mathrm{pos}}=\varepsilon_{\mathrm{dec}}=10^{-4}$, SOS multiplier $\sigma_1(z)\in\Sigma[z]$, and manifold polynomials $p_i, q_i$. On small-to-medium regional grids (Fig.~\ref{fig:fig4}A), four to six rounds of bilinear alternation optimize $(V, v_0)$ against multipliers, and decomposing $-\dot V(z)$ along transmission-graph cliques cuts scalar variables from $O(N_{\mathrm{gen}}^4)$ to $O(N_{\mathrm{gen}}^2+|E|)$ (Supplementary Table~S5).

At continental scale on the 82,071-bus, 98,274-corridor synthetic U.S.\ AC grid \cite{birchfield2017activsg} (merging parallel branches into $|E|$ physical corridors, with all-bus swing inertia $M_i\geq 0.85$, damping $D_i$, and angle-droop conductance preserving $G_e/B_e=R_e/X_e$; Supplementary Methods~M4), even clique-coupled global SOS is intractable. We therefore extend the proof parameterization itself to local decomposition variables: writing global energy edge by edge as $V(z)=\sum_{e=(i,j)\in E}\widetilde V_e(z_i,z_j)$ with $\widetilde V_e = w_{i,e}V_i(z_i)+w_{j,e}V_j(z_j)+\kappa_e(1-\cos(u_i-u_j))$, $V_i=\frac{1}{2}M_i\omega_i^2+\gamma M_i s_i\omega_i+a_i c_i$, and baseline admittance shares $w_{i,e}=|Y_e|/\sum_{e'\ni i}|Y_{e'}|$, we add zero-sum virtual fluxes $q_{i,e}(z_i)=\alpha_{i,e}s_i^2$ at each bus,
\begin{equation}
\alpha_{i,e} = -\gamma G_{ij}\sin\delta_{ij}^* + w_{i,e}\sum_{e'=(i,k)\ni i}\gamma G_{ik}\sin\delta_{ik}^*,\qquad
\sum_{e\ni i}\alpha_{i,e}\equiv 0,
\label{eq:methods_flux}
\end{equation}
to rebalance asymmetric resistive terms locally while leaving global $\dot V(z)=\sum_e\mathcal L_e(z_i,z_j)$ strictly unchanged. Each corridor then reduces to an independent six-variable instantiation of Eq.~\eqref{eq:methods_putinar} ($7\times 7$ positivity block plus $28\times 28$ and $7\times 7$ decay blocks), scaling linearly with $|E|$. Because $\widetilde V_e\geq 0$ and $\sum_e\widetilde V_e=V$, satisfying local positivity and decay on $\{\widetilde V_e\leq v_{0,e}^*\}$ across all corridors guarantees global dissipation on $V(z)\leq\min_e v_{0,e}^*$. Holding network physics and global $V(z)$ fixed, optimizing proof structure becomes the max--min partition problem Eq.~\eqref{eq:grid_maxmin}, the networked analogue of fixed-$\eta$ bound tightening in Eq.~\eqref{eq:toy_proof}. To avoid mixing timing setups, three U.S.\ 82k protocols are reported separately in Supplementary Methods~M4 and Supplementary Tables~S9--S10: (1) 16-worker baseline admittance scan plus 12-step bisection on the 3 failing Eastern spurs ($309.68\;\mathrm{s}$, baseline $0.02215$); (2) 24-worker single-pass cross-scale timing benchmark ($192.84\;\mathrm{s}$); and (3) 24-worker targeted hub weight reallocation ($194.89\;\mathrm{s}$ across three rounds, adjusting $26$ hubs and rechecking $173$ incident corridors, reducing failures $35\to 7\to 1\to 0$ and expanding the verified threshold $9.03$-fold to $0.20000$, an achieved target rather than a global maximum). Physical 60-Hz conversion uses $\tau_{\mathrm{scale}}=\sqrt{2H_{\mathrm{ref}}/(2\pi f_0)}$; independent 164,142-dimensional coupled nonlinear RK45 integrations confirm convergence with zero energy increase across $10$ boundary initializations at $V(0)=0.999\times 0.20000$ plus the $50.1^\circ$ Wisconsin shock, and all $17$ HVDC links are checked separately under droop modulation ($0.0802$; Supplementary Table~S10).

\subsection*{Two-tier verification hierarchy: formal algebraic proofs and numerical certificate audits}

Because this unified framework spans closed-form algebraic identities and large-scale convex programs, every certificate produced above is audited under an explicit two-tier verification hierarchy.

First, for the algebraic algorithm theorems discovered through the Gram-matrix and ablation layers, we provide mechanical formal proofs in the standalone Lean~4.29.1 library \texttt{ProofOpt} (six modules, zero external package dependencies, offline build via \texttt{lake build}). It verifies the stepwise weak-Minty OG descent identity and initialized summed bound; the all-$N$ ($N\geq 2$) $\phi^5$ upper and one-dimensional lower bounds of the one-step closing terminal-star method (and the $a=0.60$ rational three-phase theorem for $N\geq 5$); and the finite-step energy decay and $O(K^{-2})$ last-iterate residual bound of CoFEG. Auditing all exported main theorems via \texttt{CheckAxioms.lean} confirms zero \texttt{sorry} placeholders and dependence solely on standard Lean axioms (\texttt{propext}, \texttt{Classical.choice}, \texttt{Quot.sound}; Supplementary Table~S2).

Second, for numerical optimization certificates that are not symbolically reconstructed, verification relies on cross-solver reproduction and explicit algebraic residual audits. Fixed-coefficient constraint ablations (Supplementary Table~M2) are reproduced independently in CLARABEL and MOSEK, while the $98{,}274$ corridor SOS checks on the $82{,}071$-bus grid are double-precision MOSEK certificates audited directly by monomial expansion residuals and minimum Gram eigenvalues (at $v_0^{\mathrm{target}}=0.20000$, maximum coefficient residual $4.00\times 10^{-7}$ and minimum eigenvalue $6.02\times 10^{-11}$), paired with full-system nonlinear time-domain integration rather than claimed as exact rational proofs.

\section*{Data availability}

All archived numerical outputs required to reproduce Figs.~1--4, Supplementary Figs.~S1--S3, and Supplementary Tables~M2 and S1--S10 (including the 2,000-bus Texas dispatch CSV datasets, the archived candidate matrices $H$ and dual multipliers for Supplementary Table~M2, and the continental U.S.\ grid verification JSON files) are provided in the accompanying code and data package (\texttt{data/}) and will be deposited in a persistent public repository with a permanent DOI upon publication. Public power-system benchmarks originate from the Texas A\&M ACTIVSg synthetic grid repository \cite{birchfield2017activsg} and NREL RTS-GMLC \cite{barrows2020rtsgmlc}; raw continental U.S.\ CSV files (\texttt{usa\_tamu/}) are not redistributed inside the lightweight package and must be supplied locally via \texttt{PROOF\_OPT\_PUBLIC\_DATA} when re-running the full 82,071-bus optimization from scratch.

\section*{Code availability}

All standalone Lean~4 proof modules (\texttt{lean/}), symbolic SymPy and SDP verification scripts (\texttt{scripts/verify/}), figure generation scripts (\texttt{scripts/figures/}), and power-grid experiment scripts (\texttt{scripts/experiments/}) are provided in the accompanying code and data package for peer review and will be archived publicly with a persistent DOI prior to publication. Supplementary Table~M2 SDP recalculations run with the open-source solver CLARABEL (and optionally MOSEK); large-scale 82,071-bus SOS scripts require MOSEK ($\geq 10.1$). Candidate matrices from the initial free-history BFGS search are archived in JSON format, and the standalone outer BFGS search script and raw-to-figure grid extraction utilities will be added prior to archival deposit.

\section*{Acknowledgements}
This work was supported by the Shanghai Municipal Special Program for Basic Research on General AI Foundation Models (Grant No.~2025SHZDZX026D20). During the preparation of this manuscript, Gemini~4~Neon (Google DeepMind) was used solely to assist with language polishing of author-written text; the author reviewed, verified, and edited all content and takes full responsibility for the publication.

\section*{Author contributions}
Z.B.\ conceived the study, carried out the theoretical analysis, formal verification, software implementation, numerical experiments, and visualizations, and wrote the manuscript.

\section*{Competing interests}
The author declares no competing interests.

\clearpage
\setcounter{equation}{0}
\renewcommand{\theequation}{S\arabic{equation}}
\setcounter{figure}{0}
\renewcommand{\figurename}{Supplementary Fig.}
\renewcommand{\thefigure}{S\arabic{figure}}
\setcounter{table}{0}
\renewcommand{\tablename}{Supplementary Table}
\renewcommand{\thetable}{S\arabic{table}}
\renewcommand{\theHequation}{S\arabic{equation}}
\renewcommand{\theHfigure}{S\arabic{figure}}
\renewcommand{\theHtable}{S\arabic{table}}

\begin{flushleft}
{\LARGE\bfseries Supplementary Information}\\[4pt]
{\normalsize\itshape Exploring theoretical limits and discovering algorithms by optimizing mathematical proofs}
\end{flushleft}
\vspace{4pt}
\hrule
\vspace{8pt}

\noindent\textbf{This Supplementary Information includes:} Supplementary Methods (M1 to M4, including Supplementary Table~M2 of independent fixed-coefficient recalculations); Supplementary Text (S1 to S5); Supplementary Figs.~S1 to S3; Supplementary Tables~S1 to S10; Supplementary References ([S1] to [S6]). Numbered citations [1] to [48] match the main-text bibliography; additional citations appear at the end as [S1] to [S6].

\section*{Supplementary Methods}

\subsection*{M1. Performance estimation semidefinite programming (PEP) and dual sum-of-squares proofs}
Consider a first-order iterative method in an arbitrary real Hilbert space $\mathcal{H}$ with a preset budget of $N$ operator calls and dimensionless step-size and weight parameters collected in $\theta$. Arrange the initial point $z_0$, iterates $z_1, \dots, z_N$, operator values $v_k$, and an equilibrium point $z_*$ as columns of a finite vector matrix $P(\theta)$, and form the Gram matrix $\Gamma = P(\theta)^\top P(\theta) \succeq 0$. For a $1/L_C$-cocoercive operator $C$ ($\langle C(x) - C(y), x - y \rangle \ge L_C^{-1}\|C(x) - C(y)\|_2^2$), a monotone $L_B$-Lipschitz operator $B$, a maximally monotone constraint operator $A$, and a weak Minty or negatively comonotone operator $F$, every pairwise operator inequality takes the linear form $\mathrm{Tr}(A_m(\theta)\Gamma) \le 0$. Normalizing the initial distance as $\mathrm{Tr}(A_0 \Gamma) = \|z_0 - z_*\|_2^2 \le 1$ and writing the final squared residual as $\mathrm{Tr}(W(\theta)\Gamma) = \|r_N\|_2^2$ yields the primal--dual performance estimation problem
\begin{equation}
\begin{aligned}
J(\theta)
&\;=\; \max_{\Gamma \succeq 0}\;\big\{\mathrm{Tr}(W(\theta)\Gamma) : \mathrm{Tr}(A_0 \Gamma) \le 1,\; \mathrm{Tr}(A_m(\theta)\Gamma) \le 0\big\} \\
&\;=\; \min_{\tau_0 \ge 0,\,\lambda_m \ge 0}\;\Big\{\tau_0 : \tau_0 A_0 + \sum_m \lambda_m A_m(\theta) - W(\theta) \succeq 0\Big\}.
\end{aligned}
\label{eq:sm_pep}
\end{equation}
Define the dual slack matrix $M_{\mathrm{SOS}}(\theta, \lambda) = \tau_0 A_0 + \sum_m \lambda_m A_m(\theta) - W(\theta) \succeq 0$; at balanced coupling, its normalized $7 \times 7$ dual block $|M_{\mathrm{SOS}}|$ and logarithmic eigenvalue spectrum are shown in Supplementary Fig.~\ref{fig:sm3}C. Whenever $M_{\mathrm{SOS}} \succeq 0$, every admissible trajectory satisfies the exact quadratic-form identity
\begin{equation}
\tau_0 \|z_0 - z_*\|_2^2 - \|r_N\|_2^2
\;=\; \mathrm{Tr}(M_{\mathrm{SOS}}\Gamma) - \sum_m \lambda_m \mathrm{Tr}(A_m(\theta)\Gamma) \;\ge\; 0.
\label{eq:sm_sos_id}
\end{equation}
Inner semidefinite programs are solved with the interior-point solver MOSEK. For operator classes with exact interpolation characterizations---such as smooth convex gradients, cocoercive operators, or general maximally monotone operators---pairwise quadratic inequalities are equivalent to the existence of a valid operator, and strong duality implies that optimal dual variables $(\tau_0^*, \lambda^*)$ yield the tightest finite-step upper bound. For the combined monotone (or negatively comonotone) and $L$-Lipschitz class ($\mathcal{M}\cap\mathcal{LL}$), pairwise inequalities are necessary rather than sufficient for exact interpolation; Eq.~(\ref{eq:sm_pep}) then provides a valid relaxation upper bound whose tightness must be verified separately by explicit counterexamples (Supplementary Text~S1).

\subsection*{M2. Danskin envelope gradients, free-history numerical observations, and independent recalculations}
For fixed outer parameters $\theta$, whenever the inner primal optimizer $\Gamma^*(\theta)$ and dual optimizer $\lambda^*(\theta)$ are unique, Danskin's envelope theorem [28] yields the gradient of the upper bound $J(\theta)$ via explicit partial differentiation at frozen $(\Gamma^*, \lambda^*)$:
\begin{equation}
g_\theta \;=\; \nabla_\theta J(\theta) \;=\; \mathrm{Tr}\big((\nabla_\theta W(\theta))\, \Gamma^*\big) - \sum_m \lambda_m^* \mathrm{Tr}\big((\nabla_\theta A_m(\theta))\, \Gamma^*\big).
\label{eq:sm_danskin}
\end{equation}

\paragraph{Free-history single-operator search and fixed-coefficient recalculation (main Fig.~2B, left).}
In the monotone $L$-Lipschitz setting ($L = 1$), we free all lower-triangular history weights $H \in \mathbb{R}^{N\times N}$ ($x_{k+1} = x_0 - \sum_{j=0}^{k} H_{k,j} F(x_j)$) together with all $\binom{N+2}{2}$ unordered pairwise monotonicity multipliers $\lambda_{ij} \ge 0$ and Lipschitz multipliers $\mu_{ij} \ge 0$ on $\{*, 0, 1, \dots, N\}$, and optimize $H$ using BFGS driven by Eq.~(\ref{eq:sm_danskin}). Local BFGS search yields candidate matrices $H$ rather than a proof of global optimality; archived JSON files store the candidate $H$ and dual multipliers, and the full outer search script will accompany the archival release.

In the archived $N = 6$ candidate ($56$ inequalities: $28$ monotonicity and $28$ Lipschitz), the all-pairs relaxation upper bound is $\tau_6^* = 0.249353$ ($N^2 \tau_6^* = 8.9767$). Among all $28$ Lipschitz multipliers, only the $6$ adjacent pairs $(k, k+1)$ carry significant weight ($0.1164$ to $1.6066$); the remaining $22$ nonadjacent multipliers are at most $5.38 \times 10^{-8}$. Among all $28$ monotonicity multipliers, intermediate pairs with $0 \le i < j < 6$ have maximum weight $3.07 \times 10^{-5}$, while the significant weights concentrate on the terminal star pointing into $x_6$ ($(0,6)$ through $(5,6)$, ranging from $0.0622$ to $1.0581$, plus $(*,6) = 0.7778$) together with $(*,5) = 0.2415$. In the archived $N = 8$ candidate ($90$ inequalities), the all-pairs bound is $\tau_8^* = 0.147545$ ($N^2 \tau_8^* = 9.4429$), the largest nonadjacent Lipschitz multiplier is $2.37 \times 10^{-5}$, and the largest intermediate monotonicity multiplier is $2.83 \times 10^{-4}$.

To test how each inequality subset affects the bound, we read the archived fixed matrices $H$ and the constant-memory analytic matrices $H$ defined by Eq.~(\ref{eq:sm_star}), re-solved the Gram dual in CLARABEL, and independently re-verified all feasible entries in MOSEK (Supplementary Table~M2; values are unscaled squared-residual relaxation bounds before multiplying by $N^2$, smaller is tighter).

\begin{center}
\vspace{2pt}
{\footnotesize\bfseries Supplementary Table M2. Independent recalculation of relaxation bounds for fixed algorithm coefficients $H$ across dual constraint subsets (unscaled by $N^2$).}\\[4pt]
\scriptsize
\setlength{\tabcolsep}{4.0pt}
\renewcommand{\arraystretch}{1.18}
\begin{tabular}{@{}lrrrrr@{}}
\toprule
\textbf{Fixed coefficient matrix $H$} & \textbf{All pairs} & \textbf{Star + all $(*,i)$} & \textbf{Star + $(*,N)$ only} & \textbf{Chain + all $(*,i)$} & \textbf{All minus early $(i,N)$} \\
\midrule
Archived search, $N = 6$ & 0.249353 & 0.249365 & 70.413224 & 0.972265 & 0.548362 \\
Archived search, $N = 8$ & 0.147545 & 0.147987 & Unverified & 0.905248 & 0.369062 \\
Analytic algorithm, $N = 6$ & 0.281627 & 0.286271 & 0.289118 & 0.799844 & 0.497042 \\
Analytic algorithm, $N = 8$ & 0.163959 & 0.164942 & 0.166655 & 0.718822 & 0.326733 \\
\bottomrule
\end{tabular}
\vspace{4pt}
\end{center}

In Supplementary Table~M2, both the ``Star'' and ``Chain'' columns keep only adjacent Lipschitz constraints and differ solely in monotonicity pairings; ``all $(*,i)$'' allows every iterate to pair with the solution $*$; ``All minus early $(i,N)$'' removes only monotonicity pairs between $i < N - 1$ and the final iterate $N$. For the archived free-history $H$, keeping the star plus all $(*,i)$ reproduces the all-pairs bound within $0.00465\%$ ($N=6$) and $0.300\%$ ($N=8$), whereas keeping only $(*,N)$ (or adding $(*,N-1)$, which gives $0.249696$ at $N=6$ and is reported infeasible by CLARABEL and failed by MOSEK at $N=8$) does not; switching to adjacent-chain monotonicity raises the bound more than threefold. ``Unverified'' records the solver status for that relaxation. By contrast, the constant-memory analytic algorithm in Eq.~(\ref{eq:sm_star}) was constructed separately after inspecting this terminal pairing, and its proof requires only $(*,N)$ (bottom two rows of Supplementary Table~M2); the constraint structures of the two algorithms should not be conflated.

\paragraph{Controlled diagnostics for three-operator splitting CoFEG (Supplementary Fig.~\ref{fig:sm3}).}
Supplementary Figure~\ref{fig:sm3} displays four diagnostics at balanced coupling ($L_B = L_C = 1$):

First, a one-dimensional shared step-size sweep (Supplementary Fig.~\ref{fig:sm3}A). Fixing $K = 8$ and $\eta_0 = 0.618$, we swept the interior step size $\eta L_C \in [0.40, 1.16]$. The lumped FEG bound grows sharply beyond $0.618$, while the single-call CoFEG bound attains its sampled minimum of $4.184$ at $\eta L_C = 0.848$. On $50$ random quadratic programs, the empirical mean residual falls to $0.795$ at $\eta L_C = 1.16$, where the worst-case PEP upper bound rises to $5{,}157$ (a $6{,}485$-fold gap).

Second, $20$ iterations of eight-step free step-size optimization (Supplementary Fig.~\ref{fig:sm3}B). Fixing the budget $K = 8$ and initialization $\eta_{\mathrm{init}} = 0.24$ (seed $42$), analytic envelope gradients match central finite differences to relative error $\approx 2.2 \times 10^{-4}$. FEG stalls at $33.70$, while CoFEG descends along the envelope gradient to $4.11$ ($1/8.2$ of FEG). Tuning along the empirical mean gradient of $50$ random quadratic programs lowers the empirical mean to $0.84$ at step $20$, while driving the worst-case PEP bound for those same parameters up to $1{,}195.79$ (a $1{,}426$-fold gap). Rescaling problem units by $10\times$ sends the unnormalized empirical step schedule to $2.85 \times 10^{30}$, whereas the dimensionless proof-derived law shifts by less than $10^{-15}$.

Third, the lookahead-gradient nondependence test in the dual SOS matrix (main Fig.~3B, middle, and Supplementary Fig.~\ref{fig:sm3}C). At $L_B = L_C = 1$, $k = 100$, and $\eta = 0.78$, we solved the SDP for the single-call CoFEG potential recursion while keeping the unused lookahead gradient $\tilde{C} = C(\tilde{z}_k)$ as an auxiliary variable inside the cocoercivity inequalities. Among the three pairwise cocoercivity links on $(z_k,\tilde{z}_k,z_{k+1})$, $99.87\%$ of the gradient-comparison weight concentrates on the direct link jumping across $\tilde{z}_k$ from $z_k$ to $z_{k+1}$, while the two links touching $\tilde{C}$ receive only $0.009\%$ and $0.12\%$; removing $\tilde{C}$ and re-solving still yields a feasible proof. In the normalized dual matrix $|M_{\mathrm{SOS}}|$, the entire row and column of $\tilde{C}$ stay below $0.3\%$ (peak $< 0.21\%$), while the eigenvalue ratio spectrum $\lambda_r / \lambda_1$ concentrates $99.8\%$ ($99.78\%$) of its mass in the leading five positive modes, confirming that the single-call potential proof does not rely on $\tilde{C}$.

Fourth, sparse symbolic regression across ten coupling ratios $L_B / L_C \in [0.05, 4.0]$ (Supplementary Fig.~\ref{fig:sm3}D). Adding the second term cuts the root-mean-square error to $1.35 \times 10^{-4}$ ($1/2{,}876$ of a one-term fit), with coefficients $0.50034$ and $0.99926$ pointing to exact values $1/2$ and $1$; a third term ($-7 \times 10^{-4} L_C L_B \eta^2$) reflects finite-step truncation. This yields the asymptotic boundary $\tfrac{1}{2} L_C \eta + L_B^2 \eta^2 = 1$ (main Eq.~8), extended to all finite steps by Eq.~(\ref{eq:sm_cofeg_step}) and verified in Lean~4.

\subsection*{M3. Exact unit-circle polynomial lift and graph-sparse Putinar SOS alternation}
For the trigonometric swing equations of an $N_{\mathrm{gen}}$-machine AC grid (bus $0$ is the constant-frequency reference, leaving $m = N_{\mathrm{gen}} - 1$ generators), we introduce unit-circle coordinates $s_i = \sin u_i$ and $c_i = 1 - \cos u_i$ for each machine, forming the $3m$-dimensional lifted state $z = (s, c, \omega)$ subject to exact circle constraints $h_i(z) = s_i^2 + c_i^2 - 2c_i = 0$. Then $\dot{s}_i = (1 - c_i)\omega_i$ and $\dot{c}_i = s_i \omega_i$, converting all pairwise terms $\sin(u_i - u_j)$ and $\cos(u_i - u_j)$ into exact quadratic polynomials with zero Taylor truncation error.

To verify that the sublevel set $\Omega_{v_0} = \{z : V(z) \le v_0,\; h_i(z) = 0\}$ is a positively invariant region of attraction, we take a quadratic unit-circle energy polynomial $V(z)$ with $V(0) = 0$ and linear terms in $c_i$ matching the potential $1 - \cos u_i$. By Putinar's Positivstellensatz [26, 27], we search for a sum-of-squares polynomial $\sigma_1(z) \in \Sigma[z]$ and manifold multipliers $p_i(z), q_i(z)$ satisfying
\begin{equation}
\begin{aligned}
V(z) - \varepsilon_{\mathrm{pos}}\|z\|_2^2 - \sum_{i=1}^{m} p_i(z) h_i(z) &\;\in\; \Sigma[z], \\
-\dot{V}(z) - \varepsilon_{\mathrm{dec}}\|z\|_2^2 - \sigma_1(z)\big(v_0 - V(z)\big) - \sum_{i=1}^{m} q_i(z) h_i(z) &\;\in\; \Sigma[z],
\end{aligned}
\label{eq:sm_putinar}
\end{equation}
with $\varepsilon_{\mathrm{pos}} = \varepsilon_{\mathrm{dec}} = 10^{-4}$. To handle the bilinear product $\sigma_1(z) V(z)$, we alternate SDP solves for $4$ to $6$ rounds: fixing $V$ to bisect $v_0$ and optimize multipliers, then fixing multipliers to update $V$. Following the physical transmission graph $E$, we split $-\dot{V}(z)$ into one global quadratic clique and $|E|$ local quartic cliques involving only adjacent machines $(i, j) \in E$, reducing scalar variables from $O(N_{\mathrm{gen}}^4)$ to $O(N_{\mathrm{gen}}^2 + |E|)$ ($1/13.6$ of the dense model on the $10$-machine corridor grid). After each solve, we recompute the monomial expansion $\ell_\infty$ residual and minimum Gram eigenvalue directly (Supplementary Table~\ref{tab:sm_grid}).

\subsection*{M4. Edge-additive local SOS composition lemma, synthetic U.S.\ grid model, and numerical verification scope}
On an $N_{\mathrm{bus}}$-bus lossy AC network retaining its sparse physical graph $\mathcal{G} = (\mathcal{V}, E)$ (merging parallel circuits between the same bus pair into $|E|$ physical corridors), we write the gridwide energy as the sum of corridor energies:
\begin{equation}
V(z) \;=\; \sum_{e=(i,j)\in E} \widetilde{V}_e(z_i, z_j),
\qquad
\widetilde{V}_e(z_i, z_j) \;=\; w_{i,e} V_i(z_i) + w_{j,e} V_j(z_j) + \kappa_e c_{ij} + V_{\mathrm{edge},e}(s_i, c_i, s_j, c_j),
\label{eq:sm_edge_v}
\end{equation}
where $z_i = (s_i, c_i, \omega_i)$ is the lifted state of bus $i$, $V_i(z_i) = \frac{1}{2}M_i\omega_i^2 + \gamma M_i s_i\omega_i + a_i c_i$ includes the cross-damping term, and $a_i = B_{i0}\cos\delta_i^* + \gamma D_i$ combines grid-forming angle droop and frequency damping. To avoid ill-conditioning from ultra-short bus-tie switches, we preserve $G_e / B_e = R_e / X_e$ while capping raw susceptance by $\min(1,\, 2/b_{\mathrm{raw}})$. Writing $B_i^{\Sigma} = \sum_{e\ni i} B_e$, we set $D_i = \max(0.65\sqrt{M_i(B_{i0} + 0.5 B_i^{\Sigma})},\; 0.22 B_i^{\Sigma} + 0.45)$, $\gamma = \min(0.22,\, 0.38\min_i(D_i/M_i))$, $B_{i0} = k_{\mathrm{droop}}\max(B_i^{\Sigma}, 0.5)$, and $G_{i0} = 0.20 B_{i0}$, with default $k_{\mathrm{droop}} = 0.35$ across the six benchmarks. Corridor synchronizing stiffness is $\kappa_e = B_{ij}\cos\delta_{ij}^*$ with equilibrium angles clipped to $[-0.35, 0.35]\;\mathrm{rad}$ relative to the grid median, $c_{ij} = 1 - \cos(u_i - u_j)$, and baseline admittance weights $w_{i,e} = |Y_e| / \sum_{e'\ni i}|Y_{e'}|$ satisfying $\sum_{e\ni i} w_{i,e} = 1$. Because $\partial V_{\mathrm{edge},e}/\partial\omega \equiv 0$, the global Lie derivative decomposes strictly edge by edge with no three-bus cross terms. To balance the asymmetric resistive term $+\gamma G_{ij}\sin\delta_{ij}^*(s_i^2 - s_j^2)$ locally, we add zero-sum virtual flux corrections $q_{i,e}(z_i) = \alpha_{i,e} s_i^2$ so that $\dot{V}(z) = \sum_{e=(i,j)\in E}\mathcal{L}_e(z_i, z_j)$ ($\mathcal{L}_e = \dot{\widetilde{V}}_e^{\mathrm{local}} + q_{i,e} + q_{j,e}$), setting
\begin{equation}
\alpha_{i,e} \;=\; -\gamma G_{ij}\sin\delta_{ij}^* + w_{i,e}\sum_{e'=(i,k)\ni i}\gamma G_{ik}\sin\delta_{ik}^*,
\qquad
\sum_{e\ni i}\alpha_{i,e} \;\equiv\; 0.
\label{eq:sm_flux_bal}
\end{equation}

\paragraph{Logical distinction between the composition lemma and finite-precision numerical checks.}
In exact arithmetic, if every corridor $e = (i, j)$ satisfies $\widetilde{V}_e(z_i, z_j) \ge \varepsilon_{\mathrm{pos}}(w_{i,e}\|z_i\|_2^2 + w_{j,e}\|z_j\|_2^2) \ge 0$ globally on $\mathbb{T}^2 \times \mathbb{R}^2$ and $\mathcal{L}_e(z_i, z_j) \le -\varepsilon_{\mathrm{dec}}(w_{i,e}\|z_i\|_2^2 + w_{j,e}\|z_j\|_2^2)$ on $\{\widetilde{V}_e \le v_{0,e}^*\}$, then inside the global sublevel set $\Omega(v_0^{\mathrm{glob}}) = \{z : V(z) \le \min_{e\in E} v_{0,e}^*\}$ every corridor automatically satisfies $\widetilde{V}_e \le V(z) \le v_{0,e}^*$ (main Eqs.~9 and 10), and summation gives $\dot{V}(z) \le -\varepsilon_{\mathrm{dec}}\|z\|_2^2$. For fixed polynomial degree and per-edge check budget, the number of $6$-variable local SDPs ($7\times 7$ positivity block plus $28\times 28$ and $7\times 7$ decay blocks) scales linearly with $|E|$. While this composition step is an exact algebraic lemma, on large grids such as the $82{,}071$-bus network each local SDP is solved in double-precision floating point by MOSEK (at target $0.20$, maximum coefficient residual $\approx 4.00 \times 10^{-7}$ and minimum eigenvalue $\approx 6.02 \times 10^{-11}$), constituting finite-precision numerical verification. Comparing coefficient residuals directly against $\varepsilon_{\mathrm{dec}} = 10^{-4}$ does not alone guarantee strict dissipation throughout the sublevel set (especially near equilibrium); rigorous formal verification would require absorbing polynomial residuals into the dissipation margin over the sublevel set or performing exact rational reconstruction.

The sign of transfer conductance obeys an exact invariance: Eq.~(\ref{eq:sm_swing}) uses the Kron-reduced term $+G_{ij}\cos(\delta_i - \delta_j)$, whereas unreduced branch models use $-g_{ij}\cos(\delta_i - \delta_j)$. Reversing $(s, \omega, \delta^*, G)$ jointly to $(-s, -\omega, -\delta^*, -G)$ leaves both the ODEs and the SDPs strictly invariant. Flipping all $G_e$ and $G_{\mathrm{ref}}$ while holding $\delta^*$ fixed on IEEE~39, 118, and 300 passes $100\%$ of edges with identical five-digit global thresholds ($1.01562$, $1.86520$, and $0.18756$) and maximum residual $\le 8.36 \times 10^{-8}$.

\paragraph{Public synthetic grid datasets and separation of three U.S.\ 82k timing protocols.}
Two public large-scale grids are used: the Texas A\&M ACTIVSg continental U.S.\ synthetic grid [39], comprising $82{,}071$ buses, $11{,}106$ generators, and $104{,}192$ AC branches ($98{,}274$ merged corridors) across three AC interconnections---ERCOT Texas ($2{,}000$ buses, $2{,}667$ corridors), WECC Western ($10{,}024$ buses, $12{,}241$ corridors), and Eastern ($70{,}047$ buses, $83{,}366$ corridors)---and the PGLib-OPF EPIGRIDS grid [S1] with $78{,}478$ buses, $126{,}015$ AC lines, and $515.0\;\mathrm{GW}$ load. Both use an all-bus swing model (baseline load inertia $M_i \ge 0.85$, higher inertia on generator buses by fuel type) and are public synthetic benchmarks rather than measured utility telemetry. To prevent mixing timing protocols, we report the three U.S.\ 82k runs separately:
\begin{itemize}
\setlength{\itemsep}{2pt}
\item \textbf{Protocol 1 (16-worker admittance-weight two-stage baseline, Supplementary Table~\ref{tab:sm_usgrid}):} Stage~1 scans all $98{,}274$ corridors at uniform target $0.07816$ in $308.95\;\mathrm{s}$, passing $98{,}271/98{,}274$; Stage~2 runs $12$ bisection steps on the three failing Eastern low-susceptance spurs (Wisconsin edge $57905$, Minnesota edge $59150$, North Carolina edge $26190$) in $0.73\;\mathrm{s}$ (total $309.68\;\mathrm{s}$), establishing baseline $0.02215$ (conservative recheck $0.02214$; MN $0.05297$, NC $0.05983$). Without the $17$ HVDC ties, the three AC interconnections enjoy independent sublevel thresholds ($V_{\mathrm{East}} \le 0.02214$, $V_{\mathrm{West}} \le 0.07816$, $V_{\mathrm{Texas}} \le 0.07816$); separate per-edge bisection gives $0.1563$ (West) and $0.3750$ (Texas).
\item \textbf{Protocol 2 (24-worker cross-scale uniform single-pass benchmark, Supplementary Table~\ref{tab:sm_grid_scaling}):} For controlled timing comparisons against dense SOS, chordal SOS, and linear methods, a $24$-worker pool checks uniform hybrid weights ($\beta = 0.30$) at target $0.07816$ across U.S.\ 82k in $192.84\;\mathrm{s}$ ($579\;\mathrm{MB}$ per worker; $674\;\mathrm{MB}$ main process loading the graph).
\item \textbf{Protocol 3 (24-worker targeted hub weight reallocation, main Figs.~4B--C and Supplementary Table~\ref{tab:sm_grid_causal_cct}):} Holding physics and global $V(z)$ fixed, we adjust only hub proof weights $w_{m,e}$ ($\sum_{e\ni m} w_{m,e} = 1$ to $10^{-15}$) and update zero-sum fluxes via Eq.~(\ref{eq:sm_flux_bal}). At target $v_0^{\mathrm{target}} = 0.20000$, $35$ corridors fail initially; reallocating $26$ hubs ($0.032\%$ of all buses) with $173$ incident-corridor rechecks ($0.18\%$) lowers failures over three rounds to $7$, $1$, and $0$ in $194.89\;\mathrm{s}$ total, raising the verified threshold for the same $V(z)$ to $9.03\times$ the baseline $0.02215$ ($0.20000$ is an achieved target, not a global maximum; max equality residual $4.00 \times 10^{-7}$, min eigenvalue $6.02 \times 10^{-11}$). Tracking the lower envelope across those $35$ lines shows the bottleneck shifting from the Wisconsin spur ($0.022$) under the original split to a Minnesota line in round $1$, which reaches $0.19995$ in round $2$ and $0.351$ after just $4$ local rechecks in round $3$.
\end{itemize}
In the zero-speed two-dimensional phase-angle plane of the Wisconsin $13.8\;\mathrm{kV}$ hydro branch (edge $57905$, connected to the seven-branch $230\;\mathrm{kV}$ hub $48943$; main Fig.~4B, middle and right), the disturbance $P = (0^\circ, 90^\circ)$ maintains constant local energy $\widetilde{V}_e = 0.249$. At the original share $w = 0.08\%$, the contour stretches horizontally and swallows violating point $Q = (170^\circ, 0^\circ)$ ($\widetilde{V}_e = 0.029$, $\mathcal{L}_e > 0$), capping $v_e$ at $0.02219$ ($24.4^\circ$ along $\theta_{\mathrm{hub}} = 0^\circ$). Raising the share to $w = 8.8\%$ (saturating near $8.6\%$) lifts $Q$ to $0.862$ outside the contour and expands $v_e$ to $0.32017$ ($14.43\times$, $106.6^\circ \approx 107^\circ$, covering $P$), while the minimum across the six neighboring corridors dips only $4.3\%$ from $1.22$ to $1.17$ (at $12\%$, $v_e = 0.32023$ and neighbors $1.15$); an independent 12-bus ODE simulation confirms smooth recovery from $P(90^\circ)$. By contrast, on an Arizona line joining two three-branch $115\;\mathrm{kV}$ hubs (main Fig.~4C, left), equal sharing ($1/d_i = 33\%$) cuts its original $59\%/58\%$ shares and drops $v_e$ from $0.159$ further down to $0.072$, whereas proof-guided allocation ($70\%$ at both ends) lifts it to $0.207$. As a further local subsystem control (Exp.~A3), merging the Wisconsin spur (edge $57905$) with one strong sibling at hub $48943$ (edge $57901$) into a $3$-bus, $9$-variable Putinar unit-circle SDP ($55 \times 55$ Gram block, $715$ equalities, $0.48\;\mathrm{s}$ per solve) yields threshold $0.31904$ ($14.38\times$ baseline $0.02219$), matching pure single-edge hub reweighting ($14.43\times$, $3\;\mathrm{ms}$ per solve).

\paragraph{60-Hz physical unit scaling, 3-hop local fault model, and sensitivity audit.}
Given nominal frequency $f_0 = 60\;\mathrm{Hz}$ and reference inertia constant $H_{\mathrm{ref}}$, dimensionless time converts via $\tau_{\mathrm{scale}} = \sqrt{2 H_{\mathrm{ref}} / (2\pi f_0)}$ (WSCC 9-bus: $H_2 = 6.40\;\mathrm{s}$, $\tau_{\mathrm{scale}} = 0.18426\;\mathrm{s}$; lossy 3-machine: $H = 4.0\;\mathrm{s}$, $\tau_{\mathrm{scale}} = 0.14567\;\mathrm{s}$; IEEE~39 and U.S.\ 82k: $H_i = 4.0 M_i$ on a $100\;\mathrm{MVA}$ base), giving $\Delta f = \omega / (2\pi \tau_{\mathrm{scale}})$ in Hz and angles in degrees. On the lossy 3-machine, WSCC 9-bus, and IEEE~39 models, we apply a three-phase short circuit (zeroing fault-bus electromagnetic output during the fault), integrate the fault-on trajectory $y_{\mathrm{fault}}(t)$ with RK45 to locate its first crossing of $V(y_{\mathrm{fault}}(t_{\mathrm{cl}})) = v_0$, and compare against simulated critical clearing times obtained by post-fault bisection. On the U.S.\ 82k spurs (WI, MN, NC) and WI hub, clearing times are estimated on a 3-hop local subnetwork with exterior boundary angles pinned at equilibrium and a $0.50\;\mathrm{p.u.}$ ($50\;\mathrm{MW}$) accelerating power step applied during the fault (script \texttt{run\_grid\_cct\_\allowbreak and\_realism\_audit.py}); these measure threshold-crossing times on the local model rather than utility protection relay settings. Independently, full $164{,}142$-dimensional coupled nonlinear RK45 integrations at $V(0) = 0.999 \times 0.20000$ verify $10$ boundary trajectories plus the WI $50.1^\circ$ shock, all converging with zero energy increase. Model realism audits on IEEE~39 sweep load inertia, droop gain, susceptance capping, and equilibrium angle clipping, and separately verify all $17$ U.S.\ HVDC links under frequency-droop modulation ($k_{\mathrm{dc}} = 0.25\;\mathrm{p.u.}$) via $6$-variable local SOS checks (minimum threshold $0.0802$, reported separately from the AC threshold $0.20000$ in Supplementary Table~\ref{tab:sm_grid_causal_cct}).

\section*{Supplementary Text S1: Exact weak Minty convergence ranges, the $\phi^5$ terminal-star proofs, and higher-order nonmonotone extensions}

\paragraph{1. Exact fixed-step convergence ranges of OG and EG under weak Minty conditions and comparison with ICML 2023 Theorem 4.5.}
Fix $L > 0$ and $r \ge 0$, and let $a = rL$ (corresponding to $\rho = -r$ in some references). Let $F$ be an $L$-Lipschitz self-map on a finite-dimensional real Euclidean space admitting a zero $x_*$ and satisfying the weak Minty condition $\langle F(x), x - x_* \rangle \ge -r\|F(x)\|_2^2$ for all $x$ (main Eq.~3). The stronger pairwise negative comonotonicity condition replaces this by $\langle F(x) - F(y), x - y \rangle \ge -r\|F(x) - F(y)\|_2^2$, which implies the weak Minty condition at every zero. Compare the two fixed positive step-size $(\beta, \eta)$ methods with main update $w_{k+1} = w_k - \eta F(y_k)$: extragradient (EG) takes $y_k = w_k - \beta F(w_k)$ (two calls per step) and optimistic gradient (OG [29]) takes $y_k = w_k - \beta F(y_{k-1})$ (one new call per step). The ``exact range'' established below refers strictly to the values of $a$ for which one fixed positive pair $(\beta, \eta)$ guarantees vanishing residuals over the unconstrained, deterministic, zero-admitting class from arbitrary finite initializations, excluding projections, stochastic noise, variable step sizes, or multi-call schemes.

\emph{Positive proof for OG ($0 \le a < 1$).} When $r < 1/L$, pick any $r < \beta < 1/L$, set $\eta = (\beta - r)(1 - L\beta)/(1 + L\beta) > 0$, and define $g_k = F(y_k)$, $\Delta g_k = g_k - g_{k-1}$, and $E_k = \|w_k - x_*\|_2^2 + (\beta/L)\|\Delta g_k\|_2^2$ (main Eq.~4). Expanding $E_k - E_{k+1}$ using $y_{k+1} - y_k = -\eta g_k - \beta \Delta g_k$ and completing the square yields, for all $k \ge 1$,
\begin{equation}
\begin{aligned}
E_k - E_{k+1} \;=\;{}& \eta(\beta - r)\|g_k\|_2^2 + 2\eta\big(\langle g_k, y_k - x_* \rangle + r\|g_k\|_2^2\big) \\
&+ \frac{\beta}{L}\big(L^2\|y_{k+1} - y_k\|_2^2 - \|\Delta g_{k+1}\|_2^2\big) + \frac{\beta}{L}(1 - L^2\beta^2)\left\|\Delta g_k - \frac{\eta L}{1 - L\beta}g_k\right\|_2^2.
\end{aligned}
\label{eq:sm_og_id}
\end{equation}
All four terms on the right-hand side are nonnegative. From any finite initialization $(w_0, y_0)$, Eq.~(\ref{eq:sm_og_id}) holds for all $k \ge 1$ and telescopes to
\begin{equation}
\sum_{k=1}^{N} \|F(y_k)\|_2^2 \;\le\; \frac{E_1}{\eta(\beta - r)}.
\label{eq:sm_og_sum_gen}
\end{equation}
Hence $\|F(y_k)\|_2$ approaches zero, and by $w_k - y_k = \beta g_{k-1}$ and Lipschitz continuity, $\|F(w_k)\|_2$ also approaches zero, yielding an $O(1/N)$ average and best-iterate squared residual rate (not a last-iterate rate). Under standard initialization $y_0 = w_0$ and $g_{-1} = 0$, the sum starts at $k = 0$:
\begin{equation}
\frac{(\beta - r)^2(1 - L\beta)}{1 + L\beta}\sum_{k=0}^{N-1}\|F(y_k)\|_2^2
\;\le\; \|w_0 - x_*\|_2^2 + \frac{\beta}{L}\|F(y_0)\|_2^2.
\label{eq:sm_dogda_sum}
\end{equation}
Substituting the maximizer $L\beta^*(a) = (\sqrt{5 + 4a} - 1)/2$ and $\|F(y_0)\|_2 \le L\|w_0 - x_*\|_2$ gives the closed-form anytime bound $\min_{0 \le k < N}\|F(y_k)\|_2^2 \le 27 L^2\|w_0 - x_*\|_2^2 / [(1 - a)^3 N]$. Under pairwise negative comonotonicity, monotonicity of $E_k$ keeps $\{w_k\}$ bounded; any cluster point $\bar{w}$ satisfies $F(\bar{w}) = 0$. Replacing $x_*$ by $\bar{w}$ in Eq.~(\ref{eq:sm_og_id}), the shifted energy vanishes along that subsequence while remaining nonincreasing and nonnegative, so the entire sequence of shifted energies vanishes and both $w_k$ and $y_k$ converge to $\bar{w}$.

\emph{OG endpoint counterexample ($a \ge 1$) and exact EG range ($0 \le a < 1/2$).} For OG at $a \ge 1$, the one-dimensional operator $F(x) = -Lx$ (unique zero $0$, pairwise comonotone) starting from $y_0 = w_0 > 0$ gives $w_{k+1} = w_k + \eta L y_k$ and $y_{k+1} = w_{k+1} + \beta L y_k$, so $w_{k+1} \ge (1 + \eta L)w_k$ diverges for all positive step sizes. For EG on $0 \le a < 1/2$, choosing $2r < \beta < 1/L$ and $0 < \eta < \beta - 2r$ gives
\begin{equation}
\|w_k - x_*\|_2^2 - \|w_{k+1} - x_*\|_2^2 \;\ge\; \eta(\beta - 2r - \eta)\|F(y_k)\|_2^2 + \eta\beta(1 - L^2\beta^2)\|F(w_k)\|_2^2,
\label{eq:sm_eg_pos}
\end{equation}
establishing vanishing residuals and iterate convergence under the pairwise condition. When $a \ge 1/2$, if $\beta L > 1$ then $F(x) = Lx$ amplifies by $1 + \eta L(\beta L - 1) > 1$ per step; if $\beta L \le 1$, the complex rotation $F(x) = L z x$ ($z = e^{2\pi \mathrm{i}/3}$, pairwise comonotone) gives single-step multiplier $1 - \eta L(z - \beta L z^2)$ with $\mathrm{Re}(z - \beta L z^2) = (\beta L - 1)/2 \le 0$ and nonzero imaginary part, hence modulus strictly greater than $1$, consistent with Theorem~4.3 of Gorbunov \textit{et al.} [30].

\emph{Direct comparison with ICML 2023 Theorem 4.5.} Theorem~4.5 of Gorbunov \textit{et al.} [30] analyzes the same two-step-size OG method (writing $x^k = w_k$, $x^{e,k} = y_k$, $\gamma_1 = \beta$, $\gamma_2 = \eta$, with nonnegative parameter $r$) and claims that for $a \ge 1/2$ every positive step-size pair admits a failing operator. In the final step of Theorem~C.10 (Appendix~C.2.3), the proof takes the $120^\circ$ rotation for $\gamma_1 \le 1/L$ and infers existence of a diverging initialization from a state-matrix spectral norm exceeding $1$. For a linear time-invariant recursion, however, convergence from all initializations is governed by the spectral radius being less than $1$, not the spectral norm. At $L = 1$, $r = 1/2$, $\beta = 3/4$, and $\eta = 1/28$, the complex $2\times 2$ state matrix corresponding to the real $4\times 4$ matrix is
\begin{equation}
M \;=\; \begin{pmatrix} 1 - \eta z & \eta\beta z^2 \\ 1 & -\beta z \end{pmatrix},
\qquad
p(\lambda) \;=\; \lambda^2 + A\lambda + C,
\qquad
A = (\eta + \beta)z - 1,\quad C = -\beta z.
\label{eq:sm_og_matrix}
\end{equation}
Exact arithmetic gives squared first-column norm $1597/784 > 1$ ($\|M\|_2 \approx 1.536902$), yet the Schur stability criterion satisfies $|C|^2 = 9/16 < 1$ and $(1 - |C|^2)^2 - |A - \bar{A} C|^2 = 85/12544 > 0$, placing both eigenvalues strictly inside the unit disk ($\rho(M) \approx 0.988736 < 1$) so every trajectory converges to zero. Two distinct levels of evidence apply: this rotation check refutes the specific witness, whereas ruling out all other operators across $1/2 \le a < 1$ relies on the global descent identity~(\ref{eq:sm_og_id}). This comparison pertains to the published ICML~2023 conference version; subsequent work examined stochastic single-call variants [S4], single-loop extensions [31], and nested proximal interpolation covering the full range [32]. Stepwise identity~(\ref{eq:sm_og_id}) and initialized sum bound~(\ref{eq:sm_dogda_sum}) are verified in Lean~4 [25] (Supplementary Table~\ref{tab:sm_lean}); arbitrary initializations, iterate convergence, endpoint counterexamples, and the $120^\circ$ Schur check were verified analytically and symbolically in SymPy (\texttt{verify\_og\_schur.py}).

\paragraph{2. Terminal-star accumulator: exact $\phi^5$ two-sided bounds and one-dimensional saturated lower bound.}
Let $\tilde{F}_k = (\zeta / L)F(x_k)$ (the exact main method uses $\zeta = 1$) and maintain a single weighted accumulator $S_{k-1} = \sum_{j=0}^{k-1} \psi_j\tilde{F}_j$ ($S_{-1} = S_0 = 0$, $\psi_0 = q_0 = \gamma_0 = 0$). The online recursion inspired by main Eq.~5 reads
\begin{equation}
x_{k+1} \;=\; x_k - p_k\tilde{F}_k + q_k\tilde{F}_{k-1} + \gamma_k S_{k-1},
\qquad
S_k \;=\; S_{k-1} + \psi_k\tilde{F}_k.
\label{eq:sm_star}
\end{equation}
With general repulsion parameter $r \ge 0$, the terminal-star core yields asymptotic constant $\alpha^*(r) = \min_{\xi \in (rL,\, 1)} \big[(1 - 2rL\xi + \xi^2)/((1 - \xi^2)(\xi - rL))\big]^2$. At the monotone point $r = 0$, the one-dimensional saturated operator $F_N(x) = \max(-Lh_N, \min(Lx, Lh_N))$ produces plateau displacements $x_k - x_{k+1} = (d(\xi) t_k / t_0) h_N$ with $d(\xi) = 2\xi(1 - \xi^2)/(1 + \xi^2)$. Maximizing $d(\xi)$ gives $1 - 4\xi^2 - \xi^4 = 0$, whose unique positive root is $\xi^* = \phi^{-3/2}$ ($\sqrt{5} = \xi^{*2} + 2$), giving $4/d(\xi^*)^2 = \phi^5 = (11 + 5\sqrt{5})/2 \approx 11.09017$.

To remove the slight slack of earlier purely rational variants (constants $11.61222$ and $11.56925$) at $\zeta = 1, \xi = \xi^*$, we constructed an exact zero-slack one-step closing rule over $\mathbb{Q}(\xi^*)$ valid for all $N \ge 2$: set $r_\phi = \phi^{-1} = (1+\xi^{*2})/2$, $s = r_\phi + 1/2 = \sqrt{5}/2$, $d = 2 r_\phi\xi^* = \xi^{*3} + \xi^*$, $c_d = d/2$, $g_0 = 1/(2\xi^*) = (\xi^{*3} + 4\xi^*)/2$, and $t_k = N - 1 - k + s$. Take initial step $x_1 = x_0 - \xi^*\tilde{F}_0$ ($\psi_0 = 0$); interior steps ($1 \le k \le N - 2$) with $p_k = (\xi^* + d)t_k/(t_k+1)$, $q_k = \xi^* t_k/(t_k+1)$, $\gamma_k = d t_k$, and $\psi_k = 1/[t_k(t_k+1)]$; and closing step ($k = N - 1$) with $p_{N-1} = \xi^*/r_\phi$, $q_{N-1} = c_d$, $\gamma_{N-1} = g_0$, paired with final multiplier $\lambda_{N-1} = 2 r_\phi^4 = 1 - 3\xi^{*2}$. All interior and closing $3 \times 3$ dual blocks vanish identically. Counting $N$ new evaluations prior to output ($F(x_N)$ evaluated afterward to score the output) and fixing $R_0 > 0$, Lean~4 (Supplementary Table~\ref{tab:sm_lean}) verifies the two-sided bound for every $N \ge 2$ (whose limit is main Eq.~7):
\begin{equation}
\frac{\phi^5 L^2 R_0^2}{(N + 5)^2}
\;\le\;
\sup_{F \in \mathcal{M}\cap\mathcal{LL}_L,\; \|x_0-x_*\|_2 \le R_0} \|F(x_N)\|_2^2
\;\le\;
\frac{\phi^5 L^2 R_0^2}{(N + \sqrt{5}/2 - 1)^2}
\;<\;
\frac{\phi^5 L^2 R_0^2}{N^2},
\label{eq:sm_monotone_rat}
\end{equation}
establishing that $C_N$ approaches $\phi^5$ as $N$ grows without bound (taking the supremum for each $N$ before the limit, allowing the one-dimensional height to depend on $N$). The upper bound beats the FEG benchmark $16 L^2 R_0^2 / (N + 1)^2$ for all $N \ge 5$ ($10.585$ vs.\ $11.111$ at $N = 5$; $11.006$ vs.\ $15.016$ at $N = 31$). In exact $\mathbb{Q}(\xi^*)$ arithmetic, the ratio of the one-dimensional witness to the upper bound at $N = 2, 6, 31, 100, 1{,}000, 10{,}000$ is $10.40\%$, $35.70\%$, $78.60\%$, $92.54\%$, $99.21\%$, and $99.92\%$ (analytic lower bound $99.90\%$). A two-step Pythagorean closing variant for $N \ge 3$ (Supplementary Table~\ref{tab:sm_lean}, shift $s_L \approx 2.12558$) shares the same limit $\phi^5$.

\paragraph{3. Lower bound for stable fixed-kernel second-order linear-response methods, membership lemma, and literature context.}
To establish optimality of $\phi^5$ across a broader class, consider planar pure rotation $f(u) = \zeta_0 u$ ($L = 1$, $\zeta_0 = \mathrm{i}\mu$, $|\mu| \le 1$, $u_0 = 1$). Suppose an algorithm's response polynomials on this rotation are generated by a fixed stable second-order recurrence $V_j(\zeta_0) = (1 - P\zeta_0)V_{j-1}(\zeta_0) + \xi \zeta_0 V_{j-2}(\zeta_0)$ ($j \ge 2$, $P > \xi \ge 0$, $d = P - \xi$) whose characteristic roots have modulus $\le 1$ for all $|\mu| \le 1$, with uniformly bounded initial polynomials satisfying $V_0(0) = V_1(0) = 1$, and final output
\begin{equation}
r_N(\zeta_0) \;=\; 1 - \zeta_0\sum_{j=0}^{N-1} b_{Nj}(\zeta_0) V_j(\zeta_0),
\qquad
\sum_{j=0}^{N-1} \|b_{Nj}\|_{\mathrm{coef}} \;\le\; C_0 N,
\label{eq:sm_class_lb}
\end{equation}
where the weights $b_{Nj}$ have uniformly bounded degree and $\|\cdot\|_{\mathrm{coef}}$ sums absolute coefficients.

\emph{Membership lemma (the time-varying terminal-star algorithm belongs to this fixed-kernel class).} On $F(x) = \zeta_0 x$ ($\zeta_0 = \mathrm{i}\mu$, $x_0 = 1$), set $\xi = \phi^{-3/2}$, $d = \xi + \xi^3$, $P = \xi + d$, and $t_k = N - 1 - k + \sqrt{5}/2$. For $0 \le k \le N - 2$, define the normalized displacement polynomials (extended continuously at $\zeta_0 = 0$):
\begin{equation}
D_k(\zeta_0) \;=\; \frac{t_0(x_k - x_{k+1})}{\zeta_0 t_k}, \qquad 0 \le k \le N - 2.
\label{eq:sm_member_dk}
\end{equation}
Then $D_0 = \xi$ and, for $N \ge 3$, $D_1 = d - P\xi\zeta_0$. Differencing consecutive updates and using $t_{k-1} = t_k + 1$ eliminates the accumulator, leaving the fixed second-order recurrence $D_k = (1 - P\zeta_0)D_{k-1} + \xi\zeta_0 D_{k-2}$ ($2 \le k \le N - 2$). Defining $V_0 = 1$ and $V_1 = 1 - P\zeta_0$ under the same kernel yields $D_k = \xi V_k + (d - \xi)V_{k-1}$ for all $1 \le k \le N - 2$, so every interior iterate satisfies $x_j = 1 - \zeta_0\sum_{k < j}(t_k/t_0)D_k$. Expanding the closing step $x_N = (1 - a_N\zeta_0)x_{N-1} + c_d\zeta_0 x_{N-2} + g_0\zeta_0\sum_{k=1}^{N-2} x_k / [t_k(t_k+1)]$ ($a_N = \xi/r_\phi$) and absorbing constant terms into $V_0$ yields weights $b_{Nj}(\zeta_0)$ of degree at most $1$; because $t_k/t_0 \le 1$ and $\sum 1/[t_k(t_k+1)] = O(1)$, the total coefficient norm is $O(N)$, covering $N = 2$ (empty interior) as well. Meanwhile, the Schur root condition rearranges to
\begin{equation}
\mu^2 d\big[(1 + \mu^2\xi^2)d - 2\xi(1 - \mu^2\xi^2)\big] \;\le\; 0, \qquad |\mu| \le 1.
\label{eq:sm_schur_band}
\end{equation}
The bracketed expression attains its maximum on $|\mu| \le 1$ at $|\mu| = 1$, where the chosen $d$ makes it vanish, so stability holds across the entire frequency band. Direct numerical cross-checks across $315$ combinations of $(N, \mu)$ agree to maximum discrepancy $4.42 \times 10^{-15}$.

\emph{Entire-function lower bound and literature placement.} At $\zeta_0 = \mathrm{i}$, unit-disk root stability forces $d \le 2\xi(1 - \xi^2)/(1 + \xi^2) \le 2\phi^{-5/2}$. At low frequencies $\zeta_0 = \mathrm{i}u/N$, the dominant root $1 - d\zeta_0 + O(\zeta_0^2)$ yields $V_j(\mathrm{i}u/N) = e^{-\mathrm{i}du j/N} + O_u(1/N)$. Extracting a weak-$*$ limit measure $\tilde{\nu}$ along a subsequence realizing $M_{\mathrm{lim}} = \liminf N\max_{|\mu|\le 1}|\mu r_N(\mathrm{i}\mu)|$ produces an entire function $g(u) = u e^{\mathrm{i}du/2}R(u)$ of exponential type at most $d/2$ with $|g(u)| \le M_{\mathrm{lim}}$ and $g'(0) = 1$. Bernstein's inequality [37] implies $1 \le (d/2)M_{\mathrm{lim}}$, so the asymptotic normalized squared residual cannot fall below $4/d^2 \ge \phi^5$. This lower bound applies strictly to the fixed-kernel second-order response class and does not rule out improvements by general constant-memory algorithms. Evaluating our one-step closing method directly on two-dimensional pure rotation at $\mu = \min(L, \pi L/(dN))$ yields normalized squared residuals of $5.305$, $4.711$, $9.934$, $10.728$, $11.054$, and $11.087$ at $N = 2, 6, 31, 100, 1{,}000, 10{,}000$ ($99.97\%$ of the upper bound; main Fig.~2C, right, dashed blue curve). Under the same evaluation convention, existing asymptotic upper bounds are $264$ for GOMA [34] and $16$ for FEG [5] and SHARP [33]; Dual-FEG [35] introduced terminal potentials and GRAAL [36] shares an unconstrained second-order core at $\varphi_{\mathrm{GRAAL}} = \sqrt{5}$. The full-memory nonadaptive Krylov squared lower bound of $27/4 = 6.75$ for quadratic minimax problems [38] also uses a Bernstein argument but applies to a different problem class and cannot be subtracted directly to price memory. Algebraic invariants of affinely equivalent first-order families are developed in [S5, S6].

\paragraph{4. Strongly nonmonotone higher-order last-iterate extensions ($a = 0.60$ three-phase theorem and four-phase numerical study).}
Across $a = rL \in (0, 1)$, we embed the terminal-star interior into a multi-phase explicit schedule: phase~1 ramps step sizes linearly over $O(1/(1-a))$ steps; phase~2 runs the zero-slack interior; for $a > 0.60$, phase~3 freezes accumulator inflows and releases stored energy over $O(1/\sqrt{1-a})$ steps; phase~4 executes the closing step. Evidence levels must be kept distinct: at $a = 3/5 = 0.60$, the rational three-phase schedule (without phase~3) is formally verified in Lean~4 for all $N \ge 5$ (Supplementary Table~\ref{tab:sm_lean}) with exact rational constant $863{,}970{,}250{,}000 / 2{,}715{,}764{,}769 \approx 318.1315$, giving $\|F(x_N)\|_2^2 \le 318.14 L^2\|x_0 - x_*\|_2^2 / (N - 1.8)^2$ ($0.591$ at $N = 25$; finite-$N$ SDP numerical bound $0.422$ vs.\ truncated FEG $8.59$). Four-phase schedules across $a \in (0, 0.99]$ are verified numerically via SDP and $50$-digit arithmetic (measuring $(1 - a)^2\alpha_{\mathrm{4ph}} \le 573.0$ at $1 - a = 10^{-8}$) rather than claimed as all-$N$ formal theorems.

On $200$-dimensional exact orthogonal block-antisymmetric operators $F(x) = Q D Q^\top x$ (first $50$ blocks $M_j = -a I_2 + \sqrt{1-a^2}R_2$, remaining $50$ spanning $L_j \in [0.25, 1]$, strictly verifying $L = 1$ and $rL = a$; Supplementary Fig.~\ref{fig:sm1}B and Supplementary Table~\ref{tab:sm_bench}, target $\|F\|_2 \le 10^{-6}$), EG+ [7], FEG [5], and Popov [29] diverge at $a \ge 0.60$, while the nested proximal method of Pethick \textit{et al.} [32] takes $14{,}436$ calls at $0.49$ and stalls for $0.60$ to $0.99$. Our known-parameter four-phase schedule with adaptive restarts converges in $762$, $1{,}505$, $4{,}152$, and $77{,}614$ calls at $a \in \{0.49, 0.60, 0.90, 0.99\}$; the parameter-free adaptive heuristic stalls at $0.99$ due to its internal $0.980$ cap.

\section*{Supplementary Text S2: Parameter-free secant adaptive heuristic and 164k-dimensional topology stress tests}

All Lean~4 theorems in the main text and Supplementary Text~S1 assume known $(L, r)$. To assess black-box behavior when $(L, r)$ are unknown, we tested an empirical adaptive wrapper (a numerical heuristic without a global formal proof). Each step estimates local constants $L_k = \|\Delta F_k\|_2 / \|\Delta x_k\|_2$ and $r_k = -\langle \Delta F_k, \Delta x_k \rangle / \|\Delta F_k\|_2^2$ from $\Delta x_k = x_k - x_{k-1}$ and $\Delta F_k = F(x_k) - F(x_{k-1})$, switching into the two-step-size OG stabilizer upon strong repulsion or residual growth and resuming terminal-star acceleration once smooth. All $16$ blind tests appear in Supplementary Table~\ref{tab:sm_blind} (criterion $\|F(x)\|_\infty < 10^{-8}$).

\begin{figure}[htbp]
\centering
\includegraphics[width=\textwidth]{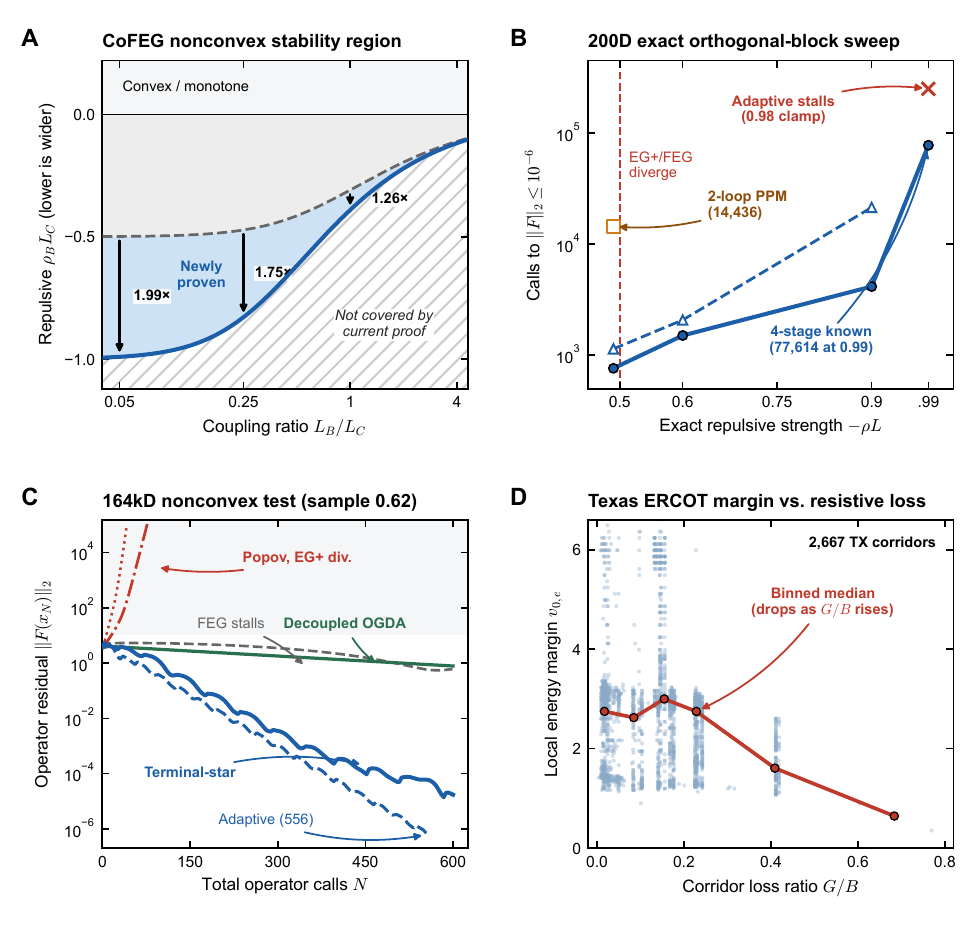}
\caption{\textbf{Nonconvex stability phase diagram, exact phase-transition scan, 164k-dimensional stress test, and Texas corridor $G/B$ trends.} (\textbf{A}) Proven nonconvex stability region of CoFEG across $L_B/L_C \in [0.05, 1]$, extending the sum-operator threshold to $1.26\times$--$1.99\times$ the FEG theory; hatched area is outside the proven range. (\textbf{B}) Four-point scan on $200$-D exact orthogonal block operators (target $\|F\|_2 \le 10^{-6}$): EG+ and FEG diverge beyond $0.50$, known-parameter four-phase terminal-star converges from $0.49$ through $0.99$, and the adaptive heuristic stalls at $0.99$ due to its $0.98$ cap. (\textbf{C}) $164{,}142$-D nonconvex stress test built on the U.S.\ 82k graph topology (distinct from swing ODEs): Popov and EG+ diverge, FEG stalls, and restarted/adaptive terminal-star methods reach $10^{-5}$ to $10^{-7}$ within $600$ calls. (\textbf{D}) Local thresholds $v_{0,e}$ across all $2{,}667$ Texas ERCOT corridors versus resistance-to-reactance ratio $G/B$; binned medians (red curve) decrease as $G/B$ rises.}
\label{fig:sm1}
\end{figure}

Independently of the AC swing ODEs in the main text, we also constructed high-dimensional nonconvex saddle stress tests on the synthetic U.S.\ $82{,}071$-bus ($164{,}142$-D) and EPIGRIDS $78{,}478$-bus ($156{,}956$-D) graph Laplacians (Supplementary Fig.~\ref{fig:sm1}C):
\begin{equation}
F(\theta, v) \;=\; \begin{bmatrix}
-a_{\mathrm{loss}} M_{\mathrm{loss}}\theta + w_{\mathrm{rot}} v + \beta_{\mathrm{ac}} B_f^\top\sin(B_f v) \\
-w_{\mathrm{rot}}\theta - a_{\mathrm{loss}} M_{\mathrm{loss}} v - \beta_{\mathrm{ac}} B_f^\top\sin(B_f \theta)
\end{bmatrix},
\label{eq:sm_ac_saddle}
\end{equation}
with $M_{\mathrm{loss}} = 0.5 I + 0.5 L_{\mathrm{loss}}$, $a_{\mathrm{loss}} = 0.62$, $w_{\mathrm{rot}} = 0.64$, and $\beta_{\mathrm{ac}} = 0.145$. Random probes yield $r_{\mathrm{sample}} L \approx 0.620$ and $0.617$, while extreme probes along the top eigenvector of $L_{\mathrm{loss}}$ reach $0.701$ to $0.781$. Within $600$ calls, Popov and EG+ diverge, FEG stalls at $0.58$ to $0.61$, OG stays bounded, restarted terminal-star reaches $1.25 \times 10^{-5}$, and the adaptive wrapper reaches $6.20 \times 10^{-7}$ in $0.36\;\mathrm{s}$ and $556$ calls ($2.14 \times 10^{-6}$ on EPIGRIDS 78k).

\section*{Supplementary Text S3: Multi-step phase cancellation and switching instability in nonsmooth primal--dual splitting}

\begin{figure}[htbp]
\centering
\includegraphics[width=\textwidth]{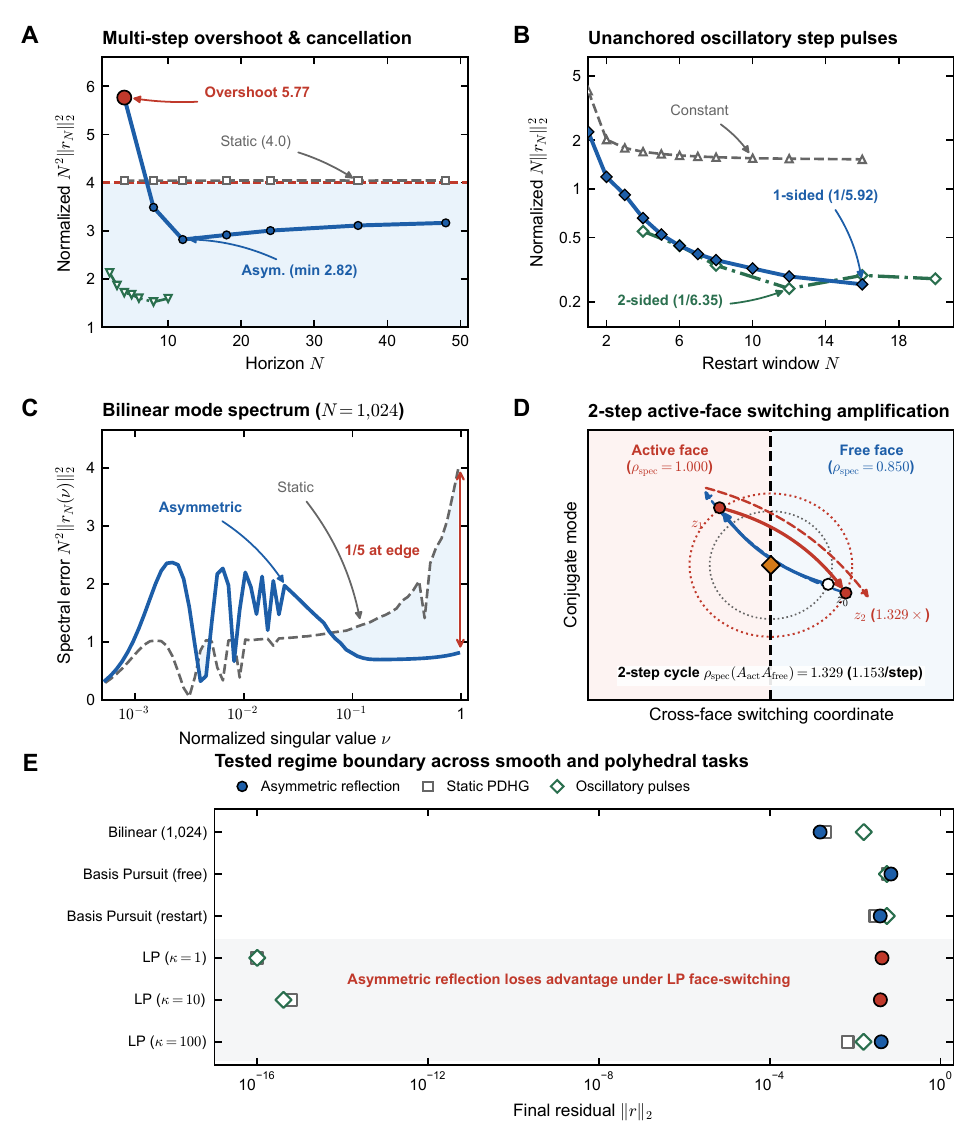}
\caption{\textbf{Multi-step phase cancellation and polyhedral switching instability in primal--dual splitting.} (\textbf{A}) Worst-case error of asymmetric reflection ($\tau\sigma L_M^2 = 1.40$): after a step-$4$ overshoot to $5.77$, it remains below the static bound $4$ across steps $8$ to $48$ (min $2.82$); green triangles show budget-tailored bounds. (\textbf{B}) Unanchored mirror-oscillating pulses reduce worst-case error to $1/6.35$ (smooth) and $1/5.92$ (one-sided nonsmooth) of constant steps. (\textbf{C}) $N = 1{,}024$ bilinear singular-value error spectrum, reducing edge peaks to $1/5$ of static (dashed gray). (\textbf{D}) Two-step face-switching amplification: individually stable faces combine to a two-step spectral radius of $1.329$. (\textbf{E}) Six-benchmark summary contrasting smooth rotational gains against polyhedral LP stalling (red circles), where restarted static and oscillating pulses reach $< 10^{-15}$.}
\label{fig:sm2}
\end{figure}

\begin{figure}[htbp]
\centering
\includegraphics[width=\textwidth]{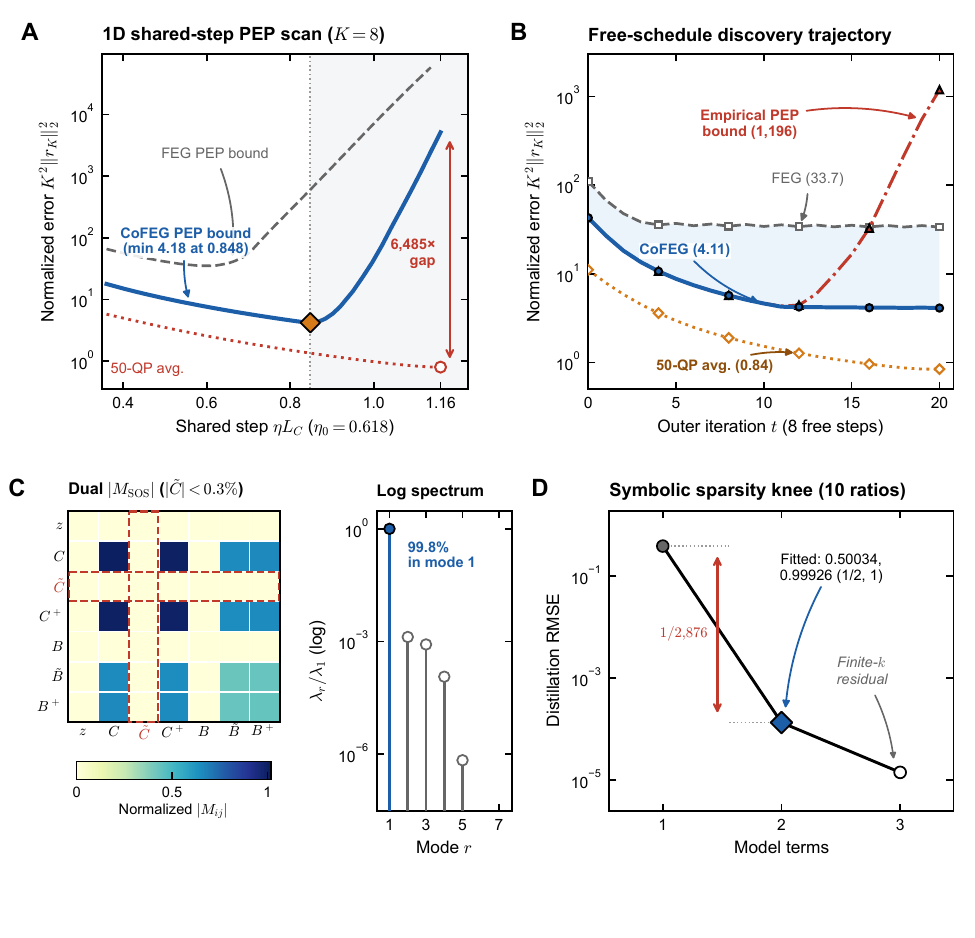}
\caption{\textbf{Four controlled diagnostics for three-operator splitting (CoFEG).} (\textbf{A}) One-dimensional shared step-size sweep at $K = 8$ ($\eta_0 = 0.618$): CoFEG minimizes the bound at $\eta L_C = 0.848$ ($4.184$), while empirical tuning on $50$ random QPs drops to $0.795$ at $1.16$ where the PEP bound spikes to $5{,}157$. (\textbf{B}) Twenty outer steps of eight-step free schedule optimization from $\eta_{\mathrm{init}} = 0.24$: CoFEG reaches $4.11$ vs.\ FEG $33.70$, while empirical mean tuning drives the worst-case bound to $1{,}196$. (\textbf{C}) Dual matrix $|M_{\mathrm{SOS}}|$ and eigenvalue spectrum at balanced coupling ($k = 100$, $\eta = 0.78$): unused $\tilde{C}$ stays below $0.3\%$ and $99.8\%$ of spectral mass lies in the leading five modes. (\textbf{D}) Sparse symbolic regression across ten coupling ratios, yielding coefficients $0.50034$ and $0.99926$.}
\label{fig:sm3}
\end{figure}

For convex--concave saddle problems $\min_x \max_y f(x) + \langle Mx, y \rangle - h^*(y)$ ($\|M\|_2 \le L_M$), classical PDHG [S2] and anchored PDHG [S3] require a fixed metric distance to shrink at every step, capping $\tau\sigma L_M^2 < 1$ with normalized worst-case bound $4$. Keeping one matrix--vector product each for $M$ and $M^\top$ per step and constant memory, relaxing single-step contraction inside Eq.~(\ref{eq:sm_pep}) yields an asymmetric reflection rule ($u_0 = x_0, v_0 = y_0$; at $k = 0$ set $a_x = a_y = p_v = p_u = 0$; final residual evaluated at $(u_N, v_N)$):
\begin{equation}
\begin{aligned}
u_{k+1} &\;=\; \mathrm{prox}_{\tau f}\Big((1 - a_x)x_k + a_x u_k - \tau M^\top\big((1 - p_v)y_k + p_v v_k\big)\Big), \\
v_{k+1} &\;=\; \mathrm{prox}_{\sigma h^*}\Big((1 - a_y)y_k + a_y v_k + \sigma M\big((1 + \theta_{\mathrm{ext}})u_{k+1} - \theta_{\mathrm{ext}} x_k + p_u(u_k - x_k)\big)\Big), \\
x_{k+1} &\;=\; \beta_k x_0 + (1 - \beta_k)\big(r_x u_{k+1} + (1 - r_x)x_k\big), \quad
y_{k+1} \;=\; \beta_k y_0 + (1 - \beta_k)\big(r_y v_{k+1} + (1 - r_y)y_k\big),
\end{aligned}
\label{eq:sm_pdhg}
\end{equation}
where $\beta_k = 1 / (k + 1 + d_b)$. At $L_M = 1$, the ten optimized parameters are $\tau = 1.548$, $\sigma = 0.902$, $\theta_{\mathrm{ext}} = 0.307$, $r_x = 0.965$, $r_y = 1.729$, $a_x = -0.245$, $a_y = 0.102$, $p_v = 0.430$, $p_u = -0.596$, and $d_b = 2.381$, giving $\tau\sigma L_M^2 = 1.396 \approx 1.40$. SDP checks confirm that no per-step decreasing quadratic Lyapunov function exists: the rule permits a step-$4$ worst-case overshoot to $5.77$ in exchange for staying below $4$ across steps $8$ to $48$ (minimum $2.82$ at step $12$, $1/1.43$ of static $4.04$; budget-specific tuning reaches $1.52$ at $N = 8$, Supplementary Fig.~\ref{fig:sm2}A). On the $N = 1{,}024$ bilinear singular-value error spectrum (Supplementary Fig.~\ref{fig:sm2}C), the edge envelope drops to $1/5$ of static ($0.81$ vs.\ $4.03$) and the global peak falls to $2.37$.

Removing anchoring for periodic restarts produces mirror-reversed oscillating step pulses ($\sigma_k = \tau_{N+1-k}$), reducing $N$-normalized worst-case error to $1/6.35$ (two-sided smooth, $N = 12$) and $1/5.92$ (one-sided nonsmooth, $N = 16$) of constant steps (Supplementary Fig.~\ref{fig:sm2}B). On polyhedral linear programs ($\kappa = 1, 10$), however, asymmetric reflection stalls from active-set switching (Supplementary Fig.~\ref{fig:sm2}D, E and Supplementary Table~\ref{tab:sm_bench}): although the free face ($\rho_{\mathrm{spec}} = 0.850$) and active projected face ($\rho_{\mathrm{spec}} = 1.000$) are individually stable, alternating between them raises the two-step spectral radius to $\rho_{\mathrm{spec}}(A_{\mathrm{act}}A_{\mathrm{free}}) = 1.329$ (effective per-step factor $1.153$), whereas restarted static and oscillating pulses converge to $< 10^{-15}$.

\section*{Supplementary Text S4: Three-operator splitting (CoFEG) and power-grid dispatch benchmarks}

\paragraph{1. Full algorithm, combined nonmonotone assumption, and literature placement.}
Let $b_k$ track cumulative steps ($b_{k+1} = b_k + \eta_k$), $s_k = b_k / b_{k+1}$, and $r_k \in A(z_k) + B(z_k) + C(z_k)$ be the selected graph residual. For nonmonotone extensions, let $\rho_{\mathrm{sum}} \le 0$ parameterize the sum operator $R = A + B + C$, assuming directly that all $(x, r(x)), (y, r(y)) \in \mathrm{gra}(R)$ satisfy the combined inequality
\begin{equation}
\langle r(x) - r(y),\, x - y \rangle \;\ge\; L_C^{-1}\|C(x) - C(y)\|_2^2 + \rho_{\mathrm{sum}}\|r(x) - r(y)\|_2^2,
\label{eq:sm_cofeg_comp}
\end{equation}
with the convex monotone case given by $\rho_{\mathrm{sum}} = 0$. Assuming negative comonotonicity on $B$ alone does not suffice to deduce Eq.~(\ref{eq:sm_cofeg_comp}) via Young's inequality. As a counterexample, let $J$ be the $90^\circ$ planar rotation and set $A = -J$, $B = J - I/10$, $C = 0$, and $L_C = 1$. Then $A$ is maximally monotone and $B$ has Lipschitz constant $\sqrt{1.01}$ and pairwise comonotonicity parameter $\rho_B = -10/101$ (inside the allowable range), yet the sum $R = -I/10$ requires $-0.1 \ge 0.01\rho_{\mathrm{sum}}$, i.e., $\rho_{\mathrm{sum}} \le -10$, far outside the theorem range. The reduction lemma in \texttt{CoFEGTheorems.lean} acts on $\Delta r - \Delta C = \Delta(A + B)$, so bounding $\Delta B$ alone misses $\Delta A$. The nonmonotone theorem therefore assumes Eq.~(\ref{eq:sm_cofeg_comp}) directly on the sum operator, which must be checked for any concrete splitting.

For $\rho_{\mathrm{sum}} > -\eta_\infty / 2$ ($\eta_\infty = 4 / (L_C + \sqrt{L_C^2 + 16L_B^2})$) and $b_k > 0$, finite-step sizes $\eta_k > 0$ are chosen as the positive root of the startup quadratic inequality (which approaches main Eq.~8 as $b_k$ grows without bound at $\rho_{\mathrm{sum}} = 0$)
\begin{equation}
2 L_B^2 b_k (\eta_k - 2\rho_{\mathrm{sum}})^2 + L_C (\eta_k - 2\rho_{\mathrm{sum}})(b_k + \eta_k) \;\le\; 2 b_k,
\label{eq:sm_cofeg_step}
\end{equation}
requiring $b_0 > -2\rho_{\mathrm{sum}}$ for a uniform positive step floor. As $b_k$ grows, $u_k = \eta_k - 2\rho_{\mathrm{sum}}$ increases monotonically toward $\eta_\infty$. The single-call CoFEG update and potential function are
\begin{equation}
\begin{aligned}
\tilde{z}_k &\;=\; (1 - s_k) z_0 + s_k (z_k - \eta_k r_k), \\
z_{k+1} &\;=\; J_{(\eta_k - 2\rho_{\mathrm{sum}}) A}\Big((1 - s_k) z_0 + s_k z_k - 2\rho_{\mathrm{sum}} s_k r_k - (\eta_k - 2\rho_{\mathrm{sum}})\big(C(z_k) + B(\tilde{z}_k)\big)\Big),
\end{aligned}
\label{eq:sm_cofeg_update}
\end{equation}
\begin{equation}
\Phi_k^{(\rho_{\mathrm{sum}})} \;=\; \Big(\frac{b_k^2}{2} - \rho_{\mathrm{sum}} b_k\Big)\|r_k\|_2^2 + b_k \langle r_k, z_k - z_0 \rangle.
\label{eq:sm_cofeg_pot}
\end{equation}
Lean~4 (Supplementary Table~\ref{tab:sm_lean}) verifies $\Phi_{k+1}^{(\rho_{\mathrm{sum}})} \le \Phi_k^{(\rho_{\mathrm{sum}})}$ under Eq.~(\ref{eq:sm_cofeg_step}). At $\rho_{\mathrm{sum}} = 0$, general monotone $L_B$-Lipschitz $B$ uses the general first step $(L_C + L_B)\eta_0 \le 1$, whereas skew-symmetric $B$ ($\langle B(x)-B(y), x-y\rangle = 0$) permits the tighter first step $L_C\eta_0 + L_B^2\eta_0^2 \le 1$; both imply $\Phi_1^{(0)} \le 0$ and $\|r_N\|_2^2 \le (4/b_N^2)\|z_0 - z_*\|_2^2$ for all $N \ge 1$. For $\rho_{\mathrm{sum}} \le 0$ from arbitrary $b_0 > 0$, the general bound retains the initial residual term, $b_N^2\|r_N\|_2^2 \le 4\|z_0 - z_*\|_2^2 + 2(b_0^2 - 2\rho_{\mathrm{sum}} b_0)\|r_0\|_2^2$, simplifying whenever $\Phi_1^{(\rho_{\mathrm{sum}})} \le 0$ (e.g., skew $B$ with tight first step and $b_1 = \eta_0 + 2\rho_{\mathrm{sum}} \ge 0$). Note the residual convention: theorems bound the selected graph residual $r_k$, whereas experiments monitor the natural fixed-step projected residual $r_{\mathrm{KKT}}(z) = \gamma_{\mathrm{ref}}^{-1}\|z - J_{\gamma_{\mathrm{ref}} A}(z - \gamma_{\mathrm{ref}}(B(z) + C(z)))\|_2$, which satisfies $r_{\mathrm{KKT}}(z_k) \le \|r_k\|_2$ by nonexpansiveness of the resolvent.

In prior literature, FBHF [41] already uses one evaluation of $C$ per step and shares the asymptotic threshold $\eta_\infty$; based on its published abstract, Zong and Qin [42] also report $o(1/k)$ tangential-residual acceleration for three-operator inclusions. Because the abstract does not detail call counts or explicit constants, our claims are confined strictly to our specific single-call recursion, explicit startup conditions, finite-step weight sequence, and Lean~4--verified $O(1/K^2)$ last-iterate squared graph-residual bounds.

\paragraph{2. Data provenance, model checks, and accounting calibration for physical power-grid dispatch.}
We distinguish three data tiers. Tier~1 comprises public original grid and 5-minute paired forecast/actual time series from NREL RTS-GMLC [40]: $73$ buses, $158$ linear-cost generators ($c_2 = 0$), $120$ rated branches, and $105{,}408$ annual 5-minute intervals (first nine months, $78{,}912$ steps, for planning; final three months, $26{,}496$ steps, for out-of-sample testing; 5-minute net-load error mean $-54.08\;\mathrm{MW}$, SD $510.52\;\mathrm{MW}$, 5th--95th percentiles $-920.2$ to $+791.3\;\mathrm{MW}$). Tier~2 comprises the public geographic synthetic Texas A\&M ACTIVSg82k suite [39]: Texas ERCOT ($2{,}000$ buses, $486$ generators, $3{,}206$ rated lines, zero missing ratings), Western WECC ($10{,}024$ buses, $2{,}068$ generators, $10{,}268$ rated lines, $3$ HVDC ties), and Continental U.S.\ ($82{,}071$ buses, $812.68\;\mathrm{GW}$ load, $11{,}106$ generators, $82{,}140$ rated lines, $17$ HVDC ties). On Continental U.S., only $9$ base-case overloaded Eastern lines (indices $37746$, $37776$, $39090$, $39117$, $39118$, $39573$, $39574$, $55807$, and $56025$; $0.011\%$ of rated lines, base overloads $0.76$ to $83.48\;\mathrm{MW}$) had thermal limits relaxed to the minimum needed for base-case feasibility. Tier~3 specifies explicit recourse and ambiguity parameters: unserved load and reserve shortfall at $\$3{,}500/\mathrm{MWh}$, renewable curtailment at $\$100/\mathrm{MWh}$, post-contingency line overload at $\$1{,}000/\mathrm{MWh}$; distributionally robust dispatch (DR-OPF) clusters 5-minute scenarios by net-load ramp into $M = 12$ weather regimes over the ambiguity ball $\mathcal{U}_{\mathrm{DRO}} = \{q \in \Delta_M : \|q - \bar{q}\|_2 \le r\}$ with $\lambda_{\mathrm{DRO}} = 0.35$ and $r = 0.35$.

In operator verification, linear DC-OPF (Regime~1) removes the balance-distorting dual regularizer ($\gamma_{\mathrm{adv}} = 0$), leaving skew-symmetric linear $B$ (tight first step applies). DR-OPF (Regime~2) absorbs the convex set $\mathcal{U}_{\mathrm{DRO}}$ into $A$, leaving nonlinear monotone $L_B$-Lipschitz adversarial coupling $B$ (general first step applies); linear-coupling solvers PD3O [43], OSQP, and HiGHS QP cannot solve Regime~2 directly.

All engineering metrics in main Fig.~3 and Supplementary Table~\ref{tab:sm_phys_dispatch} are calibrated as follows:
\begin{itemize}
\setlength{\itemsep}{2pt}
\item \textbf{Checkpoint spacing and first recorded pass:} On Texas DR-OPF ($S = 78{,}912$), CoFEG first records meeting all four Supplementary Table~\ref{tab:sm_phys_dispatch} criteria at $K = 2{,}500$ ($19.36\;\mathrm{s}$; R-CoFEG $21.06\;\mathrm{s}$). FEG had no intermediate checkpoint between $2{,}500$ and $7{,}000$ calls, first recording a pass at $7{,}000$ calls ($48.28\;\mathrm{s}$); FBHF was separately retested and first recorded a pass at $5{,}200$ calls ($48.97\;\mathrm{s}$); OGDA at $62.71\;\mathrm{s}$. Because checkpoint spacing affects exact first-pass time, all call tiers are listed separately.
\item \textbf{Equal-budget corridor comparison, zero-overload check, and independent 6-s snapshot:} Main Fig.~3C compares all methods strictly at $2{,}500$ full-scenario evaluations under exact $67.11\;\mathrm{GW}$ gridwide balance: CoFEG first records $0.00\;\mathrm{MW}$ base overload at $K = 1{,}000$ ($7.76\;\mathrm{s}$, residual $0.204$) and meets all four targets at $K = 2{,}500$ ($6.7\%$ cost gap, $0.076\;\mathrm{MW}$ max forecast overload, residual $0.086$). Across three representative corridors, FBHF has the lowest multi-scenario overload frequency on San Angelo ($8.2\%$ vs.\ $10.4\%$ for CoFEG and $12.0\%$ for FEG), yet FBHF and FEG still overload northern Iowa Park--Electra ($251\;\mathrm{MW}$ limit) by $1.8$ and $18.8\;\mathrm{MW}$, whereas CoFEG lowers it to $246.6\;\mathrm{MW}$; across all $3{,}206$ rated lines, CoFEG's maximum remaining overload is $0.076\;\mathrm{MW}$ on central Cleburne--Grandview ($187\;\mathrm{MW}$). Separately, in the first Suite~2 wall-clock snapshot exceeding $6.0\;\mathrm{s}$ (CoFEG $6.161\;\mathrm{s}$ vs.\ FEG $6.203\;\mathrm{s}$, archived in Supplementary Table~\ref{tab:sm_phys_dispatch}), West Texas (Zone~2) 95th-percentile reserve shortfall drops from $870.62$ to $23.78\;\mathrm{MW}$, and summed per-line 95th-percentile overloads drop from $6{,}041.3$ to $4{,}279.5\;\mathrm{MW}$.
\item \textbf{Reference cost source and commercial solver scope:} High-scenario reference costs come from $15{,}000$-step GPU solves (termed ``high-precision reference''). MOSEK ran on Texas at $S = 256$ ($5.54\;\mathrm{s}$) and $S = 1{,}024$ ($27.37\;\mathrm{s}$), and was not run at $S \ge 4{,}096$; no capacity-ratio extrapolations are made.
\item \textbf{Legacy audit and U.S.\ 82k simultaneous reporting:} An archived legacy U.S.\ 82k test ($\gamma_{\mathrm{adv}} = 0.05$) exhibited a $-188.31\;\mathrm{GW}$ total power deficit, $98.8\%$ caused by dual regularization distorting Kirchhoff balance. After correction, all four grids achieve $0.000\;\mathrm{MW}$ total system balance; on U.S.\ 82k ($S = 16{,}384$, $K = 1{,}500$), R-CoFEG and CoFEG show maximum nodal imbalances of $51.0$ and $13.6\;\mathrm{MW}$ and maximum line overloads of $90.02\;\mathrm{MW}$ ($58$ lines) and $86.06\;\mathrm{MW}$ ($93$ lines), reported side by side in Supplementary Table~\ref{tab:sm_phys_dispatch}.
\end{itemize}

Beyond dispatch, Supplementary Table~\ref{tab:sm_bench} includes two non-strongly-monotone and nonconvex controls: on $1{,}200$-D degenerate nonlinear-$B$ saddle problems, CoFEG reduces squared residual to $1/16.9$--$1/14.8$ of FBHF at equal $C$ calls ($1/14.9$--$1/12.5$ at equal wall time); on a $2{,}000$-D combined nonmonotone game ($\rho_{\mathrm{sum}} = -0.45$), FBHF diverges, FEG stalls at $0.664$, CoFEG reaches $1.51 \times 10^{-2}$, and R-CoFEG reaches $8.43 \times 10^{-10}$.

\paragraph{3. Operational-decision scope.}
The dispatch experiments above evaluate single-snapshot distributionally robust formulations under controlled budgets, physical feasibility, and spatial risk metrics. Quantifying end-to-end operational savings in real-time electricity markets would additionally require multi-period rolling clearing with feasibility restoration, full data-preparation-to-dispatch latency breakdowns, storage dynamics, multi-interval ramping, and $N-1$ contingency constraints, which lie outside the scope of the present study.

\section*{Supplementary Text S5: Lossy AC multi-machine models, volume sampling, and time-domain verification}

In an $N_{\mathrm{gen}}$-machine AC grid, the $m = N_{\mathrm{gen}} - 1$ relative rotor angle deviations $u_i = \delta_i - \delta_i^*$ and frequency deviations $\omega_i = \dot{u}_i$ form $y = (u, \omega) \in \mathbb{R}^{2m}$ governed by the lossy swing equations
\begin{equation}
M_i \dot{\omega}_i \;=\; -D_i \omega_i + P_{m,i} - B_{i0}\sin\delta_i - G_{i0}\cos\delta_i
- \sum_{j \neq 0, i}\Big[B_{ij}\sin(\delta_i - \delta_j) + G_{ij}\cos(\delta_i - \delta_j)\Big],
\label{eq:sm_swing}
\end{equation}
where $M_i$, $D_i$, and $P_{m,i}$ are inertia, damping, and mechanical power, $B_{ij}$ is synchronizing susceptance, and $G_{ij} > 0$ is transfer conductance from line resistance. In $d = 2m$ phase dimensions, paired ray searches along $4{,}000$ uniform unit directions $e_r \in \mathbb{S}^{d-1}$ compute boundary radii $r(e_r)$ and $r_{\mathrm{lin}}(e_r)$, estimating Lebesgue volume ratios via $\widehat{R}_{\mathrm{vol}} = (\sum_r r(e_r)^d)/(\sum_r r_{\mathrm{lin}}(e_r)^d)$ with bootstrap $95\%$ confidence intervals and geometric-mean radius ratios via $\exp(\frac{1}{n}\sum_r \ln(r(e_r)/r_{\mathrm{lin}}(e_r)))$.

On the $u_2 = \omega_2 = 0$ slice of the lossy $3$-machine grid ($G/B = 0.40$; Supplementary Table~\ref{tab:sm_grid}), a $53 \times 53$ initial-state grid integrated for $45\;\mathrm{s}$ (recovery criterion $\|y(45)\|_2 < 0.01$) identifies $1{,}918$ recovering states: the linear criterion $V_{\mathrm{lin}}$ covers $155$ ($8.1\%$), whereas the unit-circle nonlinear proof covers $904$ ($47.1\%$). Along $\omega_1 = 0$, linear and nonlinear normalized energies are $4.435$ and $0.945$ at $u_1 = 1.7\;\mathrm{rad}$ (proven and recovers), $4.821$ and $1.027$ at $u_1 = 1.8\;\mathrm{rad}$ (neither proven yet recovers), and $5.199$ and $1.107$ at $u_1 = 1.9\;\mathrm{rad}$ (fails to recover). Across all four regional models, $300$ high-precision $60\;\mathrm{s}$ RK45 trajectories per grid (including $150$ boundary states at $0.999\,r(e_r)$ along random rays) converge smoothly to equilibrium (Supplementary Table~\ref{tab:sm_grid}).

\clearpage
\section*{Supplementary Tables S1 to S10}

\begin{table}[htbp]
\centering
\caption{\textbf{Overview of mechanisms, assumptions, and evidence levels across all modules.}}
\label{tab:sm_master}
\scriptsize
\renewcommand{\arraystretch}{1.22}
\begin{tabularx}{\textwidth}{@{}>{\raggedright\arraybackslash}p{2.7cm}>{\raggedright\arraybackslash}p{3.0cm}>{\raggedright\arraybackslash}p{3.7cm}>{\raggedright\arraybackslash}X@{}}
\toprule
\textbf{Module} & \textbf{Prior simplification relaxed} & \textbf{Proof optimization and construction} & \textbf{Main result, evidence level, and scope} \\
\midrule
Two-step-size OG vs.\ EG (weak Minty range) & Conflating OG with EG at $a < 1/2$, or spectral norm with spectral radius & Exact four-term completion of squares for $E_k$ (Eq.~\ref{eq:sm_og_id}) plus linear/rotational endpoint witnesses & Exact uniform fixed-step ranges: $[0, 1/2)$ for EG, $[0, 1)$ for OG; contradicts ICML 2023 Thm.~4.5 on $[1/2, 1)$ ($120^\circ$ Schur margin $85/12544 > 0$); unconstrained deterministic zero-admitting class \\
\addlinespace[3pt]
Terminal-star monotone root finding ($\phi^5$ constant) & Adjacent-chain pairings (FEG/SHARP limit $16$) & Constant-memory accumulator inspired by free-history duals, one-step closing, and 1D saturated witness & Lean~4 two-sided proof $\lim C_N = \phi^5 \approx 11.09$ for $N \ge 2$ ($30.7\%$ below $16$); optimal in fixed-kernel 2nd-order linear-response class via membership lemma; $27/4$ applies to full-memory class \\
\addlinespace[3pt]
Nonsmooth primal--dual splitting (SM control) & Single-step fixed-metric contraction ($\tau\sigma L_M^2 < 1$, bound $4$) & Asymmetric reflection ($\tau\sigma L_M^2 = 1.40$) and mirror-oscillating pulses ($\sigma_k = \tau_{N+1-k}$) & Below $4$ for $N = 8$--$48$ (min $2.82$); pulses cut error to $1/6.35$--$1/5.92$; polyhedral LP switching gives two-step spectral radius $1.329$, marking boundary \\
\addlinespace[3pt]
Three-operator CoFEG and grid dispatch & Lumping $B$ and $C$ (two sweeps of $C$ per step) & Single-$C$ call, anchoring, and finite-step startup recursion (limit $\eta_\infty$) & Lean~4 $O(1/K^2)$ last-iterate graph-residual bounds (convex and combined nonmonotone); Texas $78{,}912$-scenario DR-OPF first pass $19.36\;\mathrm{s}$ vs.\ FEG $48.28\;\mathrm{s}$; linear $B$ favors PD3O/FBHF, small $S$ favors MOSEK \\
\addlinespace[3pt]
Lossy AC grid stability (fixed-physics proof reallocation) & Lossless energy, linearization, dense $O(N_{\mathrm{bus}}^4)$ SOS, fixed admittance weights & Unit-circle lift, zero-sum local flux split ($O(|E|)$), and targeted hub weight reallocation & Fixed physics and fixed $V(z)$: reweighting $26/82{,}071$ buses cuts target-$0.20$ failures from $35$ to $0$ ($9.03\times$ baseline $0.02215$, $194.89\;\mathrm{s}$); uniform 24-worker scan $192.84\;\mathrm{s}$; double-precision MOSEK checks and $17$ HVDC ties ($0.0802$) reported separately \\
\bottomrule
\end{tabularx}
\end{table}

\begin{table}[htbp]
\centering
\caption{\textbf{Index of Lean~4 formally verified theorems and scope (verified on abstract \texttt{RealInnerProd} / \texttt{OrderedField} with zero \texttt{sorry} and zero custom axioms).}}
\label{tab:sm_lean}
\scriptsize
\renewcommand{\arraystretch}{1.18}
\begin{tabularx}{\textwidth}{@{}>{\raggedright\arraybackslash}p{3.35cm}>{\raggedright\arraybackslash}p{4.85cm}>{\raggedright\arraybackslash}p{3.30cm}>{\raggedright\arraybackslash}X@{}}
\toprule
\textbf{Source file (\texttt{ProofOpt/})} & \textbf{Core theorem identifier} & \textbf{Lean~4 verified result} & \textbf{Exact hypotheses and uncovered parts} \\
\midrule
\texttt{GoldenExactPhi5OneStep.lean} & \texttt{golden\_phi5\_onestep\_exact\_upper} & All $N \ge 2$, $\|F(x_N)\|_2^2 \le \phi^5 L^2\|x_0-x_*\|_2^2/(N+\sqrt{5}/2-1)^2$ & Unconstrained; monotone $L$-Lipschitz; one-step zero-slack closing; known $L$ and preset $N$ \\
\texttt{GoldenExactPhi5OneStep.lean} & \texttt{golden\_phi5\_onestep\_exact\_1d\_lower} & All $N \ge 2$, 1D saturated witness attains $\|F_N(x_N)\|_2^2 \ge \phi^5 L^2 R_0^2/(N+5)^2$ & Explicit 1D witness for same method; supremum limit and response-class lemma proved analytically \\
\texttt{GoldenExactPhi5.lean} & \texttt{golden\_phi5\_exact\_upper} / \texttt{exact\_1d\_lower} & All $N \ge 3$, two-step Pythagorean closing with denominators $(N-2+s_L)^2$ and $(N+9/2)^2$ & Same class; two-step closing ($s_L \approx 2.126$) sharing limit $\phi^5$ \\
\texttt{GoldenDecoupledTheorems.lean} & \texttt{monotone\_allN\_breaks\_feg\_16\_record} & All $N \ge 2$, rational precursor bound $< 11.62/(N+0.1)^2$ (\texttt{SharpRational.lean} $11.56925$) & Unconstrained; monotone $L$-Lipschitz; rational precursor variant \\
\texttt{GoldenDecoupledTheorems.lean} & \texttt{decoupled\_ogda\_weak\_mvi\_allN\_rate} & Stepwise identity~(\ref{eq:sm_og_id}) and initialized sum bound~(\ref{eq:sm_dogda_sum}) & Unconstrained weak Minty; arbitrary init, iterate convergence, endpoint witness, and $120^\circ$ Schur check done analytically/SymPy \\
\texttt{GoldenDecoupledTheorems.lean} & \texttt{cohypo\_beyond\_half\_barrier\_allN\_rate} & All $N \ge 5$, $a = 3/5 = 0.60$ three-phase bound $\le 318.14/(N-1.8)^2$ ($0.591$ at $N=25$) & Covers $a = 0.60$ three-phase schedule only; other $a$ four-phase runs and $0.422$ are numerical \\
\texttt{CoFEGTheorems.lean} & \texttt{cofeg\_3op\_allN\_rate} / \texttt{cofeg\_3op\_base\_from\_lip} & All $N \ge 1$, $\|r_N\|_2^2 \le (4/b_N^2)\|z_0-z_*\|_2^2$ (general first step $(L_C+L_B)\eta_0 \le 1$) & $A$ maximally monotone, $B$ monotone $L_B$-Lipschitz, $C$ $1/L_C$-cocoercive; $r_N$ is graph residual \\
\texttt{CoFEGTheorems.lean} & \texttt{cofeg\_3op\_base\_from\_skew} / \texttt{cofeg\_comonotone\_base\_from\_skew} & Skew $B$ tight first step $L_C\eta_0 + L_B^2\eta_0^2 \le 1$ gives $\Phi_1 \le 0$ & Same plus skew $B$; nonmonotone case also requires $b_1 = \eta_0 + 2\rho_{\mathrm{sum}} \ge 0$ \\
\texttt{CoFEGTheorems.lean} & \texttt{cofeg\_comonotone\_allN\_rate\_from\_zero} & All $N \ge 0$, $b_N^2\|r_N\|_2^2 \le 4\|z_0-z_*\|_2^2 + 2(b_0^2-2\rho_{\mathrm{sum}} b_0)\|r_0\|_2^2$ & Assumes combined condition~(\ref{eq:sm_cofeg_comp}) on $A+B+C$ and $b_0 > -2\rho_{\mathrm{sum}}$ \\
\bottomrule
\end{tabularx}
\end{table}

\begin{table}[htbp]
\centering
\caption{\textbf{Exact orthogonal-block phase transition (top), high-dimensional topology stress tests and CoFEG controls (middle), and PDHG and classical benchmarks (bottom).}}
\label{tab:sm_bench}
\scriptsize
\setlength{\tabcolsep}{2.2pt}
\renewcommand{\arraystretch}{1.15}
\begin{tabularx}{\textwidth}{@{}>{\raggedright\arraybackslash}p{3.75cm}>{\raggedright\arraybackslash}p{2.35cm}>{\raggedright\arraybackslash}p{2.25cm}>{\raggedright\arraybackslash}p{2.00cm}>{\raggedright\arraybackslash}X>{\raggedright\arraybackslash}p{2.05cm}@{}}
\toprule
\textbf{Exact orthogonal blocks ($\|F\|_2 \le 10^{-6}$)} & \textbf{4-phase star calls} & \textbf{Primary baseline} & \textbf{Secondary baseline} & \textbf{Key comparison} & \textbf{Adaptive heuristic} \\
\midrule
Orthogonal blocks (200-D, $a = 0.49$) & 762 (4-phase) & 14,436 (Pethick PPM) & Stalls $3.75\times 10^{-2}$ (FEG) & $1/19$ calls vs.\ nested PPM & 1,140 calls \\
Orthogonal blocks (200-D, $a = 0.60$) & 1,505 (4-phase) & Diverges (Popov/EG+/FEG) & Stalls $2.39\times 10^{-3}$ (PPM) & Single-loop pass beyond $0.50$ & 2,075 calls \\
Orthogonal blocks (200-D, $a = 0.90$) & 4,152 (4-phase) & Diverges (incl.\ 4-step) & Stalls $2.67\times 10^{-1}$ (PPM) & Single-loop pass beyond $0.632$ & 21,395 calls \\
Orthogonal blocks (200-D, $a = 0.99$) & 77,614 (4-phase) & Diverges (all 4) & Stalls $3.71$ (PPM) & Converges $1\%$ from limit & Stalls ($0.980$ cap) \\
\midrule
\textbf{Benchmark (RTX 5070 / multicore)} & \textbf{New residual} & \textbf{Primary baseline} & \textbf{Secondary baseline} & \textbf{Key comparison} & \textbf{Time (ms, new/base)} \\
\midrule
U.S.\ 82k graph test (164k-D, $a_{\mathrm{s}}\approx 0.62$) & $6.20\times 10^{-7}$ (adapt.) & Stalls $0.61$ (FEG) & Diverges (EG+, Popov) & Below $10^{-6}$ in $556$ calls & 360 / stalls \\
EPIGRIDS 78k test (157k-D, $0.62$) & $2.14\times 10^{-6}$ (adapt.) & Stalls $0.58$ (FEG) & Diverges (EG+, Popov) & Reaches $2.14\times 10^{-6}$ in $600$ calls & 394 / stalls \\
Legacy U.S.\ 82k dispatch ($\gamma_{\mathrm{adv}}=0.05$) & $1.12\times 10^{-2}$ / $5.22\times 10^{-3}$ (R) & $3.49\times 10^{-2}$ (FEG/OGDA) & $2.93\times 10^{-3}$ (FBHF) & Archived control ($-188.3\;\mathrm{GW}$ gap; fixed in Supplementary Table~S8) & 1,001 / 2,379$^*$ \\
Legacy U.S.\ 82k dispatch ($L_B/L_C=0.50$) & $2.28\times 10^{-2}$ / $1.42\times 10^{-2}$ (R) & $5.59\times 10^{-2}$ (FEG/OGDA) & $8.17\times 10^{-3}$ (FBHF) & Archived control ($1/2.98$ calls vs.\ FEG) & 910 / 2,050$^*$ \\
Legacy EPIGRIDS 78k dispatch ($0.25$) & $4.24\times 10^{-3}$ / $2.70\times 10^{-3}$ (R) & $1.16\times 10^{-2}$ (FEG/OGDA) & $1.43\times 10^{-3}$ (FBHF) & Archived control ($1/3.50$ calls vs.\ FEG) & 1,048 / 2,405$^*$ \\
Degenerate nonlinear-$B$ saddle (1,200-D, $0.50$) & $7.03\times 10^{-3}$ (CoFEG) & $2.89\times 10^{-2}$ (FBHF) & $1.98\times 10^{-2}$ (FEG) & Sq.\ error $1/16.9$ FBHF (equal time $1/14.9$) & 1,695 / 1,519 \\
Degenerate nonlinear-$B$ saddle (1,200-D, $0.25$) & $5.15\times 10^{-3}$ (CoFEG) & $1.98\times 10^{-2}$ (FBHF) & $1.70\times 10^{-2}$ (FEG) & Sq.\ error $1/14.8$ FBHF (equal time $1/12.5$) & 1,915 / 1,666 \\
Combined nonmonotone game (2,000-D, $\rho_{\mathrm{sum}}=-0.45$) & $1.51\times 10^{-2}$ / $8.43\times 10^{-10}$ (R) & Diverges (FBHF) & $0.664$ (FEG) & Sole stable convergence inside $-\eta_\infty/2$ & 469 / diverges \\
\midrule
\textbf{Classical high-D and PDHG benchmarks} & \textbf{New residual} & \textbf{Primary baseline} & \textbf{Secondary baseline} & \textbf{Key comparison} & \textbf{Time (ms, new/base)} \\
\midrule
Bilinear worst spectrum ($N=1{,}024$) & $0.00150$ (asym.) & $0.00196$ (static) & $0.01583$ (pulse) & Sq.\ error $1/1.70$ & 95.9 / 95.8 \\
Polyhedral LP (500-D, $\kappa=1, 10$) & $0.042$ / $0.039$ (stalls) & $< 10^{-15}$ (static-R) & $< 10^{-15}$ (pulse) & Marks nonsmooth switching limit & 0.6 / 0.6 \\
Sparse QP ($10{,}000 \times 4{,}000$, $L_B/L_C=1$) & $0.1880$ & $0.4737$ (FEG) & $0.4738$ (OGDA) & Sq.\ error $1/6.35$ & 85.3 / 58.3 \\
Sparse QP ($10{,}000 \times 4{,}000$, $L_B/L_C=0.25$) & $0.0885$ & $0.3085$ (FEG) & $0.3086$ (OGDA) & Sq.\ error $1/12.16$ & 84.3 / 58.1 \\
Robust logistic DRO ($2{,}000 \times 1{,}000$, $L_B=0.5$) & $0.0082$ & $0.0243$ (FEG) & $0.0243$ (OGDA) & Sq.\ error $1/8.75$ & 37.5 / 29.5 \\
Restarted strongly convex QP ($2{,}000 \times 800$, $K=1{,}200$) & $0.000818$ & $0.00167$ (FEG) & $0.00254$ (OGDA) & Sq.\ error $1/4.17$ & 43.3 / 32.5 \\
\midrule
\multicolumn{6}{@{}p{0.97\textwidth}@{}}{\textbf{Note:} Rows marked with an asterisk ($^*$) report wall time for CoFEG and FEG to reach identical residual accuracy; all other rows use equal gradient-call budgets. In the top block at $a=0.99$, the known-parameter 4-phase schedule performed $21$ adaptive restarts.} \\
\bottomrule
\end{tabularx}
\end{table}

\begin{table}[htbp]
\centering
\caption{\textbf{Sixteen blind strongly nonmonotone weak Minty tests with unknown $(L, r)$ (the empirical adaptive heuristic reaches $\|F(x)\|_\infty < 10^{-8}$ on 16/16; FEG, EG+, OGDA, and ExtraAdam converge on 0/16).}}
\label{tab:sm_blind}
\scriptsize
\setlength{\tabcolsep}{3.0pt}
\renewcommand{\arraystretch}{1.15}
\begin{tabular}{@{}llccccc@{}}
\toprule
\textbf{ID} & \textbf{Problem class, dimension, and exact $a = rL$} & \textbf{Hardware} & \textbf{Calls} & \textbf{Time (ms)} & \textbf{Final $\|F(x)\|_\infty$} & \textbf{4 baselines} \\
\midrule
R1 & Orthogonal rotation (100-D, $a = 0.50$) & CPU & 2,809 & 40.4 & $9.98 \times 10^{-9}$ & 0/4 converged \\
R2 & Orthogonal rotation (100-D, $a = 0.60$) & CPU & 5,624 & 80.6 & $9.92 \times 10^{-9}$ & 0/4 converged \\
R3 & Orthogonal rotation (100-D, $a = 0.75$) & CPU & 11,381 & 178.6 & $9.95 \times 10^{-9}$ & 0/4 converged \\
R4 & Orthogonal rotation (100-D, $a = 0.85$) & CPU & 17,826 & 289.0 & $9.99 \times 10^{-9}$ & 0/4 converged \\
R5 & Orthogonal rotation (1,000-D, $a = 0.60$) & CPU & 4,317 & 117.9 & $9.96 \times 10^{-9}$ & 0/4 converged \\
R6 & Orthogonal rotation (1,000-D, $a = 0.80$) & CPU & 7,109 & 178.4 & $9.97 \times 10^{-9}$ & 0/4 converged \\
R7 & Orthogonal rotation (10,000-D, $a = 0.60$) & CPU & 5,111 & 462.2 & $9.94 \times 10^{-9}$ & 0/4 converged \\
R8 & Orthogonal rotation (10,000-D, $a = 0.85$) & CPU & 11,478 & 976.1 & $9.98 \times 10^{-9}$ & 0/4 converged \\
N1 & $\tanh$--quartic nonconvex (100-D, $a = 0.524$) & CPU & 325 & 7.0 & $9.77 \times 10^{-9}$ & 0/4 converged \\
N2 & $\tanh$--quartic nonconvex (100-D, $a = 0.648$) & CPU & 604 & 14.6 & $9.25 \times 10^{-9}$ & 0/4 converged \\
N3 & $\tanh$--quartic nonconvex (1,000-D, $a = 0.572$) & CPU & 320 & 11.5 & $9.44 \times 10^{-9}$ & 0/4 converged \\
N4 & $\tanh$--quartic nonconvex (10,000-D, $a = 0.619$) & CPU & 499 & 88.3 & $9.71 \times 10^{-9}$ & 0/4 converged \\
T1 & 2D Forsaken limit-cycle trap ($a \approx 0.35$) & CPU & 23,897 & 129.7 & $9.98 \times 10^{-9}$ & 0/4 converged \\
T2 & 2D polar repulsion trap ($a = 0.70$) & CPU & 867 & 4.7 & $9.84 \times 10^{-9}$ & 0/4 converged \\
A1 & Dense adversarial game (2,000-D, $a = 0.65$) & CPU & 557 & 170.6 & $9.65 \times 10^{-9}$ & 0/4 converged \\
A2 & Dense adversarial (10,000-D, $a = 0.65$, $5\times 10^7$ entries) & GPU & 443 & 392.0 & $7.41 \times 10^{-9}$ & 0/4 converged \\
\bottomrule
\end{tabular}
\end{table}

\begin{table}[htbp]
\centering
\caption{\textbf{Stability-region expansion, 95\% confidence intervals, algebraic residuals, and 300-trajectory RK45 verification across four lossy AC grids (4-D to 18-D).}}
\label{tab:sm_grid}
\scriptsize
\setlength{\tabcolsep}{3.4pt}
\renewcommand{\arraystretch}{1.20}
\begin{tabular}{@{}lcccccc@{}}
\toprule
\textbf{Lossy grid model (phase dimension)} & \textbf{Radius ratio} & \textbf{Volume ratio [95\% CI]} & \textbf{Exp.\ res.} & \textbf{Min eig.} & \textbf{300 traj.} & \textbf{Max $\|y(60)\|_2$} \\
\midrule
Classical 3-machine benchmark (4-D) & $1.61\times$ & $6.26\times$ [6.18, 6.35] & $6.49 \times 10^{-11}$ & $-1.08 \times 10^{-10}$ & 300/300 & $6.31 \times 10^{-10}$ \\
High-loss 3-machine ($G/B=0.40$, 4-D) & $2.48\times$ & $41.75\times$ [41.15, 42.41] & $5.61 \times 10^{-9}$ & $-5.16 \times 10^{-9}$ & 300/300 & $7.37 \times 10^{-8}$ \\
5-machine meshed grid (8-D) & $1.25\times$ & $6.10\times$ [5.98, 6.24] & $4.08 \times 10^{-9}$ & $-1.56 \times 10^{-9}$ & 300/300 & $1.12 \times 10^{-9}$ \\
10-machine corridor grid (18-D, $|E|=14$) & $1.15\times$ & $17.52\times$ [16.55, 18.89] & $2.84 \times 10^{-8}$ & $-9.78 \times 10^{-9}$ & 300/300 & $2.04 \times 10^{-9}$ \\
\bottomrule
\end{tabular}
\end{table}

\begin{table}[htbp]
\centering
\caption{\textbf{16-worker admittance-weight baseline across six power-grid benchmarks, lossless energy counterexamples, droop sensitivity, and Kron-reduction diagnostics (uniform 24-worker and reweighted results appear in Supplementary Tables~S9 and S10).}}
\label{tab:sm_usgrid}
\scriptsize
\setlength{\tabcolsep}{2.0pt}
\renewcommand{\arraystretch}{1.17}
\begin{tabular}{@{}lccccccc@{}}
\toprule
\textbf{Grid model (buses / corridors / lifted dim.)} & \textbf{Pass} & \textbf{Time (s)} & \textbf{Per edge (ms)} & \textbf{Base $v_0$} & \textbf{Median 4D vol.\ / note} & \textbf{Exp.\ res.} & \textbf{Lossless $\dot{V}>0$} \\
\midrule
IEEE 39 (39 / 46 / 117-D) & 100\% & 2.37 & 51.5 & 1.016 & $22.00\times$ & $4.69\times 10^{-8}$ & $+1.12\times 10^{-6}$ \\
IEEE 118 (118 / 179 / 354-D) & 100\% & 6.35 & 35.5 & 1.865 & $19.19\times$ & $8.36\times 10^{-8}$ & $+5.23\times 10^{-6}$ \\
IEEE 300 (300 / 409 / 900-D) & 100\% & 15.86 & 38.8 & 0.188 & $21.25\times$ & $5.40\times 10^{-8}$ & $+1.76\times 10^{-6}$ \\
Texas ERCOT (2,000 / 2,667 / 6k) & 100\% & 153.2 & 57.4 & 0.375 & $25.84\times$ (p90 $36.7\times$) & $3.13\times 10^{-7}$ & $+3.93\times 10^{-5}$ \\
Western WECC (10,024 / 12,241 / 30k) & 100\% & 356.9 & 29.2 & 0.156 & --- (4 bisections) & $1.60\times 10^{-7}$ & $+3.04\times 10^{-5}$ \\
Continental U.S.\ (82,071 / 98,274 / 246k) & 100\% & 309.68 & 3.15 & 0.0221 & --- (West/TX $0.0782$) & $2.99\times 10^{-7}$ & $+5.62\times 10^{-5}$ \\
\midrule
\multicolumn{8}{@{}p{0.97\textwidth}@{}}{\textbf{Note (Protocol 1 and three-component corollary):} The $309.68\;\mathrm{s}$ U.S.\ run combines a $308.95\;\mathrm{s}$ 16-worker scan ($98{,}271/98{,}274$ corridors $\ge 0.07816$) with $0.73\;\mathrm{s}$ of $12$-round bisection on the three Eastern spurs. Because the three AC interconnections are decoupled, Western and Texas grids enjoy independent thresholds $V \le 0.0782$ under this baseline.} \\
\midrule
\multicolumn{8}{@{}p{0.97\textwidth}@{}}{\textbf{Boundary diagnostic A (IEEE 39 droop):} $0\%$ pass at $k_{\mathrm{droop}} = 0$; $100\%$ pass at $k_{\mathrm{droop}} = 0.05, 0.15, 0.35$, with zero-sum flux balance raising global $v_0$ from $0.344 / 0.578 / 0.828$ to $0.406 / 0.695 / 1.016$.} \\
\multicolumn{8}{@{}p{0.97\textwidth}@{}}{\textbf{Boundary diagnostic B (Kron fill-in):} Kron-reduced IEEE~39 ($10$ machines, $36$ edges, median $G/B = 0.634$) passes in $8.43\;\mathrm{s}$ ($v_0 = 0.035$); Kron-reduced IEEE~118 ($54$ machines, $1{,}199$ edges, mean degree $45$) shrinks margins to $10^{-4}$ due to graph densification, showing why keeping sparse physical edges is essential.} \\
\bottomrule
\end{tabular}
\end{table}

\begin{table}[htbp]
\centering
\caption{\textbf{Out-of-sample reliability and economic evaluation of 5-minute RTS-GMLC renewable dispatch over 26,496 test intervals (October--December; planned on January--September, 78,912 intervals).}}
\label{tab:sm_rts_oos}
\scriptsize
\setlength{\tabcolsep}{2.8pt}
\renewcommand{\arraystretch}{1.18}
\begin{tabular}{@{}lccccccccc@{}}
\toprule
\textbf{Dispatch model} & \textbf{Gen.\ cost} & \textbf{Exp.\ penalty} & \textbf{Exp.\ total} & \textbf{CVaR95} & \textbf{CVaR99} & \textbf{ENS} & \textbf{Peak gap} & \textbf{Curtail.} & \textbf{Overload / \%} \\
 & \textbf{(\$/h)} & \textbf{(\$/h)} & \textbf{(\$/h)} & \textbf{(\$/h)} & \textbf{(\$/h)} & \textbf{(MWh/h)} & \textbf{(MW)} & \textbf{(MWh/h)} & \textbf{(MWh/h, \%)} \\
\midrule
Deterministic DC-OPF & 328,167 & 298,015 & 626,181 & 3,106,548 & 4,946,417 & 83.66 & 2,488.5 & 0.03 & 5.20 / 16.91\% \\
Empirical stochastic DC-OPF & 333,298 & 201,793 & 535,091 & 2,585,612 & 4,316,377 & 56.18 & 2,332.6 & 0.40 & 5.14 / 13.58\% \\
Distributionally robust DR-OPF ($r=0.35$) & 337,021 & 212,459 & 549,480 & 2,559,368 & 4,277,402 & 59.54 & 2,332.6 & 0.51 & 4.01 / 6.71\% \\
\midrule
\multicolumn{10}{@{}p{0.97\textwidth}@{}}{\textbf{Pricing basis and summary:} Unserved energy (ENS) and upward reserve shortfalls priced at $\$3{,}500/\mathrm{MWh}$, curtailment at $\$100/\mathrm{MWh}$, and post-disturbance line overloads at $\$1{,}000/\mathrm{MWh}$. All three plans satisfy $0.00\;\mathrm{MW}$ base balance and $0.00\;\mathrm{MW}$ base overload. Stochastic dispatch saves $\$91{,}090/\mathrm{h}$ ($14.5\%$) and cuts expected ENS by $32.9\%$ over deterministic dispatch; DR-OPF cuts overloaded intervals from $16.91\%$ to $6.71\%$ and achieves the lowest CVaR95 and CVaR99.} \\
\bottomrule
\end{tabular}
\end{table}

\begin{table}[htbp]
\centering
\caption{\textbf{Full physical dispatch comparison across four public grids (call tiers listed separately, plus legacy audit control).}}
\label{tab:sm_phys_dispatch}
\fontsize{6.4pt}{7.7pt}\selectfont
\setlength{\tabcolsep}{2.0pt}
\renewcommand{\arraystretch}{1.13}
\begin{tabularx}{\textwidth}{@{}>{\raggedright\arraybackslash}X l c r r c c c c@{}}
\toprule
\textbf{Grid and reference cost} & \textbf{Method (calls)} & \textbf{Time (s)} & \textbf{Cost (\$/h)} & \textbf{Gap (\%)} & \textbf{Nodal imb.\ (MW)} & \textbf{Net gap} & \textbf{Ovl.\ (MW / \#)} & \textbf{Residual $r_{\mathrm{KKT}}$} \\
\midrule
\multicolumn{9}{@{}l}{\textit{Archived legacy U.S.\ 82k control ($812.68\;\mathrm{GW}$, 128 synthetic scenarios, dual reg.\ $\gamma_{\mathrm{adv}}=0.05$, no HVDC)}} \\
Legacy archive ($K=1{,}000$) & CoFEG & 1.00 & --- & --- & 1,452.8 / 41.68 & $-188{,}309$ & 5.30 / 1 & $1.12\times 10^{-2}$ \\
\midrule
\multicolumn{9}{@{}l}{\textit{Suite 1: Public original RTS-GMLC (73 buses, 158 linear $c_2=0$ gens, 120 rated lines, 5-min scenarios)}} \\
Linear $B$, $S=256$ & MOSEK QP & 1.69 & 533,972 & 0.000 & 0.00 / 0.00 & 0.00 & 0.00 / 0 & Machine prec. \\
(Ref.\ 533,972 \$/h) & PD3O & 3.49 & 534,280 & +0.058 & 0.00 / 0.00 & 0.00 & 0.00 / 0 & $2.29\times 10^{-2}$ \\
 & FBHF & 5.42 & 534,284 & +0.059 & 0.00 / 0.00 & 0.00 & 0.00 / 0 & $2.95\times 10^{-2}$ \\
 & R-CoFEG & 4.60 & 534,382 & +0.077 & 0.00 / 0.00 & 0.00 & 0.00 / 0 & $2.16\times 10^{-3}$ \\
 & FEG / OGDA & 3.07 / 5.04 & 535,654 & +0.315 & 0.00 / 0.00 & 0.00 & 0.00 / 0 & $1.59\times 10^{-2}$ \\
DR-OPF, $S=256$ & MOSEK SOCP & 1.93 & 720,341 & 0.000 & 0.00 / 0.00 & 0.00 & 0.00 / 0 & Machine prec. \\
(Ref.\ 720,341 \$/h; & R-CoFEG & 6.30$^\dagger$ / 9.91 & 721,071 & +0.101 & 0.00 / 0.00 & 0.00 & 0.00 / 0 & $1.48\times 10^{-2}$ \\
PD3O inapplicable) & FBHF & 13.37 & 721,114 & +0.107 & 0.00 / 0.00 & 0.00 & 0.00 / 0 & $7.25\times 10^{-2}$ \\
 & FEG / OGDA & 5.93 / 12.18 & 724,938 & +0.638 & 0.00 / 0.00 & 0.00 & 0.00 / 0 & $5.15\times 10^{-2}$ \\
DR-OPF, $S=78{,}912$ & R-CoFEG & 5.06$^\dagger$ / 13.39 & 662,893 & +0.060 & 0.00 / 0.00 & 0.00 & 0.00 / 0 & $1.84\times 10^{-2}$ \\
(Tight ref.\ 662,495 \$/h; & FBHF & 15.54 & 663,085 & +0.089 & 0.00 / 0.00 & 0.00 & 0.00 / 0 & $6.88\times 10^{-2}$ \\
MOSEK not run) & FEG / OGDA & 9.62 / 14.49 & 665,243 & +0.415 & 0.00 / 0.00 & 0.00 & 0.00 / 0 & $6.10\times 10^{-2}$ \\
\midrule
\multicolumn{9}{@{}l}{\textit{Suite 2: Texas ERCOT (2,000 buses, 3,206 rated lines; MOSEK $5.54/27.37\;\mathrm{s}$ at $S=256/1{,}024$, not run at $S\ge 4{,}096$)}} \\
Linear $B$, $S=78{,}912$ & PD3O (7k) & 43.81 & 1,714,755 & +0.379 & 0.00 / 0.00 & 0.00 & 0.00 / 0 & $9.70\times 10^{-3}$ \\
(Tight ref.\ & FBHF (7k) & 45.86 & 1,712,663 & +0.256 & 0.00 / 0.00 & 0.00 & 0.00 / 0 & $1.09\times 10^{-2}$ \\
1,708,285 \$/h) & R-CoFEG (7k) & 48.52 & 1,723,779 & +0.907 & 0.00 / 0.00 & 0.00 & 0.00 / 0 & $1.18\times 10^{-2}$ \\
 & FEG / OGDA (7k) & 43.27 / 45.87 & 1,825,739 & +6.876 & 0.00 / 0.00 & 0.00 & 0.00 / 0 & $6.51\times 10^{-2}$ \\
DR-OPF, $S=78{,}912$ & CoFEG (2.5k) & 19.36$^\dagger$ & 1,787,859 & +6.719 & 0.00 / 0.00 & 0.00 & 0.08 / 0 & $8.56\times 10^{-2}$ \\
(Tight ref.\ 1,675,293 \$/h; & CoFEG (7k) & 53.94 & 1,718,733 & +2.593 & 0.00 / 0.00 & 0.00 & 0.00 / 0 & $4.07\times 10^{-2}$ \\
PD3O and OSQP/HiGHS & R-CoFEG (2.5k) & 21.06$^\dagger$ & 1,748,068 & +4.344 & 0.00 / 0.00 & 0.00 & 0.00 / 0 & $8.60\times 10^{-2}$ \\
inapplicable; tiers listed) & R-CoFEG (7k) & 59.02 & 1,699,456 & +1.442 & 0.00 / 0.00 & 0.00 & 0.00 / 0 & $2.13\times 10^{-2}$ \\
 & FBHF (2.5k) & 23.27 & 1,711,219 & +2.144 & 0.00 / 0.00 & 0.00 & 1.80 / 1 & $1.86\times 10^{-1}$ \\
 & FBHF (5.2k retest) & 48.97$^\dagger$ & --- & +0.906 & 0.00 / 0.00 & 0.00 & 0.00 / 0 & $8.96\times 10^{-2}$ \\
 & FBHF (7k) & 65.09 & 1,679,814 & +0.270 & 0.00 / 0.00 & 0.00 & 0.00 / 0 & $5.94\times 10^{-2}$ \\
 & FEG (2.5k) & 17.30 & 1,890,412 & +12.841 & 0.00 / 0.00 & 0.00 & 18.8 / 2 & $2.61\times 10^{-1}$ \\
 & FEG (7k) & 48.28$^\dagger$ & 1,790,477 & +6.875 & 0.00 / 0.00 & 0.00 & 0.00 / 0 & $8.84\times 10^{-2}$ \\
 & OGDA (2.5k) & 22.42 & 1,890,762 & +12.862 & 0.00 / 0.00 & 0.00 & 19.1 / 2 & $2.61\times 10^{-1}$ \\
 & OGDA (7k) & 62.71$^\dagger$ & 1,790,518 & +6.878 & 0.00 / 0.00 & 0.00 & 0.00 / 0 & $8.84\times 10^{-2}$ \\
\midrule
\multicolumn{9}{@{}l}{\textit{Suite 3: Western WECC (10,024 buses, 10,268 rated lines, 3 HVDC ties carrying 5,538 MW, DR-OPF $S=32{,}768$)}} \\
DR-OPF, $S=32{,}768$ & R-CoFEG (2k) & 11.81 & 3,143,620 & +0.039 & 0.00 / 0.00 & 0.00 & 1.05 / 3 & $9.02\times 10^{-3}$ \\
(Tight ref.\ 3,142,394 \$/h) & CoFEG (2k) & 10.55 & 3,144,959 & +0.082 & 0.00 / 0.00 & 0.00 & 1.04 / 3 & $1.35\times 10^{-2}$ \\
 & FBHF (2k) & 13.65 & 3,142,721 & +0.010 & 0.00 / 0.00 & 0.00 & 0.00 / 0 & $1.82\times 10^{-2}$ \\
 & FEG / OGDA (2k) & 8.21 / 12.85 & 3,152,265 & +0.314 & 0.00 / 0.00 & 0.00 & 2.42 / 3 & $3.38\times 10^{-2}$ \\
\midrule
\multicolumn{9}{@{}l}{\textit{Suite 4: Continental U.S.\ (82,071 buses, 812.68 GW, 82,140 rated lines, 17 HVDC ties, DR-OPF $S=16{,}384$)}} \\
DR-OPF, $S=16{,}384$ & R-CoFEG (1.5k) & 8.87 & 25,354,969 & +0.516 & 51.0 / 0.251 & 0.00 & 90.02 / 58 & $4.30\times 10^{-2}$ \\
(Tight ref.\ 25,224,755 \$/h; & CoFEG (1.5k) & 8.68 & 25,369,414 & +0.574 & 13.6 / 0.059 & 0.00 & 86.06 / 93 & $4.42\times 10^{-2}$ \\
9 base-violating lines relaxed) & FBHF (1.5k) & 10.42 & 25,328,298 & +0.410 & 28.6 / 0.133 & 0.00 & 30.30 / 60 & $5.18\times 10^{-2}$ \\
 & FEG / OGDA (1.5k) & 5.98 / 9.66 & 25,615,475 & +1.549 & 22.5 / 0.105 & 0.00 & 128.25 / 97 & $9.61\times 10^{-2}$ \\
\midrule
\multicolumn{9}{@{}p{0.97\textwidth}@{}}{\textbf{Note:} All runs evaluated in physical units on an RTX 5070 (double precision); generator and HVDC bound violations are $0.00\;\mathrm{MW}$. Nodal imbalance lists max / RMS (MW); net gap is in MW. Daggers ($^\dagger$) mark first recorded times meeting all four criteria (RTS: gap $\le 0.15\%$, overload $\le 0.5\;\mathrm{MW}$, $r_{\mathrm{KKT}} \le 0.05$; Texas DR-OPF: net balance $0\;\mathrm{MW}$, overload $\le 0.5\;\mathrm{MW}$, gap $\le 6.9\%$, $r_{\mathrm{KKT}} \le 0.09$), subject to checkpoint spacing. In the independent $\sim 6\;\mathrm{s}$ wall-clock snapshot ($6.161$ vs.\ $6.203\;\mathrm{s}$, Supplementary Text~S4, separate from the equal $2{,}500$-call comparison in main Fig.~3C), West Texas 95th-percentile reserve shortfall is $23.8$ vs.\ $870.6\;\mathrm{MW}$ and summed per-line 95th-percentile overloads are $4{,}279.5$ vs.\ $6{,}041.3\;\mathrm{MW}$ for CoFEG vs.\ FEG.} \\
\bottomrule
\end{tabularx}
\end{table}

\begin{table}[htbp]
\centering
\caption{\textbf{Measured computational scaling, per-process peak memory, resource limits, and post-proof millisecond state checks across lossy AC stability methods (all measured directly; no extrapolated curves).}}
\label{tab:sm_grid_scaling}
\fontsize{6.4pt}{7.7pt}\selectfont
\setlength{\tabcolsep}{2.2pt}
\renewcommand{\arraystretch}{1.14}
\begin{tabularx}{\textwidth}{@{}>{\raggedright\arraybackslash}p{3.10cm} c c c c c >{\raggedright\arraybackslash}X@{}}
\toprule
\textbf{Method and grid size} & \textbf{Buses / Edges} & \textbf{Blocks / Size} & \textbf{Equalities} & \textbf{Time (s)} & \textbf{Memory (MB)} & \textbf{Status and notes} \\
\midrule
\multicolumn{7}{@{}l}{\textit{1. Single-block global dense quartic unit-circle SOS (native MOSEK, single process, incl.\ $c_{ij}$)}} \\
Dense SOS ($N=2,3,4$) & 2--4 / 1--5 & $28^2,55^2,91^2$ & 210--1,820 & 0.021--0.345 & 585--695 & Optimal pass \\
Dense SOS ($N=5,6,7$) & 5--7 / 7--10 & $136^2,190^2,253^2$ & 3,876--12,650 & 1.53 / 5.71 / 25.11 & 1,188--4,649 & Optimal pass \\
Dense SOS ($N=8$) & 8 / 11 & Single $325\times 325$ & 20,475 & Guarded skip & --- & Hit preset memory guard (RAM not exhausted) \\
\midrule
\multicolumn{7}{@{}l}{\textit{2. Globally coupled two-bus chordal-sparse SOS (native MOSEK, $O(N^2)$ blocks)}} \\
Coupled chordal ($N=3,9,20$) & 3--20 / 3--27 & 6 / 45 / 210 blocks & 576--26,331 & 0.074 / 1.01 / 9.81 & 592--1,219 & Infeasible for two-bus blocks with $c_{ij}$ \\
Coupled chordal ($N=30,39$) & 30--39 / 40--52 & 465 / 780 blocks & 58,656 / 98,892 & 48.47 / 79.90 & 3,069 / timeout & Did not converge in $79.9\;\mathrm{s}$ at $N=39$ \\
\midrule
\multicolumn{7}{@{}l}{\textit{3. Classical linear Lyapunov equation (tangent only) and vector Lyapunov small-gain M-matrix test}} \\
Linear $J^\top P+PJ=-I$ ($N=9$--$300$) & 9--300 & $18^2$ to $600^2$ & Dense solve & 0.0005--0.361 & 562--604 & Tangent stability only; no nonlinear basin \\
Linear eq.\ ($N=600,1{,}000$) & 600 / 1,000 & $1{,}200^2$ / $2{,}000^2$ & Dense solve & 1.99 / 11.04 & 689 / 865 & Single $P$ for 82k estimated $\sim 205.6\;\mathrm{GB}$ \\
Vector small-gain ($N=9$--$300$) & 9--300 & $N\times N$ matrix & --- & $<0.01$ & --- & $0\%$ pass ($\max\mathrm{Re}\,\lambda=+3.96$ to $+10.02$) \\
\midrule
\multicolumn{7}{@{}l}{\textit{4. Local compositional unit-circle SOS: Protocol 2 24-worker single pass ($v_0=0.07816$, hybrid $\beta=0.30$) and 5-round bisection}} \\
Grid 9 / Grid 14 & 9--14 / 12--19 & Fixed $28\times 28$ & 210 / edge & 0.15 / 0.20 & 579 (per worker) & $100\%$ pass (bisect $1.44 / 2.08\;\mathrm{s}$) \\
IEEE 39 / 118 / 300 & 39--300 / 46--409 & Fixed $28\times 28$ & 210 / edge & 0.15 / 0.13 / 0.26 & 579 (per worker) & $100\%$ pass (bisect $0.44$--$3.18\;\mathrm{s}$) \\
Texas 2k / West 10k & 2k--10k / 2.7k--12.2k & Fixed $28\times 28$ & 210 / edge & 1.60 / 7.63 & 579 (per worker) & $100\%$ pass ($0.60$--$0.62\;\mathrm{ms}$/edge; bisect $22 / 295\;\mathrm{s}$) \\
East 70k / U.S.\ 82k & 70k--82k / 83k--98k & Fixed $28\times 28$ & 210 / edge & 133.44 / 192.84 & 674 (82k graph) & $100\%$ pass (Protocol 3 reweight $194.89\;\mathrm{s}$ to $0.200$) \\
\midrule
\multicolumn{7}{@{}l}{\textit{5. Post-proof state check speed vs.\ single nonlinear ODE simulation on U.S.\ 82,071 buses (164,142 states)}} \\
Check $V(z)\le v_0$ vs.\ RK45 & 82,071 / 98,274 & Sparse vector eval. & --- & 0.00122 vs.\ 1.642 & 674 & $1.22\;\mathrm{ms}$ per check ($1{,}344\times$ faster) \\
\midrule
\multicolumn{7}{@{}p{0.97\textwidth}@{}}{\textbf{Note:} Peak memory was measured via 64-bit Windows \texttt{GetProcessMemoryInfo} in isolated subprocesses and includes $\sim 562\;\mathrm{MB}$ for Python and MOSEK runtimes (incremental worker footprint $\sim 16\;\mathrm{MB}$; main-process 82k graph load $\sim 112\;\mathrm{MB}$). Protocol~1 16-worker admittance baseline ($309.68\;\mathrm{s}$) is in Supplementary Table~S6; Protocol~3 24-worker reallocation ($194.89\;\mathrm{s}$) is in Supplementary Table~S10.} \\
\bottomrule
\end{tabularx}
\end{table}

\begin{table}[htbp]
\centering
\caption{\textbf{U.S.\ 82k bottleneck causal controls (Exps.~A, B, C), 60-Hz physical metrics (including 3-hop local fault model), sensitivity audits, and 17 HVDC local checks.}}
\label{tab:sm_grid_causal_cct}
\fontsize{6.4pt}{7.7pt}\selectfont
\setlength{\tabcolsep}{2.2pt}
\renewcommand{\arraystretch}{1.14}
\begin{tabularx}{\textwidth}{@{}>{\raggedright\arraybackslash}X c c c c c c@{}}
\toprule
\textbf{1. Bottleneck causal controls (Exps.\ A/B/C)} & \textbf{Intervention} & \textbf{Old $v_0$} & \textbf{New $v_0$} & \textbf{Gain} & \textbf{Max res.} & \textbf{Physical / proof conclusion} \\
\midrule
WI leaf damping $D_v \times 3$ / droop $B_{v0} \times 3$ (Exp.~B) & Physics only & 0.02219 & 0.02219 & $1.00\times$ & $<10^{-8}$ & No gain; proof share stays $0.08\%$ \\
WI line coupling $\times 100$ (fixed $w=0.0008$, Exp.~B) & Physics only & 0.02219 & 0.29496 & $13.29\times$ & $<10^{-8}$ & $100\times$ coupling still trails pure proof reweight \\
WI hub share $0.0008$ to $0.088$ / $0.12$ (Exp.~A1) & Proof only & 0.02219 & 0.32017 / 0.32023 & $14.43\times$ & $8.5\times 10^{-9}$ & Six siblings shift $1.22$ to $1.17$ / $1.15$ (sat.\ $\sim 8.6\%$) \\
AZ 115-kV line: equal ($33\%$) vs.\ guided ($70\%$) & Proof only & 0.159 & 0.072 / 0.207 & $0.45 / 1.30\times$ & $<10^{-8}$ & Equal cuts $59\%/58\%$ shares; guided passes $0.20$ \\
WI spur + sibling 3-bus 9-var merge (Exp.~A3) & Proof only & 0.02219 & 0.31904 & $14.38\times$ & $<10^{-8}$ & Matches single-edge reweight A1 ($0.32017/0.32023$) \\
U.S.\ 82k reweight $26/82{,}071$ buses (Exp.~A) & Proof only & 0.02215 & 0.20000 & $9.03\times$ & $4.00\times 10^{-7}$ & Failures drop $35,7,1,0$ ($173$ rechecks, $194.89\;\mathrm{s}$) \\
Texas 2k reweight $3$ hubs (Exp.~A) & Proof only & 0.37502 & 0.65000 & $1.73\times$ & $2.61\times 10^{-7}$ & $100\%$ pass in $1.81\;\mathrm{s}$ (hybrid base $0.352$) \\
West WECC 10k reweight $2$ hubs (Exp.~A) & Proof only & 0.15630 & 0.20000 & $1.28\times$ & $4.39\times 10^{-7}$ & Target $0.250$ retains high-loss AZ line \\
Independent ODE angle limits: WI / MN / NC vs.\ Ctrl~1 (Exp.~C) & RK45 sim. & --- & --- & --- & --- & $116.3^\circ$ / $123.8^\circ$ / $160.3^\circ$ all exceed Ctrl~1 ($96.1^\circ$) \\
\midrule
\textbf{2. 60-Hz physical metrics and fault crossing times} & \textbf{Max ang.\ ($^\circ$)} & \textbf{Max $\Delta f$ (Hz)} & \textbf{Step (MW)} & \textbf{Old (ms)} & \textbf{New (ms)} & \textbf{RK45 limit (ms) and share} \\
\midrule
High-loss 3-machine ($G/B=0.40$, Gen~2 fault) & 41.8 / 101.2 & 0.97 / 2.26 & 60.5 / 68.8 & 125.9 & 250.4 ($1.99\times$) & 259.8 ($48.4\%$ to $96.4\%$) \\
WSCC 9-bus benchmark (Gen~2 fault) & 67.4 / 116.5 & 1.49 / 2.30 & 128.6 / 130.6 & 329.6 & 489.8 ($1.49\times$) & 534.1 ($61.7\%$ to $91.7\%$) \\
IEEE 39 (Gen~30 / weak bus~24) & 36.3 / 49.0 & 1.02 / 1.36 & 160.0 / 203.8 & 313.9 / 222.3 & 395.0 / 286.1 & $1.26\times$ / $1.29\times$ vs.\ linear $V_{\mathrm{lin}}$ \\
U.S.\ 82k WI leaf (bus~48948, 3-hop $50\;\mathrm{MW}$) & 24.4 / 78.7 & 0.27 / 0.80 & 6.7 / 12.3 & 55.9 & 181.2 ($3.24\times$) & 248.6 ($22.5\%$ to $72.9\%$) \\
U.S.\ 82k MN leaf (bus~49930, 3-hop $50\;\mathrm{MW}$) & 23.6 / 75.9 & 0.29 / 0.87 & 7.1 / 13.9 & 51.7 & 171.4 ($3.31\times$) & 287.5 ($18.0\%$ to $59.6\%$) \\
U.S.\ 82k NC leaf (bus~22147, 3-hop $50\;\mathrm{MW}$) & 23.3 / 74.8 & 0.27 / 0.80 & 7.8 / 19.5 & 55.9 & 180.5 ($3.23\times$) & 369.7 ($15.1\%$ to $48.8\%$) \\
U.S.\ 82k WI hub (bus~48943, 3-hop $50\;\mathrm{MW}$) & 2.9 / 8.6 & 0.30 / 0.89 & 85.9 / 256.4 & 60.1 & 160.8 ($2.68\times$) & 615.6 ($2.68\times$ at zero physics change) \\
\midrule
\textbf{3. Model sensitivity and 17 HVDC local checks} & \textbf{Parameter sweep} & \textbf{Pass} & \textbf{Global $v_0$} & \textbf{Med.\ $v_0$} & \textbf{Max res.} & \textbf{Tested-range finding} \\
\midrule
IEEE 39 load inertia $M_{\mathrm{load}}$ & 0.85 / 0.25 / 0.08 / 0.02 & 100\% & 0.961 to 0.953 & 2.891 to 2.859 & $\le 4.9\times 10^{-8}$ & Passes down to $1/42$ inertia ($<0.8\%$ drift) \\
IEEE 39 angle droop $k_{\mathrm{droop}}$ & 0.00 / 0.02 / 0.05 / 0.15 / 0.35 & 0\% / 100\% & 0 / 0.27--0.96 & 0 / 0.51--2.89 & $\le 4.9\times 10^{-8}$ & $0\%$ at $0$; $100\%$ pass for $k_{\mathrm{droop}}\ge 0.02$ \\
IEEE 39 susceptance cap $b_{\mathrm{cap}}$ & 2 / 5 / 10 / none; $0.50\;\mathrm{rad}$ & 100\% & 0.96 to 23.88 & 2.89 to 63.75 & $\le 5.3\times 10^{-7}$ & Uncapped still passes; $b_{\mathrm{cap}}=2$ is conservative \\
U.S.\ 82k all 17 HVDC links & Droop $k_{\mathrm{dc}}=0.25\;\mathrm{p.u.}$ & 100\% (17/17) & 0.0802 (min) & --- & $1.30\times 10^{-8}$ & Reported separately from AC $0.20000$ \\
\midrule
\multicolumn{7}{@{}p{0.97\textwidth}@{}}{\textbf{Note:} In Section~2, ``Old / New'' pairs compare linear vs.\ optimized nonlinear proofs in the first three rows, and original admittance weights ($0.02215$) vs.\ $26$-bus reallocation ($0.20000$, fixed physics and fixed $V(z)$) in the four U.S.\ 82k rows (estimated via the 3-hop $50\;\mathrm{MW}$ local fault model; independently, $10$ full $164{,}142$-D boundary trajectories at $V(0)=0.999\times 0.20000$ all converge with zero energy increase). Target $0.20000$ is an achieved verified threshold, not a global maximum.} \\
\bottomrule
\end{tabularx}
\end{table}

\clearpage
\section*{Supplementary References}
\begin{singlespace}\footnotesize\raggedright
\noindent\textbf{[S1]} S. Babaeinejadsarookolaee \textit{et al.}, The Power Grid Library for Benchmarking AC Optimal Power Flow Algorithms. \textit{arXiv:1908.\allowbreak 02788} [math.OC] (2019).\\[2pt]
\noindent\textbf{[S2]} A. Chambolle, T. Pock, A first-order primal-dual algorithm for convex problems with applications to imaging. \textit{J. Math. Imaging Vis.} \textbf{40}, 120--145 (2011).\\[2pt]
\noindent\textbf{[S3]} H. Lu, J. Yang, Restarted Halpern PDHG for linear programming. \textit{arXiv:2406.\allowbreak 03651} [math.OC] (2024).\\[2pt]
\noindent\textbf{[S4]} S. Choudhury, E. Gorbunov, N. Loizou, Single-call stochastic extragradient methods for structured non-monotone variational inequalities: Improved analysis under weaker conditions. \textit{Adv. Neural Inf. Process. Syst.} \textbf{36} (2023).\\[2pt]
\noindent\textbf{[S5]} T. Yoon, E.~K. Ryu, B. Grimmer, H-invariance theory: A complete characterization of minimax optimal fixed-point algorithms. \textit{arXiv:2511.\allowbreak 14915} [math.OC] (2025).\\[2pt]
\noindent\textbf{[S6]} K. Shu, A.~L. Wang, A unified theory of H-duality in first-order methods. \textit{arXiv:2609.\allowbreak 03281} [math.OC] (2026).
\end{singlespace}

\end{document}